\pdfoutput=1
\documentclass{article}

\usepackage{arxiv}
\usepackage[utf8]{inputenc}
\usepackage[T1]{fontenc}
\usepackage{amsmath,amssymb,amsthm,dsfont}
\usepackage[numbers,sort&compress]{natbib}
\usepackage{xurl}
\newcommand{\doi}[1]{\url{https://doi.org/#1}}

\usepackage{graphicx}
\usepackage{booktabs,makecell,longtable}
\usepackage[figuresleft]{rotating}
\usepackage[section]{placeins}
\usepackage{caption}
\usepackage{microtype}
\usepackage{xcolor}
\usepackage{algorithm}
\usepackage{algorithmic}

\usepackage[hypertexnames=false]{hyperref}
\hypersetup{
  colorlinks=true, bookmarksnumbered=true,
  linkcolor={black!45!blue}, citecolor={black!45!blue}, urlcolor={black!45!blue},
  pdftitle={Adapt, Then Certify: Stage-Decoupled Selective Prediction with Knowledge Graph Foundation Models on Unseen Graphs},
  pdfauthor={Xiaoli Yu, Tao Wu},
  pdfkeywords={Knowledge Graph Foundation Model, Selective Prediction, Test-Time Training, Conformal Selection}
}
\usepackage[capitalize,noabbrev]{cleveref}
\crefname{algorithm}{Algorithm}{Algorithms}
\crefalias{appendix}{section}
\crefalias{subappendix}{subsection}

\renewcommand{\footnotesize}{\fontsize{8}{9.5}\selectfont}

\theoremstyle{plain}
\newtheorem{proposition}{Proposition}
\theoremstyle{definition}
\newtheorem{definition}{Definition}

\newcommand{\Prob}{\mathbb{P}}

\DeclareMathOperator{\FDP}{FDP}

\newcommand{\method}{TTT-Cert}
\newcommand{\Gs}{\mathcal{G}_{\mathrm{s}}}
\newcommand{\Pop}{\mathcal{P}}
\newcommand{\Scr}{\mathcal{S}}
\newcommand{\Ev}{\mathcal{E}}
\newcommand{\Lab}{\mathcal{L}}
\newcommand{\Lfit}{\mathcal{L}_{\mathrm{fit}}}
\newcommand{\Lcal}{\mathcal{L}_{\mathrm{cal}}}
\newcommand{\U}{\mathcal{U}}
\newcommand{\Rset}{\mathcal{R}}
\newcommand{\thetahat}{\hat\theta}

\renewcommand{\shorttitle}{Adapt, Then Certify: Stage-Decoupled Selective Prediction}
\title{Adapt, Then Certify: Stage-Decoupled\\
  Selective Prediction with Knowledge Graph\\
  Foundation Models on Unseen Graphs}
\author{
  Xiaoli Yu$^{1}$ \quad
  Chunlei Yu$^{2}$ \quad
  Mao Wang$^{3}$ \quad
  Jiamiao Liu$^{4}$\thanks{Corresponding author.
  Email: \texttt{ljm6046@163.com}} \\
  \\
  $^{1}$School of Cyber Security and Information Law, \\
  Chongqing University of Posts and Telecommunications,
  Chongqing 400065, China \\
  $^{2}$School of Artificial Intelligence and Big Data, \\
  Sichuan University of Arts and Science, Dazhou 635000, China \\
  $^{3}$Department of Computer Science and Technology, \\
  Sichuan Police College, Luzhou 646000, China \\
  $^{4}$Department of Information, Xinqiao Hospital, \\
  Army Medical University (Third Military Medical University), \\
  Chongqing 400037, China
}
\date{}

\begin{document}

\maketitle
\setcounter{footnote}{0}

\begin{abstract}
Knowledge graph foundation models answer link-prediction queries on unseen graphs but do not indicate which answers are correct. A finite-sample certificate returns a subset of answers with a bounded error rate. Existing certified selection methods hold the model fixed, certifying few answers when top-ranked predictions are often wrong, whereas tuning on labeled queries consumes labels needed for certification. We propose \method{}, a stage-decoupled framework combining label-free adaptation with certified selection. \method{} first adapts the model to the target graph's known facts with its pretraining objective. It then spends part of the label budget to check that the adapted model's most confident answers are accurate, abstaining otherwise, and to fit a linear gate that ranks queries. Finally, conformal selection calibrated on uniformly sampled labels unread by earlier stages decides which answers to return. The model and gate can therefore change while the guarantee holds: with probability at least 0.9, at most 20\% of returned answers are wrong. In two prospective ULTRA evaluations at equal budgets of 800 and 1{,}300 labels, \method{} raised the family-averaged certified answer rate over the better of two baseline gates on the unmodified model by 1.49 and 1.66 percentage points on new graphs from twelve families used in development and 6.05 and 6.30 points on twelve new families, two of which contributed about three quarters of the gain. With no confidence check and identical label splits, adaptation raised this rate for ULTRA, TRIX and Flock on all five graph sets from these families at both budgets.

\end{abstract}


\section{Introduction}
\label{sec:intro}

Knowledge graphs store facts as triples of a head entity, a relation and a tail entity, supporting applications such as drug repurposing \citep{himmelstein2017hetionet} and biomedical data mining \citep{zheng2021pharmkg}. Because these graphs are incomplete, link prediction ranks candidate answers to queries $(h, r, ?)$ to infer missing facts. Embedding models learn representations for the entities and relations of one graph \citep{sun2019rotate}, whereas inductive models extend to unseen entities \citep{teru2020grail} and unseen relations \citep{lee2023ingram}. Knowledge graph foundation models are instead pretrained on several graphs. ULTRA \citep{galkin2024ultra}, TRIX \citep{zhang2024trix} and Flock \citep{kim2025flock} answer queries zero-shot on graphs that share neither entities nor relations with their pretraining data, whereas in-context foundation models also condition on target-graph examples \citep{cui2024kgicl,gao2026kgpfn}.\footnote{Abbreviations: AURC, area under the risk--coverage curve; FDP, false discovery proportion, which we call the false-answer proportion; MRR, mean reciprocal rank.}

\begin{figure}[!tbp]
  \centering
  \includegraphics{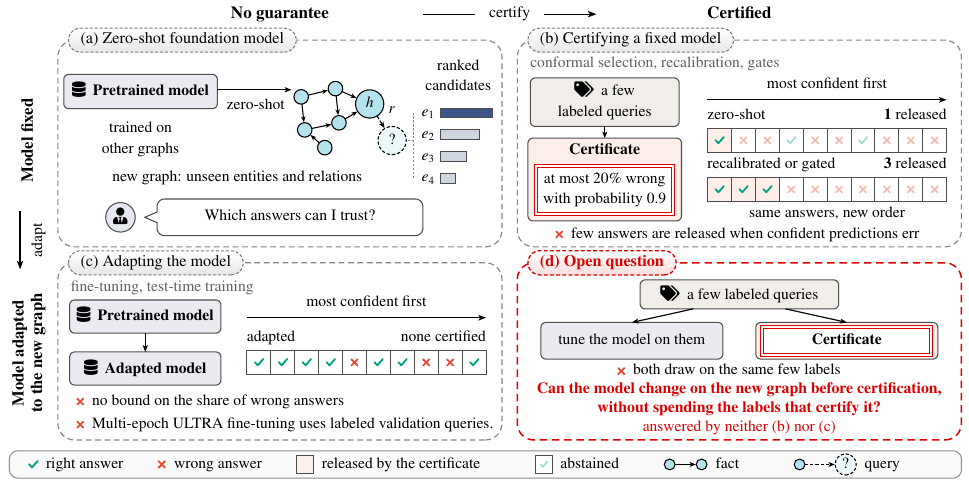}
  \caption{Design problem on an unseen graph (columns: uncertified versus certified at $\alpha=0.2$, $\delta=0.1$; rows: fixed versus adapted model). (a) A zero-shot foundation model ranks candidate answers without saying which are right. (b) Certifying the fixed model from labeled queries releases few answers when confident predictions err; recalibration or gates only reorder them. (c) Adaptation changes the model without an error bound. (d) Tuning on target labels competes with calibration for the budget.}
  \label{fig:motivation}
\end{figure}

A ranking is not enough for an operator who uses such a model to fill in a new graph, for instance a procurement register or an emissions-trading ledger. The top-ranked answer is often wrong, and the model does not say which answers are right (\cref{fig:motivation}a). On an initial panel of 29 unseen graphs, zero-shot ULTRA's top-ranked answer was wrong on 38\% to 93\% of the queries (Supplementary~\cref{tab:app-panel-pops}). A finite-sample certificate meets this need: within a fixed label budget, the operator labels a random sample of queries, and a conformal selection rule \citep{jin2023selection} answers a subset of the rest such that, with probability at least $1-\delta$, at most a fraction $\alpha$ of the returned answers are wrong \citep{song2026everywhere}. We measure utility by the certified answer rate, the share of queries beyond the label budget that receive a certified answer.

Existing methods with such guarantees keep the model fixed. Selective classification trades coverage for risk \citep{elyaniv2010foundations} and can be certified from labeled data \citep{geifman2017selective}, conformal selection controls the false discovery rate among selected test points \citep{jin2023selection}, and Conformal Alignment fits a correctness predictor for a fixed foundation model on part of the labels and calibrates selection on the rest \citep{gui2024conformal}. For knowledge graph embeddings, conformal prediction returns answer sets that contain a true answer with guaranteed probability \citep{zhu2025kgcp,zhu2025condkgcp}. Temperature scaling \citep{guo2017calibration} or a gate, a scorer trained on query features to predict correctness \citep{kamath2020selective}, at most reorders the queries, and covariate-shift corrections only reweight source or calibration data \citep{huang2006kmm,laghuvarapu2026kmmcp}. Because none of them changes each query's answer, a certificate releases many answers only when the most confident predictions are already accurate (\cref{fig:motivation}b). On unseen graphs they often are not, so few answers are certified (\cref{sec:named}).

A second line of work changes the model without a guarantee. ULTRA and TRIX can be fine-tuned on the target dataset's training graph \citep{galkin2024ultra,zhang2024trix}, and in multi-epoch runs ULTRA's fine-tuning selects the checkpoint with labeled validation queries. Test-time training updates a model on unlabeled test data through a self-supervised task \citep{sun2020ttt}, also on graphs \citep{wang2022gt3,zhang2024homottt,si2025t3dm}, and Tent minimizes prediction entropy \citep{wang2021tent}. None of these methods bounds the proportion of wrong answers among the answers it returns (\cref{fig:motivation}c).

Under a fixed label budget, an update that reads target labels cannot simply precede certification: it competes with the certificate for the same labels (\cref{fig:motivation}d), and reusing the certificate's labels to optimize a score needs a dedicated correction to keep a guarantee \citep{bai2024optcs}. The open problem is to let the model change on the target graph before selection without spending the labels that certify it.

To solve this problem, we propose \method{}, a stage-decoupled framework that adapts the model to the target graph before certification without spending labels on adaptation. Its starting point is that the target graph already supplies a training signal: its support facts, the triples the model reads to answer every query, are available at deployment and carry the same kind of self-supervision that pretrained the model. \method{} decouples certified answering into four ordered stages that make four separate decisions, and each fixes its output before the next reads new labels. The first stage decides which answer to give each query: it adapts the pretrained model, which we call the backbone, on the support facts with its pretraining objective and reads no labels. The second decides whether to answer on this graph at all: a confidence screen labels an initial sample from the budget and abstains when the adapted model's most confident answers are not accurate enough. On a passing graph, the third decides in which order to trust the answers: a linear gate fitted on part of the budget, reusing the screening labels, ranks the queries by predicted correctness. The fourth decides how many answers to release: the certificate calibrates conformal selection on the rest of the budget, which no earlier stage has read, and chooses the threshold under the error bound \citep{song2026everywhere}. Because no earlier stage reads these calibration labels and they form a uniform sample of the queries outside the gate-fitting sample, the guarantee holds by construction. The training objective, the linear gate and the certificate are existing components, and our contribution is their arrangement under a single label budget, which lets the predictor change before certification.

Our contributions are:
\begin{itemize}
    \item We introduce \method{}, which decouples certified answering on an unseen graph into four ordered stages: label-free adaptation on the support facts, a confidence screen, a gate, and a finite-population certificate. Only the certificate reads the calibration labels, so the earlier stages can change the predictor and the ranking while the guarantee holds by construction.
    \item In two prospective evaluations with ULTRA at equal total budgets of 800 and 1{,}300 labels, \method{} raised the family-averaged certified answer rate over the better of two gates on the unmodified backbone, chosen for each graph and budget. The gains were 1.49 and 1.66 percentage points on regenerated graphs of the original families and 6.05 and 6.30 points across twelve new families.
    \item Because the stages are decoupled, we vary each in turn. With the same unscreened gate and label split, adaptation raised the family-averaged certified answer rate for ULTRA, TRIX and Flock in all five generated graph sets at both budgets. Screening saved labels but reduced the certified answer rate, and a few families drove the new-family mean gain while typical gains were modest.
\end{itemize}

\Cref{sec:related} reviews related work, including disentangled and decoupled learning. \Cref{sec:methodology} formalizes the task and presents \method{} as a staged decoupling, and \cref{sec:experiments} describes the experimental setup and reports the stage-wise evaluation. \Cref{sec:discussion} discusses the design and its limitations, and \cref{sec:conclusion} concludes.

\section{Related work}
\label{sec:related}

\begin{figure}[!tbp]
  \centering
  \includegraphics{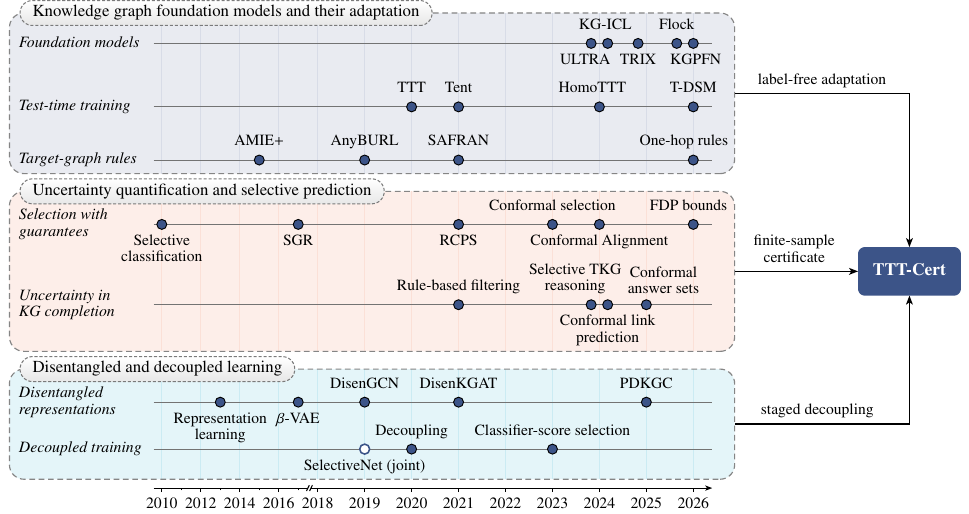}
  \caption{Related work by publication year across three bands: knowledge graph foundation models and their adaptation, uncertainty quantification and selective prediction, and disentangled or decoupled learning. The horizontal axis is compressed before 2018, and markers for works from the same year are offset; the hollow marker denotes joint predictor-and-rejector training in SelectiveNet. \method{} combines label-free support-graph adaptation, a finite-sample certificate and staged decoupling.}
  \label{fig:timeline}
\end{figure}

Certified answering on an unseen graph draws on three lines of work: adapting pretrained models to a new graph or mining rules from it, deciding which answers to return and with what guarantee, and separating factors of variation or stages of training. Each subsection ends with how \method{} differs, and \cref{fig:timeline} places all three on a common timeline.

\subsection{Knowledge graph foundation models and their adaptation}
Knowledge graph embedding models fit their parameters to the entities and relations of a single graph and cannot score an entity they have not seen \citep{sun2019rotate}. Inductive models lift this restriction for entities, with a graph neural network for entities outside the knowledge base \citep{hamaguchi2017knowledge}, the subgraph around a candidate triple \citep{teru2020grail} or encoded entity pairs \citep{liu2021indigo}, and InGram extends inductive completion to unseen relations through a graph of relations \citep{lee2023ingram}. ULTRA \citep{galkin2024ultra} builds a graph of relations for each knowledge graph, computes relation representations conditioned on the query relation and transfers to graphs with unseen entities and relations. TRIX \citep{zhang2024trix} makes the relation and entity representations more expressive, while Flock \citep{kim2025flock} encodes sampled random walks with a sequence model and reports state-of-the-art entity and relation prediction across 54 graphs. In-context models adapt without parameter updates by conditioning on examples from the target graph \citep{cui2024kgicl,gao2026kgpfn}.

ULTRA and TRIX are evaluated zero-shot or after fine-tuning on the target dataset's training split \citep{galkin2024ultra,zhang2024trix}. ULTRA is fine-tuned for one or three epochs per dataset and, in three-epoch runs, keeps the checkpoint with the best validation MRR \citep{galkin2024ultra}. Fine-tuning ULTRA also helps on temporal graphs \citep{dileo2026finetuning}.

Test-time training adapts a model to distribution shift with a self-supervised task on unlabeled test data \citep{sun2020ttt}. It has also been applied to graph neural networks on graph classification \citep{wang2022gt3} and node classification \citep{zhang2024homottt}, and to temporal knowledge graph reasoning under distribution shift \citep{si2025t3dm}. Tent \citep{wang2021tent} instead adapts the normalization layers by minimizing the entropy of the model's predictions on the test data, and CSTTA optimizes a confidence-based objective in place of the entropy and reweights the test samples \citep{yang2024cstta}. Conformal prediction sets can also choose reliable pseudo-labels during continual test-time adaptation \citep{lyu2025cui}.

Rule learners such as AMIE+ \citep{galarraga2015amie} and AnyBURL \citep{meilicke2019anyburl} mine relation-path rules with confidence estimates from a single graph, and SAFRAN \citep{ott2021safran} aggregates the predictions of such rules. \citet{meilicke2026simple} show that one-hop rules estimated from the target graph alone rank answers as well as zero-shot ULTRA on inductive benchmarks, which motivates a direct comparison against one-hop rules estimated on the same support graph (\cref{sec:alternatives}).

These adaptation routes differ in how they use the target graph. Fine-tuning trains on the dataset's training graph and, in multi-epoch runs, selects a checkpoint with labeled validation queries. In-context models condition on examples from the target graph at inference. \method{} uses only the support facts the backbone already reads for every query, adapts the parameters once per graph with the backbone's own pretraining objective and without labels or pseudo-labels, leaves inference unchanged, and certifies the adapted model afterward. We measure the effect in certified answers rather than ranking accuracy, since none of these routes gives a guarantee on the answers it returns. On transductive targets the training and support graphs coincide, and \method{}'s adaptation is a fine-tuning run with a fixed stopping rule; on inductive targets it trains on the support graph, on which fine-tuning does not train.

\subsection{Uncertainty quantification and selective prediction}
Conformal prediction has been used to return answer sets with coverage guarantees for knowledge graph embeddings \citep{zhu2025kgcp,zhu2025condkgcp}. Covering a true answer at the target rate can require many candidates per query. Conformal link prediction targets the false discovery rate of predicted edges and demonstrates its control empirically \citep{marandon2024link}. Selective prediction has been studied for temporal knowledge graph reasoning \citep{hou2024selective}, and rule-based evidence has been used to filter and re-rank the candidate answers of an embedding model \citep{meilicke2021naive}.

Selective classification trades coverage for risk \citep{elyaniv2010foundations} and can be certified with labeled calibration data, from selection with guaranteed risk (SGR) \citep{geifman2017selective} to Learn then Test \citep{angelopoulos2025ltt}, which extends risk-controlling prediction sets \citep{bates2021rcps} from risks monotone in a threshold to non-monotone risks such as the selective risk. Conformal selection controls the false discovery rate of selected test points \citep{jin2023selection}, and \citet{song2026everywhere} bound the false discovery proportion simultaneously over thresholds. Optimized conformal selection reuses the calibration labels to optimize the score, which recovers power lost to sample splitting while keeping a false-discovery-rate guarantee \citep{bai2024optcs}. Scores fit on part of the labels, or even on the unlabeled test points, keep such guarantees as long as the calibration points stay exchangeable with the test points \citep{marandon2024adaptive,gazin2024transductive}. Conformal Alignment \citep{gui2024conformal} applies sample splitting to a fixed foundation model: a reference set with known alignment status is split, a predictor of alignment is fit on one part, and conformal selection with the other part controls the false discovery rate of the selected outputs.

Temperature scaling recalibrates a model's confidence \citep{guo2017calibration}, and a correctness classifier trained on held-out source data and known out-of-domain data predicts whether an answer is right \citep{kamath2020selective}. Covariate-shift corrections reweight source data toward the target \citep{huang2006kmm}, including in conformal prediction \citep{laghuvarapu2026kmmcp}.

Across the methods of this subsection, selection, rescoring and calibration leave the underlying predictor unchanged. Our certificate concerns the top-1 answers of a foundation model: a certified answer is a single entity rather than a set of candidates, and the guarantee bounds the proportion of wrong answers among the answered queries. Our contribution is to change the predictor before certifying. Unlike optimized conformal selection, \method{} splits its labels between fitting and calibration, as Conformal Alignment does. \method{} differs from Conformal Alignment in three respects: before any selection, it adapts the backbone without labels on the support facts of the target graph; its confidence screen can stop after the screening labels to save the rest of the budget, and on a passing graph those labels are reused to fit the gate; and it uses the result of \citet{song2026everywhere} to bound, with probability $1-\delta$, the false discovery proportion among the answered never-labeled queries of a fixed query population. Optimized conformal selection and Conformal Alignment instead control the false discovery rate in expectation.

\subsection{Disentangled and decoupled learning}
\label{sec:disentangled}
Disentangled representation learning seeks representations that separate underlying factors of variation \citep{bengio2013representation,wang2024disentangled}. Unsupervised objectives such as $\beta$-VAE encourage disentangled factors through a constrained variational framework \citep{higgins2017betavae}. \citet{locatello2019challenging} show that unsupervised disentanglement is impossible without inductive biases on both the models and the data, and their experiments suggest that well-disentangled models cannot be identified without supervision. On graphs, disentangled graph convolution routes each node's neighbors into factor-specific channels \citep{ma2019disentangled}, and DisenKGAT learns disentangled knowledge graph embeddings \citep{wu2021disenkgat}. For knowledge graph completion, PDKGC prompts a frozen pretrained language model with disentangled structure embeddings \citep{geng2025pdkgc}. For visual domain adaptation, domain separation networks learn shared and domain-private representations \citep{bousmalis2016dsn}.

A second line of work decouples the learning process itself into ordered stages: for long-tailed recognition, \citet{kang2020decoupling} decouple representation learning from classifier learning into two stages, in contrast to selective models such as SelectiveNet that train the predictor and the reject option jointly \citep{geifman2019selectivenet}. \citet{feng2023better} find that such selective models owe their gains to training a classifier that generalizes better rather than to their selection mechanisms, and that selecting by the classifier's own scores performs better.

\method{} belongs to this second line. It learns no factorized latent variables. Instead, it separates adaptation, screening, gating and certification as well as the information each stage reads, and this separation is imposed by the order of the stages and the sampling design rather than learned from data. Each stage fixes its output before the next reads new labels, so the calibration labels remain unread by adaptation, screening and gate fitting.

\section{Methodology}
\label{sec:methodology}

We formalize the task, the guarantee and why certification is hard on new graphs (\cref{sec:setup}, \cref{tab:notation}), introduce \method{} (\cref{sec:method}), detail its four stages (\cref{sec:stages}), and prove its finite-sample validity and state its complexity (\cref{sec:guarantee}).

\subsection{Problem formulation}
\label{sec:setup}

\subsubsection{Graph, queries and errors}
A target graph comes with support facts $\Gs$, the triples a model reads at inference. A query $q=(h,r,?)$ asks for the entities $o$ with $(h,r,o)$ true, and each held-out triple yields a query in both directions, where $(?,r,o)$ is the query $(o,r^{-1},?)$. The answer set $A(q)$ contains every held-out true answer. At deployment, the candidate list excludes only answers to $q$ already known from the support facts. A backbone with parameters $\theta$ scores all entities and returns its top-1 answer $\hat y_\theta(q)$, with error indicator $e_\theta(q)=\mathds{1}[\hat y_\theta(q)\notin A(q)]$. The object of deployment is a finite query population $\Pop$ of size $N=|\Pop|$ on the graph.

\begin{table}[!tbp]
\centering
\caption{Summary of notation used in \cref{sec:methodology}.}
\label{tab:notation}
\footnotesize
\begin{tabular}{ll}
\toprule
Symbol & Meaning \\
\midrule
$\Gs$, $|\Gs|$ & Target support graph and its number of triples \\
$\Pop$, $N=|\Pop|$ & Target query population before screening, and its query count \\
$\theta_0$, $\thetahat$ & Pretrained and support-adapted backbone parameters \\
$A(q)$, $\hat y_\theta(q)$, $e_\theta(q)$ & Held-out answers of $q=(h,r,?)$, top-1 prediction under $\theta$ and its error indicator \\
$\Scr\subset\Pop$, $n_s=|\Scr|$ & Uniform random screening sample and its size \\
$\Ev=\Pop\setminus\Scr$ & Remaining $N-n_s$ evaluation queries when the screen passes \\
$\Lab\subset\Ev$ & Further $n$ queries drawn uniformly without replacement in random order \\
$n$, $B=n_s+n$ & Further label budget after screening, and total target-label budget cap \\
$\Lfit$, $\Lcal$ & Gate-fitting set (first $\max(n_s,B/2)$ labels) and calibration set ($n_c=|\Lcal|$) \\
$f_\theta(h,r,o)$, $K$ & Backbone triple score (logit) and strict negatives per support triple \\
$b$, $n_{\mathrm{ep}}$, $I_{\max}$, $I$ & Mini-batch size, passes over $\Gs$, update cap and adaptation updates \\
$\mathrm{cov}_\pi$, $\kappa$ & Prefix coverage of the screen under ranking $\pi$, and the coverage it requires \\
$\mathbf{x}(q)\in\mathbb{R}^d$ & Normalized label-free gate inputs \\
$\mathbf{z}(q)$, $\tau$, $C$ & Standardized clipped inputs, clipping bound and inverse regularization strength \\
$s(q)$, $\Rset\subseteq\U$ & Gate correctness score and certified answer set \\
$\U=\Ev\setminus\Lab$ & Never-labeled queries after a passing screen and full draw ($m=N-B$) \\
$p_q$, $\Rset(t)$ & Randomized conformal $p$-value and queries selected at threshold $t$ \\
$J$, $G(t)$, $t^\ast$ & Monte Carlo reference draws, simultaneous envelope and deployed threshold \\
$\alpha$, $\delta$ & Target false-answer proportion bound on $\Rset$ and violation tolerance \\
\bottomrule
\end{tabular}
\end{table}

\subsubsection{Labels and guarantee}
Labeling a query reveals its held-out answers $A(q)$, and with them the error $e(q)$ of any answer. A binary verdict on a single answer is enough to label a query for a procedure that uses only $e(q)$, and an annotator can supply it by checking that answer. A certified-answering procedure receives the query population, the support graph and at most $B$ target labels drawn according to its sampling design. It returns a set $\Rset$ of never-labeled queries to answer and abstains on all others. Writing $\FDP(\Rset)=|\{q\in\Rset: e(q)=1\}|/\max(1,|\Rset|)$ for the false-answer proportion, we require
\begin{equation}
\label{eq:guarantee}
\Prob\big(\FDP(\Rset)>\alpha\big)\le\delta ,
\end{equation}
where the probability is over which queries are labeled and over the procedure's internal randomization, for the fixed query population and graph.

Among procedures that satisfy \eqref{eq:guarantee} under a total target-label budget cap $B<N$, a procedure is better when it certifies more answers:
\begin{equation}
\label{eq:rate}
\text{certified answer rate}=\frac{|\Rset|}{N-B} .
\end{equation}
Every target label counts toward $B$. A procedure that stops early and returns $\Rset=\emptyset$ has certified answer rate zero. When a procedure spends its whole budget $B$, $N-B$ equals $|\U|$, where $\U$ is the non-empty set of never-labeled queries, and the certified answer rate equals $|\Rset|/|\U|$.

\subsubsection{Why the guarantee is hard to use on new graphs}
\label{sec:obstacle}
The certificate selects a threshold on randomized conformal $p$-values for which the simultaneous upper bound on the false-answer proportion is at most $\alpha$. Accurate high-scoring answers make such a threshold easier to certify. If even the model's most confident answers err more often than $\alpha$, the certificate can rarely accept a threshold, and the certified answer rate stays close to zero. A strictly increasing recalibration leaves the order of the queries, and hence the certified set, unchanged; a gate that reorders queries with further features helps only if some subset of the answers is accurate enough. The obstacle is the accuracy of the model's confident answers, which recalibration cannot change. A gate can only reorder the answers; making more of them accurate requires changing the predictor itself. Under a fixed label budget, however, a predictor update that reads target labels competes with the certificate for the same labels, and a procedure that reuses the calibration labels to optimize its score requires a dedicated correction to retain a guarantee \citep{bai2024optcs}, whereas an update that reads no labels does neither. This coupling between improving the predictor and certifying its answers is what the staged design below removes.

\subsection{Framework overview}
\label{sec:method}

\begin{definition}[Staged decoupling]
\label{def:staged}
A certified-answering procedure on a finite query population is \emph{stage-decoupled} if it runs as an ordered sequence of stages such that: any stage that changes the predictor reads no label; each stage fixes its output before the next stage reads new labels; and the final stage, which issues the certificate, reads only labels that no earlier stage has read and that, given the earlier stages, form a uniform random subset, drawn without replacement, of the queries left after the earlier draws.
\end{definition}

\begin{figure}[!tbp]
  \centering
  \includegraphics{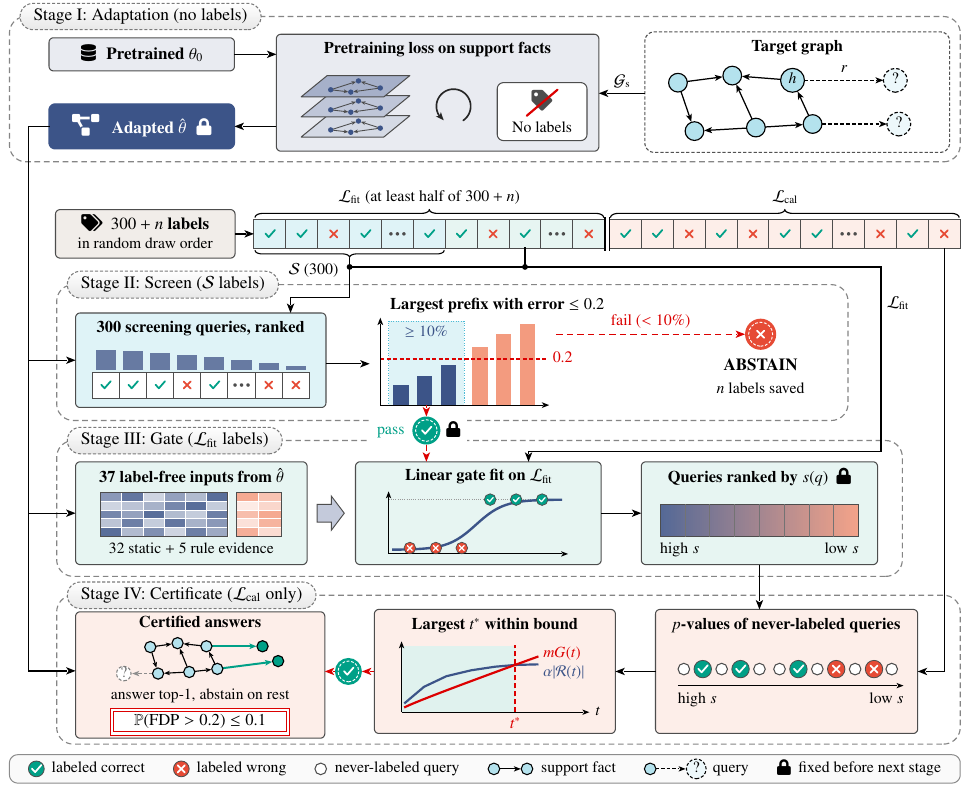}
  \caption{Overview of \method{} in four decoupled stages at total budget $B=n_s+n$, drawn with the values used in our experiments ($n_s=300$, $\kappa=0.1$, $d=37$, $\alpha=0.2$, $\delta=0.1$). Stage~I adapts the backbone on support facts $\Gs$ without labels. Stage~II uses the $n_s$ labeled queries $\Scr$ to screen the graph and abstains if the graph fails. Stage~III fits a linear gate over the $d$ label-free inputs on $\Lfit$, the first $\max(n_s, B/2)$ labels in draw order. Only Stage~IV reads the remaining calibration labels. It combines them with the fixed gate scores to certify answers.}
  \label{fig:hero}
\end{figure}

\method{} instantiates \cref{def:staged} in four stages (\cref{fig:hero,alg:method}) under a total budget of $B=n_s+n$ target labels, with $B$ even and $n_s\le B<N$. First, label-free adaptation (\cref{sec:adapt}) trains the backbone on the support graph alone. It fixes the adapted parameters $\thetahat$ and with them each query's top-1 answer and its error, which we write $e(q)=e_{\thetahat}(q)$ from here on. Second, the confidence screen (\cref{sec:screen}) draws and labels $n_s$ queries $\Scr$, checks whether the adapted model's confident answers are accurate enough, and either stops with $\Rset=\emptyset$ or passes $\Ev=\Pop\setminus\Scr$ forward. On a passing graph, the procedure draws and labels $n$ further queries $\Lab\subset\Ev$ and splits all $B$ labels in acquisition order into a fitting set $\Lfit$ and a calibration set $\Lcal$. Third, the gate (\cref{sec:gate}) combines label-free inputs computed under $\thetahat$ with $\Lfit$ to fix a correctness score for every query. Fourth, the certificate (\cref{sec:certificate}) combines those fixed scores with the calibration labels $\Lcal$, which no earlier stage has read, and outputs $\Rset$. \Cref{sec:guarantee} proves its finite-sample validity.

\begin{algorithm}[t]
\caption{\method{}}
\label{alg:method}
\begin{algorithmic}[1]
\REQUIRE backbone $\theta_0$, support graph $\Gs$, population $\Pop$, label oracle, even budget $B$ with $n_s\le B<N$, level $(\alpha,\delta)$
\STATE $\thetahat\gets$ adapt $\theta_0$ on $\Gs$ with its pretraining loss \eqref{eq:adaptloss} for $I$ updates \eqref{eq:updates} \COMMENT{Stage I: adaptation}
\STATE draw $\Scr\subset\Pop$ uniformly without replacement, $|\Scr|=n_s$; label $\Scr$ to obtain $e(q)$, $q\in\Scr$ \COMMENT{Stage II: screen}
\IF{$\max_\pi\mathrm{cov}_\pi<\kappa$ in \eqref{eq:screen}}
    \RETURN $\emptyset$
\ENDIF
\STATE $\Ev\gets\Pop\setminus\Scr$; compute and normalize $\mathbf{x}(q)\in\mathbb{R}^d$ for $q\in\Pop$ under $\thetahat$ \COMMENT{Stage III: gate}
\STATE draw $\Lab\subset\Ev$ uniformly without replacement in random order, $|\Lab|=n=B-n_s$; label $\Lab$
\STATE form $(\Lfit,\Lcal)$ by \eqref{eq:split}; fit gate on $\Lfit$ and score $s(q)$ by \eqref{eq:gate} \COMMENT{reads only $\Lfit$}
\IF[Stage IV: certificate]{$\Lcal$ or $\U=\Ev\setminus\Lab$ is empty}
    \RETURN $\emptyset$
\ENDIF
\STATE $m\gets|\U|$; compute $p_q$ for $q\in\U$ by \eqref{eq:pvalue} and $G$ from $J$ draws by \eqref{eq:envstat}--\eqref{eq:envelope}
\IF{no $t\in\{p_q:q\in\U\}$ with $t\le 1/2$ satisfies $m\,G(t)\le\alpha\,|\Rset(t)|$}
    \RETURN $\emptyset$
\ENDIF
\STATE compute $t^\ast$ by \eqref{eq:threshold}
\RETURN $\Rset(t^\ast)$, answered with $\hat y_{\thetahat}$; abstain on all other queries
\end{algorithmic}
\end{algorithm}

\subsection{The four stages}
\label{sec:stages}

We describe the four stages in the order of \cref{alg:method}. For each stage we state what it reads, what it computes and what it fixes for the stages that follow.

\subsubsection{Label-free adaptation}
\label{sec:adapt}

At deployment, the support facts $\Gs$ carry the same kind of self-supervision that pretrained the backbone. \method{} therefore trains $\theta_0$ further on $\Gs$ with the backbone's own pretraining objective and no target labels, so that its confident answers can become more accurate (\cref{sec:obstacle}) before any label is spent.

Let $f_\theta(h,r,o)$ be the score (logit) that the backbone with parameters $\theta$ gives a triple $(h,r,o)$. For a support triple $(h,r,o)\in\Gs$, let $(h'_i,r,o'_i)$, $i=1,\dots,K$, be strict negatives, in which the head or the tail is replaced by an entity such that the corrupted triple is not a support fact. The pretraining objectives of the backbones we study, ULTRA \citep{galkin2024ultra}, TRIX \citep{zhang2024trix} and Flock \citep{kim2025flock}, share one form in their released implementations, binary cross-entropy with self-adversarial weights \citep{sun2019rotate}:
\begin{equation}
\label{eq:adaptloss}
\begin{aligned}
\ell_\theta(h,r,o)&=\frac12\Big[\log\big(1+\exp(-f_\theta(h,r,o))\big)+\sum_{i=1}^{K}\omega_i\log\big(1+\exp(f_\theta(h'_i,r,o'_i))\big)\Big], \\[2pt]
\omega_i&=\frac{\exp(f_\theta(h'_i,r,o'_i))}{\sum_{j=1}^{K}\exp(f_\theta(h'_j,r,o'_j))},
\end{aligned}
\end{equation}
where the weights $\omega_i$ are treated as constants in the gradient. Each update averages $\ell_\theta$ over a mini-batch of $b$ support triples. While a batch is scored, its triples are removed from the graph that the backbone reads (in ULTRA, from the message-passing graph together with their inverses), so the model cannot read the answers it is trained to predict.

Adaptation runs for
\begin{equation}
\label{eq:updates}
I=\min\big\{I_{\max},\ n_{\mathrm{ep}}\lceil |\Gs|/b\rceil\big\}
\end{equation}
updates, with all parameters updated and the last checkpoint kept as $\thetahat$. There is no validation set, no early stopping, no per-graph tuning and no label.

\subsubsection{Confidence screen}
\label{sec:screen}

Before it spends the $n$ further labels, \method{} checks whether the adapted model has an accurate confident subset. It draws $\Scr\subset\Pop$ of size $n_s$ uniformly without replacement and labels it. Ranking $\Scr$ by the adapted model's softmax response and, separately, by its score margin, both in decreasing order with ties in sampling order, gives two orders $q^{\pi}_{(1)},\dots,q^{\pi}_{(n_s)}$, each with the prefix coverage
\begin{equation}
\label{eq:screen}
\mathrm{cov}_\pi=\frac{1}{n_s}\max\Big\{j\in\{1,\dots,n_s\}:\ \frac1j\sum_{i=1}^{j}e_{\thetahat}\big(q^{\pi}_{(i)}\big)\le\alpha\Big\},
\end{equation}
where $\mathrm{cov}_\pi=0$ when no $j$ qualifies. The graph passes when $\max_\pi\mathrm{cov}_\pi\ge\kappa$.

On a graph that fails, \method{} stops after these $n_s$ labels and answers nothing, which saves the remaining budget. The screening queries leave the population before anything else is drawn; on a passing graph their labels are reused to fit the gate and never enter the certificate. The screen is an early exit that reads the adapted model's own confidence, not the gate: the guarantee does not rely on it, and a graph that fails it may still be one on which the gate would certify answers.

\subsubsection{Gate}
\label{sec:gate}

A single confidence score uses only the backbone's output scores for a query. The gate adds what the support graph says about the query and its predicted answer, with the aim of ranking accurate answers ahead of wrong ones (\cref{sec:obstacle}). It represents each query $q\in\Pop$ by $d$ label-free inputs computed with the adapted model, in two groups:
\begin{itemize}
    \item \emph{static features} of the score vector and of the support graph around the anchor and the predicted answer: softmax response, margin and entropy of the filtered softmax; probability mass on, and score gap to, answers already known from the support facts; degrees of the anchor and frequency of the query relation; whether the anchor and the predicted answer each already take part in a fact of the query relation; personalized PageRank of the answer from the anchor; and counts of short connecting paths and of their relation templates (the \hyperref[app:features]{supplementary material} lists all of them);
    \item \emph{rule evidence}: for each of the top-ranked candidates, its evidence is the best confidence among short relation-path templates that reach it from the anchor, measured on the support graph as partial-completeness confidence with pseudo-negatives \citep{galarraga2015amie,meilicke2019anyburl}. The columns are the top-ranked candidate's evidence, its margins over the runner-up and over the best of the other candidates, and indicators that the top-1 carries the strongest positive evidence or no positive evidence at all. Related evidence has been used to combine rule-based and embedding predictions \citep{meilicke2021naive}.
\end{itemize}

Normalization uses the full query population $\Pop$, including $\Scr$, and reads no labels. Each continuous static input is replaced by its midrank among the available values in $\Pop$ divided by their count; unavailable entries stay zero, and binary and one-hot static inputs keep their values. Each rule-evidence column uses its midrank within $\Pop$ divided by $N$. These within-population quantiles put every graph's static features on the scale of the fallback gate below, trained on the pretraining graphs. Stacking the two groups yields $\mathbf{x}(q)\in\mathbb{R}^d$.

On a passing graph, the queries outside the screening sample form $\Ev=\Pop\setminus\Scr$, and $\Lab$ is a uniform sample of $\Ev$ of size $n=B-n_s$ drawn without replacement in random order. With $k=\max(0,\,B/2-n_s)$, all $B$ labeled queries are split as
\begin{equation}
\label{eq:split}
\Lfit=\Scr\cup\{\text{the first } k \text{ draws of } \Lab\},\qquad \Lcal=\Lab\setminus\Lfit,\qquad n_c=|\Lcal|=n-k,
\end{equation}
so the gate uses the first $\max(n_s,B/2)$ labels in acquisition order. With $\mu_j$ and $\nu_j$ denoting the mean and standard deviation of input $j$ over $\Lfit$ (setting $\nu_j=1$ when input $j$ is constant on $\Lfit$), let $z_j(q)=\min\{\tau,\max\{-\tau,(x_j(q)-\mu_j)/\nu_j\}\}$, and let $y_q=1$ when the top-1 answer of $q$ under $\thetahat$ is correct and $y_q=-1$ otherwise. The gate solves
\begin{equation}
\label{eq:gate}
\begin{aligned}
(\mathbf{w},w_0)&=\arg\min_{\mathbf{w},\,w_0}\ \frac12\|\mathbf{w}\|_2^2+C\sum_{q\in\Lfit}\log\Big(1+\exp\big(-y_q(\mathbf{w}^{\top}\mathbf{z}(q)+w_0)\big)\Big), \\[2pt]
s(q)&=\frac{1}{1+\exp\big(-(\mathbf{w}^{\top}\mathbf{z}(q)+w_0)\big)} ,
\end{aligned}
\end{equation}
where $s(q)$ is the predicted probability that the top-1 answer is correct. If $\Lfit$ contains a single class, the gate falls back to a static-feature gate trained on the pretraining graphs, and the certificate still uses $\Lcal$ alone.

\subsubsection{Certificate}
\label{sec:certificate}

The gate ranks the queries without an error bound, and bounding all cutoffs at once lets us choose the largest admissible cutoff from the data. Let $\U=\Ev\setminus\Lab$ be the never-labeled queries and $m=|\U|$. We order the queries of $\Ev$ by $s(q)$, breaking ties with an independent uniform key. For each $q\in\U$, the randomized conformal $p$-value counts the labeled errors ranked above $q$,
\begin{equation}
\label{eq:pvalue}
p_q=\frac{\big|\{c\in\Lcal: e(c)=1,\ c \text{ ranked above } q\}\big|+V_q}{n_c+1},\qquad V_q\sim\mathrm{Unif}(0,1),
\end{equation}
which is conformal selection with the clipped score \citep{jin2023selection}. The $V_q$ are independent uniforms drawn independently of the label draws, tie-breaking keys and reference samples, and each cutoff $t$ defines the candidate answer set $\Rset(t)=\{q\in\U:p_q\le t\}$.

When the calibration and never-labeled queries are exchangeable, the empirical distribution function $F$ of the oracle $p$-values (computed with the unknown labels of $\U$) follows a law that depends only on $(n_c,m)$ \citep{song2026everywhere}. We draw $J$ reference samples $F_1,\dots,F_J$ from this law, afresh for every certificate. With $t_0=1/(n_c+1)$, we compute
\begin{equation}
\label{eq:envstat}
T(F)=\sup_{t\in[t_0,1/2]}\frac{F(t)-t}{\sqrt{t(1-t)}},
\end{equation}
let $\hat T$ be the $\lceil(1-\delta)(J+1)\rceil$-th smallest of $T(F_1),\dots,T(F_J)$ ($\hat T=\infty$ if this index exceeds $J$), and define the simultaneous envelope
\begin{equation}
\label{eq:envelope}
G(t)=\min\big\{1,\ t+\hat T\sqrt{t(1-t)}\big\}\ \text{ for } t\in[t_0,1/2],\qquad G(t)=G(t_0)\ \text{ for } t<t_0 .
\end{equation}
With probability at least $1-\delta$, $\FDP(\Rset(t))\le m\,G(t)/\max(1,|\Rset(t)|)$ holds simultaneously for $0\le t\le 1/2$.

The deployed threshold is the largest admissible $p$-value cutoff,
\begin{equation}
\label{eq:threshold}
t^\ast=\max\big\{t\in\{p_q:q\in\U\}:\ t\le 1/2,\ m\,G(t)\le\alpha\,|\Rset(t)|\big\},
\end{equation}
returning $\Rset=\Rset(t^\ast)$, and \method{} answers nothing when no such $t$ exists or when $\Lcal$ or $\U$ is empty.

\subsection{Theoretical guarantee and complexity}
\label{sec:guarantee}

The next proposition shows that staged decoupling guarantees finite-sample false-answer control on $\U$ for any fixed graph, population and screening size $n_s$.

\begin{proposition}[Validity]
\label{prop:validity}
Fix a population $\Pop$ and its support graph $\Gs$. Suppose that:
\begin{enumerate}
    \item[(i)] the adapted parameters $\thetahat$ depend only on $\Gs$ and on randomness independent of the labels;
    \item[(ii)] $\Scr$ is a uniform random subset of $\Pop$ of size $n_s$;
    \item[(iii)] given $\thetahat$ and $\Scr$, $\Lab$ is drawn from $\Ev=\Pop\setminus\Scr$ uniformly without replacement and in uniformly random order, with $\Lcal$ its last $n_c$ draws; and
    \item[(iv)] the scores on $\Ev\setminus\Lfit$ are functions of $\thetahat$, $\Gs$, $\Pop$ and the labeled pairs in $\Lfit$, which consists of $\Scr$ and the first $n-n_c$ draws.
\end{enumerate}
Then the set $\Rset$ returned by \method{} satisfies $\Prob(\FDP(\Rset)>\alpha)\le\delta$.
\end{proposition}

\begin{proof}[Proof sketch]
Condition on $\thetahat$, $\Scr$ and $\Lfit$. If the screen fails, $\Rset$ is empty. Otherwise the score is a fixed function on $\Ev'=\Ev\setminus\Lfit$, and $\Lcal$ is a uniform random subset of $\Ev'$, so the calibration and never-labeled queries are exchangeable given the finite set $\Ev'$. This is the setting of Theorem 6.4 of \citet{song2026everywhere} with the clipped score: their Lemma 6.3 bounds the wrong answers in $\Rset(t)$ by the number of oracle $p$-values at most $t$, and their Theorem 4.1 makes the Monte Carlo envelope valid jointly over the data and the reference draws. On the resulting event of probability at least $1-\delta$, the deployed threshold gives $\FDP(\Rset(t^\ast))\le mG(t^\ast)/|\Rset(t^\ast)|\le\alpha$. Averaging over the conditioning gives the claim. The \hyperref[app:proof]{supplementary material} gives the details.
\end{proof}

In the terms of \cref{def:staged}, a change to the first three stages that keeps the hypotheses of the proposition above, which restrict only what each stage reads and how the labels are drawn, preserves this conditional exchangeability and hence the guarantee. Such a change can alter which answers are given, whether the screen passes and how many answers are certified, never the error bound. Our experiments rely on this when they compare variants of the first three stages under the same guarantee.

As for cost, \cref{alg:method} shows that adaptation runs once per target graph for $I\le I_{\max}$ updates of the backbone, independent of the number of queries $N$ and of the label budget $B$. One forward pass of the adapted backbone per query, together with label-free structural and rule-evidence extraction on $\Gs$, gives the top-1 answers and the gate inputs, and both the adapted checkpoint $\thetahat$ and the normalized inputs $\mathbf{x}(q)$ are reused across budgets and deployments. At deployment, the gate fits $d+1$ coefficients on at most $\max(n_s,B/2)$ labeled queries, and the certificate sorts the queries of $\Ev$ and draws $J$ reference samples, sorting $n_c+m$ values per sample, in $O\big(J(n_c+m)\log(n_c+m)\big)$ time in all. \Cref{sec:cost} reports measured runtimes.

\section{Experiments}
\label{sec:experiments}

The experiments address four questions. At equal label budgets, how does \method{} compare with selection on the unmodified backbone and with adapted confidence, fine-tuning and rules (\cref{sec:confirm})? How does each stage affect the certified answers, and how sensitive are the results to the budget, the target bound and violation tolerance, the adaptation recipe, the certificate and the support graph (\cref{sec:ablation})? How do the results extend to other backbones, benchmarks and larger query pools, and what does adaptation do to ranking quality (\cref{sec:scope})? Are the empirical violation rates within the guarantee, and what does the pipeline cost (\cref{sec:validcost})? \Cref{sec:protocol} first describes the setup.

\subsection{Experimental setup}
\label{sec:protocol}

\subsubsection{Datasets}
\Cref{tab:datasets} lists the twenty-four unseen graph families of our two panels together with the standard benchmark and large-pool groups (Supplementary~\cref{app:data}). All panel families come from public releases outside the pretraining families (Freebase, WordNet, Wikidata). From each family, the InGram generator \citep{lee2023ingram} produced up to three fully inductive splits with new entities at inference, targeting half, three quarters or all inference triples on new relations. The generator uses the settings of FB15k-237 (FB) or NELL-995 (NL), selected by source-graph mean degree. The suffix in NL-50, for example, denotes a target of 50\% of inference triples on relations absent from training. For each family and target share on the two panels, we tried up to ten generator seeds and kept the first split with a new relation at inference and at least 1,839 distinct test queries. We capped the query pool at 3,000 per graph.

This procedure yielded 29 graphs on the initial panel, plus 26, 25 and 27 regenerated graphs on Replicates 1 to 3 from subsequent qualifying seeds. The new-family panel added 28 graphs across twelve further unseen families chosen in fixed order from 21 desk-screened candidates, where the World Bank Temporary Trade Barriers Database \citep{bown2025ttbd} yielded no qualifying split. We also evaluated 27 published benchmark graphs and 13 medium InGram splits generated from transductive benchmark source graphs. We evaluated 23 enlarged pools and 18 generated 20,000-query pools, each of the latter paired with a 3,000-query prefix.

\begin{table}[!tbp]
\centering
\caption{Datasets: the twenty-four unseen graph families of the two panels after conversion to triples, and the benchmark and large-pool groups. Relations, entities and triples describe the source graph before splitting. Mean degree is computed on the largest connected component for both panels. Set.\ is the InGram setting. EDA denotes electronic design automation, OSM denotes OpenStreetMap, CAD denotes computer-aided design, and KG denotes a knowledge graph. Dashes mark source-graph statistics absent from the benchmark evaluation records.}
\label{tab:datasets}
\footnotesize
\setlength{\tabcolsep}{4.2pt}
\begin{tabular}{l l rrr r c r}
\toprule
Family or group & Domain and source & Rel. & Entities & Triples & Deg. & Set. & Graphs \\
\midrule
\multicolumn{8}{l}{\emph{Initial panel (12 unseen families, 29 graphs; Replicates 1--3 regenerate 26, 25 and 27 graphs)}} \\
Congress & US Congress bills \citep{govinfo2026billstatus,congresslegislators2026} & 23 & 25{,}646 & 344{,}497 & 26.87 & FB & 3 \\
Sodir & Offshore petroleum \citep{sodir2026factpages} & 34 & 14{,}813 & 76{,}474 & 10.42 & NL & 2 \\
Kconfig & Linux kernel config.\ \citep{linux2026kconfig} & 12 & 24{,}061 & 127{,}527 & 10.60 & NL & 2 \\
CDDA & Open-source game \citep{cdda2026release} & 38 & 18{,}867 & 92{,}706 & 10.40 & NL & 3 \\
CORDIS & EU R\&D grants \citep{cordis2026h2020} & 12 & 83{,}766 & 442{,}268 & 10.56 & NL & 3 \\
DGCP & Public procurement \citep{dgcp2026ocds} & 97 & 11{,}397 & 131{,}912 & 23.17 & FB & 3 \\
\bottomrule
\end{tabular}
\end{table}

\subsubsection{Baselines}
We group the baselines into five categories (Supplementary Sections~\ref{app:baselines} to~\ref{app:rules}). First, four confidence scores run on the unmodified backbone: softmax response (SR, to which a query-level adaptation of neighborhood score diffusion \citep{zargarbashi2023daps} reduces here), score margin, temperature-scaled softmax calibrated on the pretraining graphs \citep{guo2017calibration}, and checkpoint disagreement from ULTRA's four-graph checkpoint. Second, four learned gates run on the unmodified backbone: a \emph{source gate} trained on the three pretraining graphs over the 32 static features, a \emph{target static gate} over those static features fit and calibrated on target labels, a source-trained correctness classifier over all 37 gate inputs \citep{kamath2020selective}, and the source gate reweighted by selective kernel mean matching (KMM) \citep{huang2006kmm,laghuvarapu2026kmmcp}, which uses unlabeled target features. The source gate and the target static gate form the two \emph{gate baselines}. The target static gate follows the sample-splitting design of Conformal Alignment \citep{gui2024conformal}, with our certificate in place of its selection rule. The remaining three categories change or replace the predictor: the adapted model's own confidence scores (softmax response, score margin and temperature-scaled softmax), ULTRA's published fine-tuning on each dataset's training graph followed by the same certificate, and one-hop rules learned on the support graph \citep{meilicke2026simple} ranked by AnyBURL max+ aggregation \citep{meilicke2019anyburl}. The rule baseline has four scorers and was evaluated under both protocols defined below, on graphs that passed the shared fixed screen and without screening at the same total label budget.

\subsubsection{Evaluation protocol and metrics}
For full-pool policy comparisons, each repetition reports the certified answer rate $|\Rset|/(N-B)$ defined in \cref{sec:setup}. The main equal-budget comparison includes every generated graph of the five panel sets, whether or not it passed the offline eligibility check described below. A failed screen stops after 300 labels and returns no answers. Panel set averages weight graphs equally within families and families equally within sets. Benchmark tier means weight each evaluated graph equally. As a secondary measure on $\U$, we use the area under the risk--coverage curve (AURC) of each method's score, the average error rate among the answered queries when queries are answered in score order \citep{geifman2019bias}. Ranking quality is reported as filtered mean reciprocal rank (MRR) and Hits@10, with all other known true answers removed from the candidates.

Under the \emph{equal-budget protocol}, each method spends at most $B$ labels end to end. The equal-budget panel comparisons used 200 paired random query orders, with the 300-label screen redrawn in each repetition. Unscreened confidence scores, source-trained gates and rule scorers use all target labels for calibration, and unscreened target gates split them evenly between fitting and calibration. For each labeled target query, \method{} and the four learned gates on the unmodified backbone use only $e(q)$ for one model's top-1 answer. Fine-tuning pipelines that select checkpoints by filtered MRR use the answer sets themselves. Under the \emph{shared-screen protocol}, methods run conditionally on a fixed screen that passed on an eligible graph, where $N-B$ equals $|\U|$ and all methods share the 300 screening labels plus the same further labels. For each graph and budget, we choose the \emph{best gate baseline} with hindsight. We take the gate baseline with the higher mean certified answer rate over draws and the target static gate on ties.

The preregistered initial evaluation ran once under the shared-screen protocol. Under the \emph{original split}, screening labels decided only whether to continue, gate inputs were normalized over the queries left after screening, and the further labels were split evenly between fitting and calibration. The original split differed from \method{} in both label allocation and normalization scope. At both budgets, the effect criterion included a family gain of at least five percentage points over the best gate baseline with positive one-sided lower bounds. The cost criterion limited deployment time relative to that baseline. A separate utility endpoint required a family-average certified answer rate of at least 20\% at 1{,}300 labels. Supplementary~\cref{tab:app-verdict} lists every condition.

For the panels, offline eligibility used held-out answers (adapted top-1 error below 0.8 and $N\ge 1{,}839$), and the screen uses the adapted model's own confidence, so screened graphs favor graphs where adaptation helps. Of the 29 initial-panel graphs, 26 were eligible and 14 passed the screen across eight of the twelve families. The registered family decision therefore applied to eight families.

After the initial preregistered evaluation, we compared three allocations that reused screening labels for gate fitting. A rule fixed before this equal-budget comparison selected \method{}'s allocation on the 80 graphs of the initial panel and Replicates 1 and 2 (Supplementary~\cref{tab:app-select}). Two prospective evaluations were then fixed in advance and each run once under the equal-budget protocol at $B=800$ and $1{,}300$: Replicate 3 (27 regenerated graphs of the original families) and the new-family panel (28 graphs of twelve new families). Each was to be confirmed if the lower 95\% bounds of \method{}'s family-averaged gains over the original split and over the best gate baseline were above zero at both budgets and none of the violation tests for \method{} rejected the null hypothesis.

Two-sided 95\% $t$ intervals over the paired draws are conditional on the fixed graphs and stored adapted checkpoints. They reflect label and certificate sampling, plus screen sampling under the equal-budget protocol, and do not estimate variation across new families or fresh adaptations. Certificate violations ($\FDP(\Rset)>\alpha$) are tested per method, graph and budget with exact binomial tests against $\delta$, Holm-adjusted \citep{holm1979simple} within each experiment block at family-wise error rate 0.10.

\subsubsection{Implementation details}
Primary experiments use ULTRA's released three-graph checkpoint \citep{galkin2024ultra}, pretrained on FB15k-237 \citep{toutanova2015observed}, WN18RR \citep{dettmers2018conve} and CoDEx-M \citep{safavi2020codex}. Support-graph adaptation (\cref{sec:adapt}) updates all 168,705 parameters with $K=256$ strict negatives per support triple and self-adversarial temperature 1, using AdamW at learning rate $5\times10^{-4}$, batch size $b=16$, $n_{\mathrm{ep}}=3$ passes and the cap $I_{\max}=4{,}000$, at seed 0 by default and at seeds 1 and 2 on the 14 screened initial-panel graphs. The confidence screen (\cref{sec:screen}) uses $n_s=300$ screening queries and the coverage threshold $\kappa=0.1$. The gate (\cref{sec:gate}) takes $d=37$ normalized inputs: 32 static features, with connecting paths up to length three, and five rule-evidence columns, computed over the top 10 candidates from relation-path templates of length at most three with five pseudo-negatives (Supplementary~\cref{app:features}). It uses the clipping bound $\tau=6$ and inverse regularization strength $C=1$, and the label split \eqref{eq:split} gives 300 fitting and 100 calibration labels at $B=400$ and equal halves of 400 or 650 labels at $B=800$ or $1{,}300$. The single-class fallback to the source gate never occurred for \method{}. Except in the sensitivity analysis of \cref{sec:sens}, the screen and the finite-population certificate (\cref{sec:certificate}) use $\alpha=0.2$, and the certificate uses $\delta=0.1$. The certificate takes $J=999$ fresh Monte Carlo reference draws, with paired random streams across methods. Backbone generalization tests use the released TRIX \citep{zhang2024trix} and Flock \citep{kim2025flock} checkpoints, pretrained on the same three graphs, and adapt them with their own objectives, which have the form of \eqref{eq:adaptloss}, and the same recipe (Supplementary~\cref{app:variants}). Adaptation and model inference ran on NVIDIA H100 PCIe GPUs, while gate fitting, rule baselines and certification ran on CPUs (Supplementary~\cref{app:implementation}).

\subsection{Main results}
\label{sec:confirm}

\subsubsection{Equal-budget comparison across graph sets}
\label{sec:named}
\Cref{tab:alloc} reports family-averaged certified answer rates on ULTRA under the equal-budget protocol at total budgets of $B=800$ and $1{,}300$ labels. At both budgets, \method{} exceeded the original split and the best gate baseline in all five set averages. Every paired 95\% interval for these two differences lay above zero, and both prospective evaluations met their prespecified criterion. On the new-family panel, whose equal-budget protocol fixed three unmodified-backbone baselines in advance, \method{} also had a higher observed rate than each of the three. Against the best gate baseline, the prospective family-averaged gains were $+1.49$ and $+1.66$ percentage points on Replicate 3 and $+6.05$ and $+6.30$ points on the new-family panel.

\begin{table}[!tbp]
\centering
\caption{Family-averaged certified answer rate (\%) under the equal-budget protocol on ULTRA at total budgets $B=800$ and $1{,}300$ labels across all generated graphs (200 repetitions with the screen redrawn). The method rows compare the \method{} allocation and the original split with unmodified-backbone baselines. Bold marks the largest displayed single-method rate. Dashes mark baselines that were outside the equal-budget protocol of the new-family panel and were not run there later; intervals are paired two-sided 95\% $t$ intervals in percentage points.}
\label{tab:alloc}
\footnotesize
\setlength{\tabcolsep}{2.2pt}
\begin{tabular}{l rr rr rr rr rr}
\toprule
 & \multicolumn{6}{c}{Allocation selection (80 graphs)} & \multicolumn{4}{c}{Prospective evaluation} \\
\cmidrule(lr){2-7}\cmidrule(lr){8-11}
 & \multicolumn{2}{c}{Initial panel} & \multicolumn{2}{c}{Replicate 1} & \multicolumn{2}{c}{Replicate 2} & \multicolumn{2}{c}{Replicate 3 (27)} & \multicolumn{2}{c}{New-family panel (28)} \\
\cmidrule(lr){2-3}\cmidrule(lr){4-5}\cmidrule(lr){6-7}\cmidrule(lr){8-9}\cmidrule(lr){10-11}
Method & 800 & 1{,}300 & 800 & 1{,}300 & 800 & 1{,}300 & 800 & 1{,}300 & 800 & 1{,}300 \\
\midrule
Softmax response & 3.02 & 3.14 & 4.92 & 5.40 & 5.44 & 5.61 & 1.43 & 1.49 & 8.77 & 8.54 \\
Score margin & 2.50 & 2.62 & 4.10 & 4.27 & 5.33 & 5.42 & 0.74 & 0.77 & \textendash{} & \textendash{} \\
Source-calibrated temperature & 2.65 & 2.79 & 5.08 & 5.31 & 5.61 & 5.76 & 2.02 & 2.26 & \textendash{} & \textendash{} \\
Checkpoint disagreement & 2.26 & 2.42 & 4.66 & 5.05 & 5.87 & 6.01 & 2.03 & 2.10 & \textendash{} & \textendash{} \\
Source gate & 2.36 & 2.36 & 4.88 & 5.19 & 4.89 & 4.96 & 1.19 & 1.38 & 7.99 & 7.91 \\
\bottomrule
\end{tabular}
\end{table}

The comparison against all eight unmodified-backbone baselines on Replicate 3 was run after the confirmation and is descriptive. Across the four panel-family sets at both budgets, \method{} exceeded each individual unmodified-backbone baseline by $+1.45$ to $+12.05$ points (Supplementary~\cref{tab:app-s34-named}).

\subsubsection{Per-family distribution of gains}
\Cref{tab:per-family} shows per-family certified answer rates across the twelve families of the initial panel and the twelve families of the new-family panel. Large gains were concentrated in a few families, and typical family gains were modest. FCDO and KiCad together accounted for 75.4\% of the new-family mean gain over the best gate baseline at 800 labels and 72.9\% at 1,300 labels, where Graceful17 and LDraw fell below that baseline. Median family gains on the new-family panel were $0.75$ and $1.39$ points. On Replicate 3, median family gains were $0.09$ and $0.15$ points, and intervals favored the best gate baseline on Neotoma, Cinema Context and Macrostrat at one or both budgets (Supplementary~\cref{tab:app-r3-fam}).

The frozen KiCad parser dropped 360 passive-pin facts where connector descriptions contained a pin-number substring. Excluding KiCad with hindsight left both paired confirmation differences on the remaining eleven families with positive lower 95\% bounds at both budgets ($+5.42$ and $+5.76$ points over the best gate baseline; Supplementary~\cref{tab:app-nf6-fam}). The effect of regenerating KiCad with those facts restored was not measured.

\begin{table}[!tbp]
\centering
\caption{Per-family certified answer rates (\%) and paired differences (percentage points) between \method{} and the best gate baseline under the equal-budget protocol on ULTRA at total budgets $B=800$ and $1{,}300$ labels (200 repetitions). $^{\dagger}$: the two-sided 95\% interval includes zero before rounding.}
\label{tab:per-family}
\footnotesize
\begin{tabular}{l rr rr rr}
\toprule
 & \multicolumn{2}{c}{Best gate baseline} & \multicolumn{2}{c}{\method{}} & \multicolumn{2}{c}{\method{} $-$ baseline} \\
\cmidrule(lr){2-3}\cmidrule(lr){4-5}\cmidrule(lr){6-7}
Family & 800 & 1{,}300 & 800 & 1{,}300 & 800 & 1{,}300 \\
\midrule
\multicolumn{7}{l}{\emph{Initial panel (allocation selection; 12 families, 29 graphs)}} \\
Congress & 0.01 & 0.06 & 0.00 & 0.00 & $-$0.01$^{\dagger}$ & $-$0.06 \\
Sodir & 8.75 & 10.82 & 15.38 & 16.91 & +6.63 & +6.09 \\
Kconfig & 5.67 & 8.38 & 18.67 & 19.60 & +13.00 & +11.23 \\
CDDA & 0.46 & 0.60 & 2.51 & 3.84 & +2.05 & +3.24 \\
CORDIS & 36.40 & 38.76 & 41.56 & 43.56 & +5.16 & +4.80 \\
\bottomrule
\end{tabular}
\end{table}

\subsubsection{Initial preregistered evaluation}
\label{sec:main}
\Cref{tab:main} reports the first, preregistered evaluation on the 14 screened graphs across the eight passing families of the initial panel, using the original split under the shared-screen protocol at $B=800$ and $1{,}300$. Six of the eight screened families met the registered effect and deployment-cost criteria at both budgets. Their gains over the best gate baseline ranged from 5.06 to 31.90 percentage points. Five also reached the registered certified answer rate of 20\% at 1{,}300 labels. In all eight families the original split had a lower AURC than the target static gate, and each family's largest deployment-time ratio to the best gate baseline was 0.80 to 0.86, with adaptation excluded and the shared screen charged to both (Supplementary~\cref{tab:app-verdict}). CDDA gained at both budgets ($+3.08$ and $+7.51$ points) but missed the five-point threshold at 800 labels. On Macrostrat, no method in \cref{tab:main} certified more than 1.16\% at either budget. No eligible graph from Congress, Cinema Context, Erasmus+ or Theatre passed the fixed screen.

\begin{table}[!tbp]
\centering
\caption{Initial preregistered evaluation under the original split and the shared-screen protocol on the 14 screened initial-panel graphs on ULTRA at total budgets $B=800$ and $1{,}300$ labels (200 draws). Graphs: screened / eligible. A check mark denotes satisfaction of the registered effect and deployment-cost criteria at both budgets. Rates are percentages and gains are percentage points. `Best of eight' is the highest family mean in the descriptive follow-up.}
\label{tab:main}
\footnotesize
\begin{tabular}{lc rr rr rr c rr}
\toprule
 & & \multicolumn{2}{c}{Original split} & \multicolumn{2}{c}{Best gate baseline} & \multicolumn{2}{c}{Gain} & & \multicolumn{2}{c}{Best of eight} \\
\cmidrule(lr){3-4}\cmidrule(lr){5-6}\cmidrule(lr){7-8}\cmidrule(lr){10-11}
Family & Graphs & 800 & 1{,}300 & 800 & 1{,}300 & 800 & 1{,}300 & Met & 800 & 1{,}300 \\
\midrule
Sodir & 2/2 & 10.95 & 15.63 & 5.02 & 9.29 & +5.93 & +6.34 & $\checkmark$ & 4.92 & 9.29 \\
Kconfig & 1/1 & 33.24 & 38.19 & 7.32 & 13.84 & +25.91 & +24.35 & $\checkmark$ & 7.32 & 13.84 \\
CDDA & 1/3 & 4.05 & 8.92 & 0.97 & 1.42 & +3.08 & +7.51 & $\times$ & 0.97 & 1.42 \\
CORDIS & 3/3 & 37.53 & 42.34 & 31.29 & 37.08 & +6.25 & +5.26 & $\checkmark$ & 31.29 & 37.08 \\
DGCP & 1/3 & 12.12 & 23.75 & 7.07 & 12.13 & +5.06 & +11.62 & $\checkmark$ & 7.07 & 12.13 \\
EU ETS & 2/3 & 16.26 & 20.09 & 6.25 & 10.75 & +10.01 & +9.34 & $\checkmark$ & 8.14 & 9.69 \\
Neotoma & 2/2 & 31.07 & 36.59 & 2.07 & 4.69 & +29.00 & +31.90 & $\checkmark$ & 5.64 & 6.54 \\
Macrostrat & 2/3 & 0.22 & 0.09 & 0.09 & 0.05 & +0.12 & +0.05 & $\times$ & 0.52 & 1.16 \\
\bottomrule
\end{tabular}
\end{table}

\subsubsection{Baselines that change or replace the predictor}
\label{sec:alternatives}

\begin{table}[!tbp]
\centering
\caption{Family-averaged differences in certified answer rate on ULTRA (\method{} minus alternative, percentage points), with paired two-sided 95\% intervals over 200 repetitions. Equal-budget comparisons use 400, 800 or 1{,}300 target labels.}
\label{tab:alt}
\footnotesize
\setlength{\tabcolsep}{2.0pt}
\begin{tabular}{@{}l r rrrrr@{}}
\toprule
\method{} minus alternative & $B$ & Initial panel & Replicate 1 & Replicate 2 & Replicate 3 & New-family panel \\
\midrule
\multicolumn{7}{l}{\emph{Adapted confidence and one-hop rules (12 families per set)}} \\
\multicolumn{7}{l}{\emph{Temperature scores available on 40 previously screened graphs across three sets, eight families per set.}} \\
Adapted softmax response & 400 & $-$1.52 {\scriptsize [$-$1.71,$-$1.34]} & $-$3.07 {\scriptsize [$-$3.29,$-$2.84]} & $-$1.81 {\scriptsize [$-$1.98,$-$1.63]} & $-$2.29 {\scriptsize [$-$2.50,$-$2.07]} & \textendash{} \\
 & 800 & +1.54 {\scriptsize [1.41,1.68]} & +0.16 {\scriptsize [0.02,0.29]} & +0.89 {\scriptsize [0.77,1.00]} & +0.56 {\scriptsize [0.42,0.71]} & +6.75 {\scriptsize [6.58,6.92]} \\
 & 1{,}300 & +2.25 {\scriptsize [2.11,2.39]} & +0.86 {\scriptsize [0.74,0.97]} & +1.05 {\scriptsize [0.94,1.15]} & +1.21 {\scriptsize [1.10,1.31]} & +7.81 {\scriptsize [7.63,7.98]} \\
Adapted score margin & 400 & $-$0.90 {\scriptsize [$-$1.08,$-$0.71]} & $-$2.73 {\scriptsize [$-$2.95,$-$2.51]} & $-$1.11 {\scriptsize [$-$1.28,$-$0.94]} & $-$2.87 {\scriptsize [$-$3.09,$-$2.65]} & \textendash{} \\
 & 800 & +2.34 {\scriptsize [2.21,2.47]} & +0.81 {\scriptsize [0.68,0.93]} & +1.54 {\scriptsize [1.42,1.65]} & +0.05$^{\dagger}$ {\scriptsize [$-$0.08,0.18]} & \textendash{} \\
\bottomrule
\end{tabular}

\vspace{2pt}
\begin{minipage}{\textwidth}
\footnotesize
Each best alternative is chosen within family and setting. Dashes mark combinations not run or without a paired contrast record; on the new-family panel, adapted softmax response certified 15.53\% and 15.80\% and adapted score margin certified 15.21\% and 15.44\% at $B=800$ and $1{,}300$. $^{\dagger}$: two-sided 95\% interval includes zero.
\end{minipage}
\end{table}

\Cref{tab:alt} compares \method{} under the equal-budget protocol against alternatives that also adapt, fine-tune or replace the backbone across $B=400$, $800$ and $1{,}300$ (Supplementary~\cref{tab:app-s34-alt}). Unscreened confidence scores on the adapted backbone use all $B$ labels for certification. At 400 labels, the better of adapted softmax response and margin led in most family comparisons and in all four evaluated set averages. At both larger budgets, \method{} exceeded adapted softmax response in all five set averages, although adapted confidence still led in some families. The best of the three adapted scores also led in the eight-family average on the 11 Replicate 2 graphs with temperature scores.

Supervised fine-tuning of ULTRA on each dataset's training graph was evaluated at $B=800$ and $1{,}300$ on CORDIS, EU ETS and Neotoma under batch sizes 64 and 16 (Supplementary Tables~\ref{tab:app-s34-ft} and~\ref{tab:app-s34-ft-seeds}). Some in-budget pipelines used drawn target labels to select a checkpoint. Across the ten evaluated batch-size, set and seed settings, the three-family mean favored \method{} at both budgets, by 2.18 to 14.70 percentage points. Both batch sizes ran at three seeds on the initial panel and at seed 0 on Replicates 1 and 2. EU ETS consistently favored \method{}, while CORDIS and Neotoma gave mixed results. With extra validation labels for checkpoint selection, the corresponding gains were 2.17 to 14.51 points. In that comparison, `never labeled' refers only to the sampled target labels. Published validation rankings filter test positives, and validation queries can overlap test queries.

Across the initial panel and its three replicates, \method{}'s set-average advantage ranged from 0.77 to 8.01 points against the best of four rule scorers and from 0.86 to 8.55 points against the prespecified scorer, the top-1 rule confidence with five pseudo-negatives. On the screened graphs, the rule predictors also had lower mean filtered MRR than unmodified ULTRA (Supplementary~\cref{tab:app-rule-rank}).

\subsection{Ablation and sensitivity analysis}
\label{sec:ablation}

\subsubsection{Stage-wise ablation}
\label{sec:attribution}

\begin{figure}[!tbp]
  \centering
  \includegraphics[width=\textwidth]{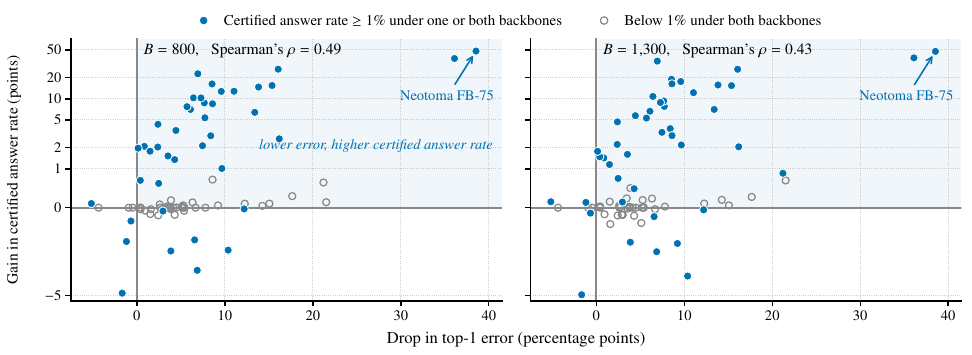}
  \caption{Unscreened adaptation effect across the 80 generated graphs of the initial panel and Replicates 1 and 2 under the equal-budget protocol at total budgets $B=800$ and $1{,}300$ labels (200 repetitions, equal split between gate fitting and calibration, no screen). Each point is one graph: drop in top-1 error from adaptation versus gain in certified answer rate over the same gate on the unmodified ULTRA backbone. The vertical axis uses symmetric logarithmic scaling beyond $\pm 1$ percentage point.}
  \label{fig:adaptation}
\end{figure}

\begin{figure}[!tbp]
  \centering
  \includegraphics[width=\textwidth]{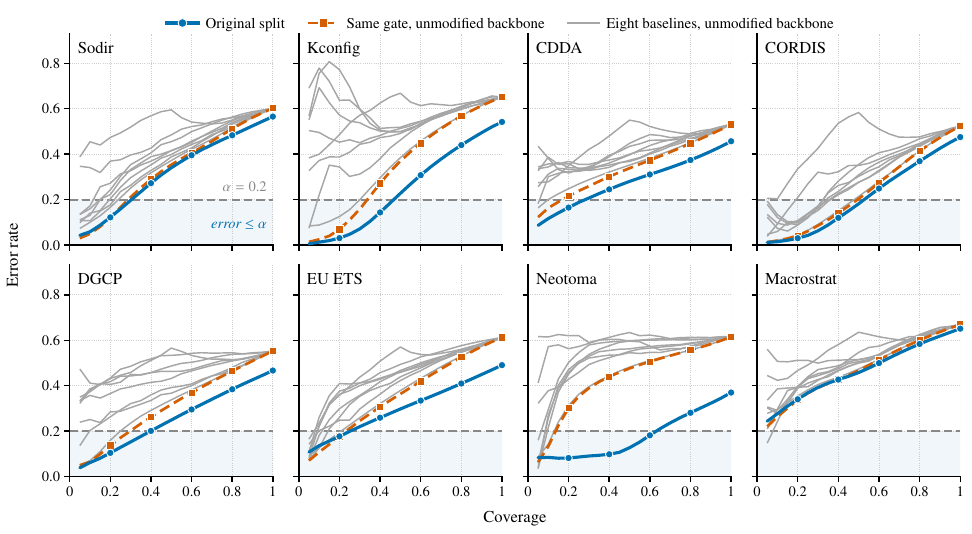}
  \caption{Risk--coverage curves on never-labeled queries of the 14 screened initial-panel graphs, family-averaged over 200 draws under the original split and the shared-screen protocol at total budget $B=800$ labels (300 screening plus 500 further labels). Blue circles: original split; orange squares: the same gate on the unmodified ULTRA backbone; gray lines: eight baselines on the unmodified backbone. The dashed line marks error 0.2, and the shading marks error at or below 0.2.}
  \label{fig:rc}
\end{figure}

\Cref{tab:attr} compares adaptation, screening and the two versions of the gate. Because running a screened policy on the unmodified backbone also changes which graphs pass the screen, the direct measure of adaptation alone compares the two unscreened gates on the exact same queries. Without the screen, adaptation raised the family-averaged certified answer rate in all five sets at both budgets, by $+0.99$ to $+3.65$ percentage points with every 95\% interval above zero. Across the 80 graphs of the initial panel and Replicates 1 and 2, adaptation lowered top-1 error on 73 graphs and per-graph gains tracked the error drop (\cref{fig:adaptation}; Spearman's $\rho=0.49$ and $0.43$). Gains stayed near zero where neither backbone certified 1\%. At 800 labels under the original split and shared-screen protocol, the adapted gate kept error below 0.2 over a wider coverage range on most screened initial-panel families (\cref{fig:rc}).

\begin{table}[!tbp]
\centering
\caption{Stage-wise ablation under the equal-budget protocol on ULTRA across all generated graphs at total budgets $B=800$ and $1{,}300$ labels (200 repetitions): family-averaged certified answer rate (\%) with mean labels acquired in parentheses, and paired differences in percentage points. Screened variants use the \method{} allocation except in the original-split row. Unscreened gates divide the budget equally between fitting and calibration. All ten intervals for each of the two contrasts exclude zero.}
\label{tab:attr}
\footnotesize
\setlength{\tabcolsep}{4.0pt}
\begin{tabular}{l rrrrr}
\toprule
Variant or contrast & Initial panel & Replicate 1 & Replicate 2 & Replicate 3 & New-family panel \\
\midrule
\multicolumn{6}{l}{\emph{Total budget $B = 800$ labels: certified answer rate (\%, mean labels acquired)}} \\
\method{} & 9.90 (546) & 11.47 (554) & 9.28 (486) & 6.14 (463) & 22.28 (653) \\
Gate with its own screen on the unmodified backbone & 5.56 (453) & 8.10 (460) & 6.49 (397) & 4.48 (432) & 15.29 (554) \\
Unscreened gate on the adapted backbone & 10.50 (800) & 12.35 (800) & 11.07 (800) & 6.55 (800) & 22.81 (800) \\
Unscreened gate on the unmodified backbone & 7.36 (800) & 9.34 (800) & 8.40 (800) & 5.56 (800) & 19.16 (800) \\
Original split & 8.29 (546) & 10.01 (554) & 8.21 (486) & 4.84 (463) & 19.87 (653) \\
\addlinespace[1.5pt]
Adaptation without screen (adapted $-$ unmod.) & +3.13 & +3.01 & +2.67 & +0.99 & +3.65 \\
Screen effect on adapted gate (screened $-$ unscreened) & $-$0.60 & $-$0.88 & $-$1.79 & $-$0.40 & $-$0.53 \\
\midrule
\multicolumn{6}{l}{\emph{Total budget $B = 1{,}300$ labels: certified answer rate (\%, mean labels acquired)}} \\
\method{} & 10.77 (792) & 12.48 (808) & 9.72 (672) & 6.96 (625) & 23.60 (1{,}007) \\
Gate with its own screen on the unmodified backbone & 5.99 (606) & 8.79 (620) & 6.79 (495) & 4.91 (564) & 16.25 (808) \\
Unscreened gate on the adapted backbone & 11.51 (1{,}300) & 13.80 (1{,}300) & 12.03 (1{,}300) & 7.56 (1{,}300) & 24.36 (1{,}300) \\
Unscreened gate on the unmodified backbone & 8.23 (1{,}300) & 10.30 (1{,}300) & 9.02 (1{,}300) & 6.13 (1{,}300) & 20.77 (1{,}300) \\
Original split & 10.17 (792) & 11.90 (808) & 9.43 (672) & 6.54 (625) & 22.67 (1{,}007) \\
\addlinespace[1.5pt]
Adaptation without screen (adapted $-$ unmod.) & +3.28 & +3.50 & +3.00 & +1.43 & +3.59 \\
Screen effect on adapted gate (screened $-$ unscreened) & $-$0.74 & $-$1.32 & $-$2.30 & $-$0.60 & $-$0.76 \\
\bottomrule
\end{tabular}
\end{table}

The confidence screen saved labels at a cost in certified answers (Supplementary Tables~\ref{tab:app-r3-ops} and~\ref{tab:app-nf6-ops}). \method{} acquired 463 and 625 labels on average on Replicate 3 and 653 and 1,007 on the new-family panel, whereas unscreened gates spent all 800 and 1,300 labels. At 800 and 1{,}300 labels, \method{} and the unscreened adapted gate coincide on repetitions that pass the screen. Their difference measures what early stopping costs: the unscreened adapted gate certified $0.40$ to $2.30$ percentage points more across the five sets at both budgets, including graphs where own-confidence screening stopped even though the full gate could certify answers (Supplementary~\cref{tab:app-screen-gate}). At identical label cost, \method{} exceeded the original split by 0.29 to 2.41 points across the five sets and two budgets. The two versions differ both in which labels fit the gate and in which queries are used for normalization.

Under the shared-screen protocol with the original split on the initial panel, the effects of the gate features and of the graph used for adaptation varied by family. Dropping the five rule-evidence columns reduced rates on Sodir and Kconfig ($-5.77$ and $-9.58$ points at $B=800$) and changed little elsewhere, whereas omitting within-graph quantile normalization raised DGCP by $8.16$ and $5.62$ points at $B=800$ and $1{,}300$ (Supplementary~\cref{tab:app-ablation}). Equal-update adaptation favored the support graph on CORDIS and EU ETS across seeds and the dataset's training graph on Sodir (Supplementary~\cref{tab:app-place}).

\subsubsection{Sensitivity analysis}
\label{sec:sens}

\begin{figure}[!tbp]
  \centering
  \includegraphics[width=\textwidth]{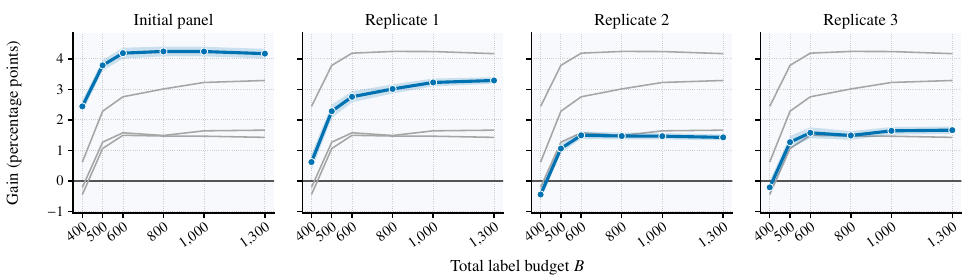}
  \caption{Family-averaged gain of \method{} in certified answer rate (percentage points) over the best gate baseline under the equal-budget protocol across total label budgets $B=400$ to $1{,}300$, on the 107 generated graphs of the initial panel and its three replicates (200 repetitions, screen redrawn). Blue: the set named above the panel, with its paired 95\% interval; gray: the other three sets; solid line: zero.}
  \label{fig:budget}
\end{figure}

\Cref{fig:budget} shows \method{}'s family-averaged gain over the best gate baseline on the initial panel and its three replicates under the equal-budget protocol at six budgets from $B=400$ to $1{,}300$. Every 95\% interval lay above zero at 500 labels or more. At 400 labels the interval lay above zero on the initial panel and Replicate 1, below zero on Replicate 2, and included zero on Replicate 3 (Supplementary~\cref{tab:app-s34-curve}). Under the shared-screen protocol with the original split on the initial panel, every screened family had non-negative gains from $B=500$ to $1{,}300$, whereas CORDIS ($-4.00$ points) and Sodir ($-0.55$) trailed the best gate baseline at $B=400$ (Supplementary~\cref{fig:app-budget-split}).

\begin{figure}[!tbp]
  \centering
  \includegraphics[width=\textwidth]{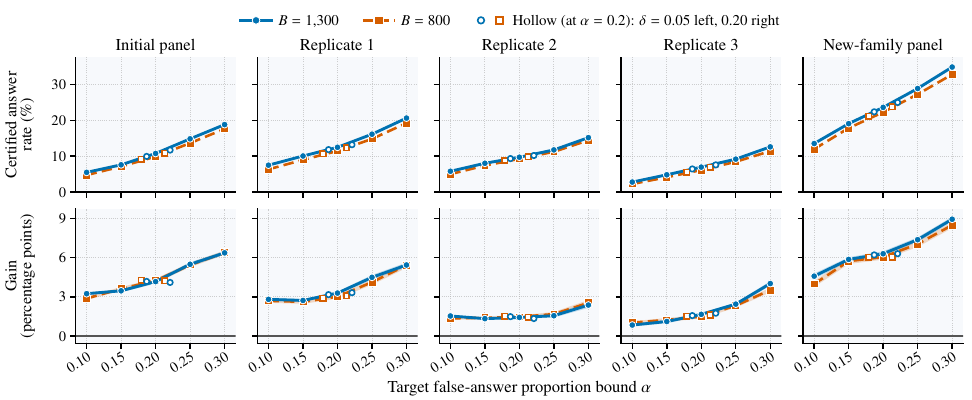}
  \caption{Sensitivity to the target bound $\alpha$ and the violation tolerance $\delta$ under the equal-budget protocol on the 135 generated graphs of the five sets (200 repetitions, screen redrawn). Top: \method{}'s family-averaged certified answer rate (\%). Bottom: its family-averaged gain over the best gate baseline (percentage points); the paired 95\% intervals of the $\delta=0.1$ lines are shaded (half-widths of 0.07 to 0.23 points). Lines: $\alpha$ from 0.10 to 0.30 at $\delta=0.1$, solid with blue circles for $B=1{,}300$ and dashed with orange squares for $B=800$. Hollow markers at $\alpha=0.2$, offset to the left and right: $\delta=0.05$ and $\delta=0.20$. Solid horizontal line: zero.}
  \label{fig:tolerance}
\end{figure}

All other experiments use the target bound $\alpha=0.2$ and the violation tolerance $\delta=0.1$. With ULTRA, we repeated the equal-budget runs at $B=800$ and $1{,}300$ on the 135 generated graphs of the five sets for $\alpha\in\{0.10,0.15,0.20,0.25,0.30\}$ at $\delta=0.1$ and for $\delta\in\{0.05,0.20\}$ at $\alpha=0.2$, on the same label draws (\cref{fig:tolerance}). The bound $\alpha$ enters the screen and the certificate, and $\delta$ the certificate only. Under a stricter bound the screen passed less often and fewer answers were certified: over the five sets, the family-averaged screen pass rate was 25.28\% to 53.55\% at $\alpha=0.1$ and 48.94\% to 80.04\% at $\alpha=0.3$, and \method{}'s family-averaged certified answer rate over both budgets was 2.27\% to 13.53\% and 11.42\% to 34.83\%, respectively. In all seven settings, \method{}'s family-averaged gain over the best gate baseline was positive in every set at both budgets ($+0.85$ to $+4.59$ points at $\alpha=0.1$, $+2.38$ to $+8.94$ points at $\alpha=0.3$), and so was the gain from adaptation with the same unscreened gate; all 140 paired 95\% intervals lay above zero. Across the three values of $\delta$, the gain over the best gate baseline varied by less than 0.2 points in every set at both budgets. Per-graph violations of \method{} reached at most 5, 8 and 9 of 200 repetitions against $200\delta=10$, $20$ and $40$, and none of the violation tests rejected (Supplementary~\cref{app:tolerance}; Supplementary Tables~\ref{tab:app-tolerance} and~\ref{tab:app-tolerance-validity}).

On the 14 originally screened graphs, we varied either the learning rate or the number of adaptation updates. Each recipe used the \method{} allocation and reapplied its own confidence screen to the fixed screening labels. Across seven changes, the eight-family mean gain over the best gate baseline ranged from 11.76 to 15.23 points at 800 and 1{,}300 labels (Supplementary~\cref{tab:app-sens}). Four recipes failed the screen on one or two graphs. At each of the three adaptation seeds, all three backbones had positive eight-family mean gains over both the original split and the best gate baseline at both equal-budget settings (\cref{tab:backbones}; Supplementary~\cref{tab:app-backbones}). With the original split and seed 1, Sodir and DGCP fell below the five-point threshold at 800 labels (Supplementary~\cref{tab:app-seeds}).

Under the equal-budget protocol, all four set means favored \method{} over the best gate baseline at both budgets when both methods used the same alternative certificate. Gains ranged from 1.46 to 4.82 points under a hypergeometric certificate, Learn then Test \citep{angelopoulos2025ltt} and selection with guaranteed risk (SGR) \citep{geifman2017selective} (Supplementary~\cref{app:certs}; Supplementary~\cref{tab:app-s34-certs}). Because the last two bound a distribution risk rather than the finite-sample false-answer proportion, their realized-set exceedance counts are diagnostics only.

On four selected initial-panel graphs, we adapted ULTRA again after each relation-graph perturbation. Across the unperturbed control and four perturbations, \method{}'s mean equal-budget gain over the best gate baseline ranged from 14.99 to 33.78 points at 800 and 1{,}300 labels (Supplementary~\cref{tab:app-perturb}). Subsampling support triples to 25\%, 50\% and 75\% kept positive four-graph mean gains ($+9.50$ to $+15.51$ points), although CORDIS NL-100 trailed at 25\% and 50\% support (Supplementary~\cref{tab:app-size}). Removed support facts became acceptable answers under this evaluation.

\subsection{Generalization}
\label{sec:scope}

\subsubsection{Backbones}
\label{sec:backbones}

\Cref{tab:backbones} evaluates TRIX \citep{zhang2024trix} and Flock \citep{kim2025flock} under the equal-budget protocol across all five generated sets (Supplementary~\cref{tab:app-backbones}). Without the screen, adaptation raised the mean certified answer rate in every set at both budgets for TRIX ($+0.88$ to $+2.31$ points) and Flock ($+0.36$ to $+4.43$), and \method{} beat the original split throughout on both backbones. On TRIX, \method{}'s gain over the best gate baseline was positive in all ten comparisons ($+0.60$ to $+3.64$ points). Flock, whose unmodified model already had a high certified answer rate, gained $+1.06$ to $+5.90$ points on four sets and trailed its best gate baseline on Replicate 2 ($-0.46$ and $-0.42$ points).

\begin{table}[!tbp]
\centering
\caption{Backbone generalization across ULTRA, TRIX and Flock under the equal-budget protocol at total budgets $B=800$ and $1{,}300$ labels (200 repetitions): family-averaged \method{} certified answer rate (\%) and paired differences (percentage points) at seed 0 across all five sets, and across seeds 0--2 on the 14 screened initial-panel graphs. The unscreened gates fit on half the labels and calibrate on the rest. Every displayed paired contrast has a 95\% interval excluding zero.}
\label{tab:backbones}
\footnotesize
\setlength{\tabcolsep}{3.5pt}
\begin{tabular}{ll rrr rrr rrr}
\toprule
 & & \multicolumn{3}{c}{\method{} rate (\%)} & \multicolumn{3}{c}{\method{} $-$ best gate baseline} & \multicolumn{3}{c}{Adaptation, unscreened gate} \\
\cmidrule(lr){3-5}\cmidrule(lr){6-8}\cmidrule(lr){9-11}
Set or seed & $B$ & ULTRA & TRIX & Flock & ULTRA & TRIX & Flock & ULTRA & TRIX & Flock \\
\midrule
\multicolumn{11}{l}{\emph{Seed 0 across all generated graphs (12 families per set)}} \\
Initial panel & 800 & 9.90 & 10.78 & 11.66 & +4.24 & +1.03 & +1.30 & +3.13 & +1.04 & +1.52 \\
 & 1{,}300 & 10.77 & 11.70 & 12.51 & +4.17 & +1.02 & +1.06 & +3.28 & +1.17 & +1.51 \\
\addlinespace[1.5pt]
Replicate 1 & 800 & 11.47 & 11.31 & 13.13 & +3.01 & +0.93 & +1.08 & +3.01 & +1.53 & +1.15 \\
 & 1{,}300 & 12.48 & 12.23 & 14.35 & +3.29 & +1.22 & +1.13 & +3.50 & +1.93 & +1.40 \\
\addlinespace[1.5pt]
Replicate 2 & 800 & 9.28 & 9.44 & 9.77 & +1.47 & +0.60 & $-$0.46 & +2.67 & +1.89 & +0.36 \\
\bottomrule
\end{tabular}
\end{table}

\subsubsection{Benchmarks and larger query pools}
\label{sec:benchmarks}
\Cref{tab:scope} reports benchmark generalization by protocol tier under the original split and shared-screen protocol (Supplementary~\cref{tab:app-cov}). Published transductive and inductive tiers yielded mean gains of $+15.00$ to $+20.82$ points at $B=800$ and $1{,}300$. Only one published unseen-family inductive graph supported 1,300 labels. The four screened published unseen-family fully inductive benchmarks had at most 1,010 queries and supported only $B=400$ ($-0.63$ points). At $B=800$ and $1{,}300$, the nine screened splits among the 13 generated from transductive benchmark source graphs averaged $+6.48$ and $+6.93$ points. On NELL-995 NL-50, the original split under the shared-screen protocol and \method{} under the equal-budget protocol both trailed the best gate baseline.

\begin{table}[!tbp]
\centering
\caption{Benchmark generalization by protocol tier on ULTRA under the original split and the shared-screen protocol at total budgets $B=400$, $800$ and $1{,}300$ labels (200 draws): graph counts and paired mean gains (percentage points, with 95\% intervals and evaluated graph counts) over the best gate baseline. Graphs receive equal weight within each tier.}
\label{tab:scope}
\footnotesize
\begin{tabular}{>{\raggedright\arraybackslash}p{4.0cm} ccc ccc}
\toprule
 & \multicolumn{3}{c}{Graphs} & \multicolumn{3}{c}{Gain over best gate baseline (graphs)} \\
\cmidrule(lr){2-4}\cmidrule(lr){5-7}
Protocol tier & Studied & Eligible & Screened & $B=400$ & $B=800$ & $B=1{,}300$ \\
\midrule
Transductive, unseen family & 10 & 10 & 6 & \makecell[c]{+2.26 (6)\\[-1.5pt]{\scriptsize [+1.44, +3.07]}} & \makecell[c]{+19.59 (6)\\[-1.5pt]{\scriptsize [+18.89, +20.30]}} & \makecell[c]{+20.82 (6)\\[-1.5pt]{\scriptsize [+20.40, +21.25]}} \\
Inductive, unseen family & 3 & 3 & 3 & \makecell[c]{$-$0.39 (3)\\[-1.5pt]{\scriptsize [$-$1.89, +1.11]}} & \makecell[c]{+15.17 (3)\\[-1.5pt]{\scriptsize [+14.09, +16.24]}} & \makecell[c]{+17.20 (1)\\[-1.5pt]{\scriptsize [+16.31, +18.10]}} \\
Inductive, pretraining family & 4 & 3 & 3 & \makecell[c]{+11.96 (3)\\[-1.5pt]{\scriptsize [+10.66, +13.26]}} & \makecell[c]{+15.00 (3)\\[-1.5pt]{\scriptsize [+14.27, +15.73]}} & \makecell[c]{+16.81 (3)\\[-1.5pt]{\scriptsize [+16.27, +17.35]}} \\
Fully inductive, unseen family & 5 & 4 & 4 & \makecell[c]{$-$0.63 (4)\\[-1.5pt]{\scriptsize [$-$1.49, +0.23]}} & \textendash{} & \textendash{} \\
Fully inductive, generated from benchmark source graphs & 13 & 12 & 9 & \makecell[c]{+0.87 (9)\\[-1.5pt]{\scriptsize [+0.29, +1.45]}} & \makecell[c]{+6.48 (9)\\[-1.5pt]{\scriptsize [+5.91, +7.05]}} & \makecell[c]{+6.93 (9)\\[-1.5pt]{\scriptsize [+6.55, +7.32]}} \\
Fully inductive, pretraining family & 2 & 1 & 0 & \textendash{} & \textendash{} & \textendash{} \\
Pretraining reference graphs & 3 & 3 & 3 & \makecell[c]{+7.62 (3)\\[-1.5pt]{\scriptsize [+6.60, +8.64]}} & \makecell[c]{+6.75 (3)\\[-1.5pt]{\scriptsize [+6.07, +7.43]}} & \makecell[c]{+6.20 (3)\\[-1.5pt]{\scriptsize [+5.57, +6.84]}} \\
\bottomrule
\end{tabular}
\end{table}

In a separate equal-budget comparison on all 13 generated medium splits, we rescored saved decisions after excluding queries with any reverse support edge to an acceptable answer, a rule chosen with hindsight. \method{}'s family-averaged gain over the best gate baseline fell from 2.91 to 1.62 points at 800 labels. At 1{,}300 labels it fell from 2.84 to 1.53 points (Supplementary~\cref{tab:app-rev-sens}). The certificate bounds the false-answer proportion among the answers originally released. The subset retained after this exclusion has no separate certificate.

At 800 and 1{,}300 labels under the equal-budget protocol, \method{} exceeded the best gate baseline on each of the three 20,000-query transductive pools (Supplementary~\cref{tab:app-big}). The family-averaged gain was also positive in both groups of newly generated fully inductive pools, those from benchmark source graphs and those from initial-panel source graphs (Supplementary~\cref{tab:app-s38-pools}). Mean answer counts increased in both groups relative to their matched prefixes, while rates and gains over the best gate baseline varied with the group and budget. On Hetionet FB-100 at 800 labels, the mean count rose from 2,069 on the prefix to 18,091 on the full pool.

\subsubsection{Ranking quality}
\label{sec:ranking}
In a descriptive summary by backbone and protocol tier, mean filtered MRR and Hits@10 increased in every group (\cref{tab:rank}). Six seed-0 evaluations lost more than 0.05 in either metric. At the additional TRIX seeds, two further graphs crossed that threshold, Sodir NL-50 at seed 2 and Macrostrat NL-50 at seed 1.

\begin{table}[!tbp]
\centering
\caption{Mean filtered MRR and Hits@10 of the unmodified and the adapted backbone by backbone and protocol tier, and their difference (adapted minus unmodified), at seed 0 across all 342 backbone-graph evaluations, with every graph whose drop exceeds 0.05. Ranking is measured before screening or target-label allocation, so the evaluation is independent of the certification budget. The Flock rankings cover the 14 screened initial-panel graphs.}
\label{tab:rank}
\footnotesize
\setlength{\tabcolsep}{3.6pt}
\begin{tabular}{l r rrr rrr >{\raggedright\arraybackslash}p{3.5cm}}
\toprule
 & & \multicolumn{3}{c}{MRR} & \multicolumn{3}{c}{Hits@10} & \\
\cmidrule(lr){3-5}\cmidrule(lr){6-8}
Backbone and tier & Graphs & Unmodified & Adapted & $\Delta$MRR & Unmodified & Adapted & $\Delta$Hits@10 & Drop above 0.05 \\
\midrule
ULTRA, transductive & 13 & 0.288 & 0.380 & +0.092 & 0.429 & 0.545 & +0.115 & none \\
ULTRA, inductive & 7 & 0.407 & 0.460 & +0.053 & 0.575 & 0.614 & +0.039 & HM 3k \\
ULTRA, fully inductive & 173 & 0.235 & 0.292 & +0.057 & 0.383 & 0.446 & +0.062 & CORDIS NL-100 \\
TRIX, fully inductive & 135 & 0.253 & 0.275 & +0.023 & 0.397 & 0.422 & +0.025 & Kconfig NL-50, CORDIS NL-50, Sodir NL-100 (Replicate 1), CORDIS NL-50 (Replicate 1) \\
Flock, fully inductive & 14 & 0.353 & 0.374 & +0.021 & 0.518 & 0.545 & +0.027 & none \\
\bottomrule
\end{tabular}
\end{table}

\subsection{Validity and cost}
\label{sec:validcost}

\subsubsection{Empirical violation rates}
\label{sec:violations}

\begin{figure}[!tbp]
  \centering
  \includegraphics[width=\textwidth]{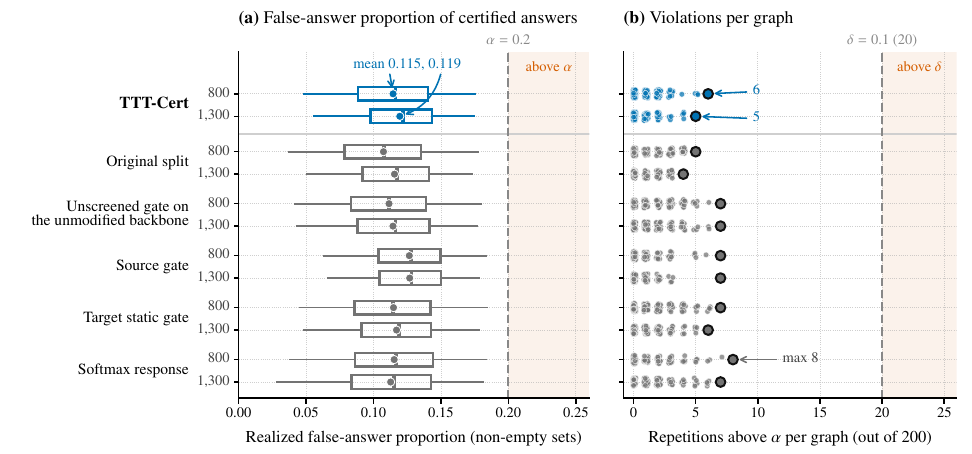}
  \caption{Empirical violation rates of \method{} and five alternatives on the 135 generated graphs of the five sets under the equal-budget protocol at total budgets $B=800$ and $1{,}300$ labels (200 repetitions per graph, screen redrawn). The upper and lower rows of each pair show total budgets of 800 and 1{,}300 labels. (a) Realized false-answer proportion on non-empty certified sets: quartile boxes, median bar, 5th--95th percentile lines and mean dot. (b) Number of repetitions out of 200 in which the false-answer proportion exceeded $\alpha=0.2$, for each graph. The dashed line marks $\alpha=0.2$ in panel (a) and 20 repetitions in panel (b).}
  \label{fig:validity}
\end{figure}

The finite-population guarantee rests on \cref{prop:validity} and holds conditionally on any fixed graph and adapted checkpoint. Across the 47 experiment blocks at $\alpha=0.2$ and $\delta=0.1$, none of the 48,260 within-block Holm-adjusted tests rejected (Supplementary~\cref{app:validity}); the runs at other values of $\alpha$ and $\delta$ are tested in \cref{sec:sens}. On the 135 generated graphs of the five sets under the equal-budget protocol at $B=800$ and $1{,}300$ (\cref{fig:validity}), the non-empty certified sets of \method{}, pooled over graphs and repetitions, had mean false-answer proportions of 0.115 and 0.119 against $\alpha=0.2$. Per-graph violations across the 200 repetitions reached at most 6 for \method{} and 8 for any alternative shown, below the reference of $200\delta=20$. The corresponding figure for the original split on the 14 screened initial-panel graphs is Supplementary~\cref{fig:app-validity-split}.

\subsubsection{Computational cost}
\label{sec:cost}

\Cref{tab:cost} reports end-to-end wall-clock costs per graph on one NVIDIA H100 PCIe GPU across the 14 screened initial-panel graphs under the equal-budget protocol (Supplementary~\cref{app:cost}). At $B=800$, the median runtime ratio for one fresh adaptation with one deployment relative to the complete pipeline of the best gate baseline on the unmodified backbone was 4.81. The deployment stage alone, which excludes the forward pass and feature extraction, took as long as the baseline's. The extra time came from adaptation and from extracting the rule evidence, and reusing one adaptation across five deployments lowered the median ratio to 3.69. Across three fresh adaptations per graph, 38 of the 42 runs at each budget had a positive gain, and their median extra time per additional expected certified answer was 0.46 seconds at 800 labels and 0.64 seconds at 1{,}300 labels. Each fresh adaptation had a positive family-averaged gain over the best gate baseline.

\begin{table}[!tbp]
\centering
\caption{End-to-end costs for the \method{} allocation and standalone baselines under the equal-budget protocol on 14 screened initial-panel graphs at 800 and 1,300 labels. Times and ratios summarize three repeats per graph and report the median [minimum, maximum] across graphs. The final block summarizes positive-gain graph and adaptation runs.}
\label{tab:cost}
\footnotesize
\begin{tabular}{p{6.6cm} cc}
\toprule
Quantity & $B=800$ & $B=1{,}300$ \\
\midrule
\multicolumn{3}{l}{\emph{Seconds per graph, one adaptation and one deployment}} \\
\method{}, including adaptation & 69.7 [42.8, 167.9] & 69.7 [42.7, 167.8] \\
Adapted softmax response, including adaptation & 61.7 [34.6, 158.3] & 61.6 [34.6, 158.4] \\
Best gate baseline, standalone & 14.7 [14.0, 16.7] & 14.7 [13.9, 16.6] \\
\midrule
\multicolumn{3}{l}{\emph{\method{} cost per deployment over standalone baseline}} \\
One deployment & 4.81 [3.06, 10.47] & 4.83 [3.06, 10.54] \\
Five deployments reusing one adaptation & 3.69 [2.45, 7.78] & 3.71 [2.47, 7.93] \\
Deployment stage alone & 1.00 [0.90, 1.02] & 0.99 [0.91, 1.04] \\
\midrule
\multicolumn{3}{l}{\emph{Extra seconds per additional expected certified answer}} \\
Over best gate baseline (positive-gain runs) & 0.46 [0.07, 325.59] & 0.64 [0.13, 111.03] \\
\quad positive-gain runs & 38 of 42 & 38 of 42 \\
\bottomrule
\end{tabular}
\end{table}

\section{Discussion}
\label{sec:discussion}

The experiments answer the four questions of \cref{sec:experiments}. At 800 and 1{,}300 labels on ULTRA, \method{} certified more than every evaluated baseline on the unmodified backbone and every rule predictor in set average, and more than in-budget fine-tuning in every three-family mean. At 400 labels, the adapted model's own confidence certified more. Adaptation raised the certified answer rate of the same gate, and the screen saved labels at a cost in certified answers. The gains recurred on two further backbones, on benchmark graphs and on larger query pools, and mean ranking quality rose, with the exceptions discussed below. None of the violation tests rejected, and the additional cost lay in adaptation and in extracting the rule evidence.

\subsection{Why adaptation raises the certified answer rate}
\label{sec:mechanism}

A gate and a certificate select among the answers that a model already returns. They cannot turn a wrong top-1 answer into a right one, so the certified answer rate of any selection method is limited by how many top-1 answers are correct and by how well a score separates them from the wrong ones. Label-free adaptation acts on this limit. It changes the predictor instead of reordering its answers, and because it reads only the support facts, it takes no labels from the gate or the certificate. The results agree with this account. With the same unscreened gate, label splits and certificate, the adapted model certified more than the unmodified backbone in every set average on all three backbones (\cref{tab:attr,tab:backbones}), and on ULTRA larger per-graph gains tended to accompany larger reductions in top-1 error (\cref{fig:adaptation}). Where neither the unmodified nor the adapted model certified 1\% of the queries, the gain stayed near zero.

A lower top-1 error does not by itself bring more certified answers. On NELL-995 NL-50, adaptation lowered top-1 error and raised filtered MRR and Hits@10, yet the same unscreened gate certified fewer answers on the adapted model (Supplementary Tables~\ref{tab:app-cov-meta}, \ref{tab:app-s38-pools} and~\ref{tab:app-rank-pops}). The certificate releases answers up to a $p$-value cutoff at which its error bound stays at most $\alpha$. A query's $p$-value counts the calibration errors ranked above it, so the cutoff depends on where the remaining errors fall in the gate's ranking and not only on how many remain. Which stage matters most also varies across families and backbones. On the initial panel the gate depended on its rule evidence on Sodir and Kconfig (\cref{sec:attribution}). On Flock, the gain from adaptation was smallest on Replicate 2, the one set on which \method{} trailed the best gate baseline (\cref{tab:backbones}).

\subsection{Comparison with existing approaches}
\label{sec:relation}

Selection methods such as Conformal Alignment \citep{gui2024conformal} keep the predictor fixed and spend their labels on scoring and calibration. The target static gate follows that design, and the other unmodified-backbone baselines rank the same answers by the model's own confidence or by a rescored or recalibrated score. On ULTRA, none of these baselines matched \method{} in any set average at 800 and 1{,}300 labels (\cref{sec:named}). Adaptation complements selection: the set-average gain over the best gate baseline stayed positive when both used a hypergeometric certificate, Learn then Test or SGR (\cref{sec:sens}).

Methods that change or replace the predictor gave a more mixed picture. Supervised fine-tuning within the same label budget certified fewer answers than \method{} in every three-family mean, although not in every family, and rule-based predictors trailed in every evaluated set average (\cref{sec:alternatives}). The strongest alternative is the adapted model's own confidence with all labels given to the certificate, which is \method{} without the screen and the gate. It led at 400 labels and in some families at larger budgets (\cref{sec:alternatives,tab:alt}), so whether the gate earns its labels depends on the budget and the family.

\subsection{Implications for deployment}
\label{sec:deployment}

Because the stages are decoupled in what they read, validity does not depend on the gain. Adaptation reads no labels, and the calibration labels are a uniform sample that no earlier stage has read, so the guarantee holds for every fixed query population, screen outcome and adapted checkpoint. As in decoupled training, where a representation is fixed before a classifier is fitted on it \citep{kang2020decoupling}, each stage can be replaced on its own: an operator can change the backbone, the adaptation recipe or the gate's label-free inputs without re-deriving the bound, provided the hypotheses of \cref{prop:validity} hold. Such changes alter how many answers are certified, not whether the bound is valid (\cref{sec:violations}).

The results also indicate how to use the method. Adaptation comes first, since it needs no labels and raised the certified answer rate of the same gate in every set average. The selection stage should follow the budget. With about 400 labels, most of which the screen consumes, the adapted model's own confidence with all labels given to the certificate is the better choice, whereas at 800 and 1{,}300 labels \method{} exceeded adapted softmax response in every set average on ULTRA (\cref{tab:alt}). The screen suits settings in which labels are costly: it kept the mean number of labels acquired below the budget in every set and gave up 0.40 to 2.30 points of certified answer rate (\cref{tab:attr}). The cost of adaptation is paid once per graph, and reusing one adaptation across five deployments lowered the median time ratio to the best gate baseline from 4.81 to 3.69 at 800 labels (\cref{tab:cost}). The target bound $\alpha$ and the violation tolerance $\delta$ are set by the application: a stricter bound certifies fewer answers, and the set-average gain over the best gate baseline stayed positive for $\alpha$ from 0.1 to 0.3 at $\delta=0.1$ and for $\delta$ from 0.05 to 0.2 at $\alpha=0.2$ (\cref{sec:sens}).

\subsection{Limitations and future work}
\label{sec:limitations}

Three limitations qualify these results. First, the screen decides where \method{} applies, and the gains are uneven. Four families of the initial panel and three of the new-family panel had no graph that passed the fixed screen (\cref{sec:main}; Supplementary~\cref{tab:app-nf6-pops}), and because the screen reads the adapted model's own confidence, it can stop on graphs where the gate would have certified answers (\cref{sec:attribution}). Across the twelve families of each prospective evaluation, the median family gain was below 1.5 points, and FCDO and KiCad supplied about three quarters of the new-family mean gain (\cref{sec:confirm}). Under the original split and the shared-screen protocol, the large initial-panel gains on Kconfig and Neotoma did not recur on the regenerated graphs (Supplementary~\cref{tab:app-scope-regen} and Supplementary~\cref{fig:app-regen}). A screen that also reads the gate's structural and rule evidence could stop less often on graphs that the gate can serve.

Second, a simpler method is sometimes enough, and adaptation does not help every graph. The adapted model's own confidence with all labels given to the certificate certified more than \method{} in every evaluated set average at 400 labels and in some families at larger budgets (\cref{sec:alternatives}). With ULTRA, \method{} trailed the best gate baseline at one or both budgets in five families of the two prospective evaluations and on NELL-995 NL-50, and with Flock on Replicate 2 (\cref{sec:confirm,sec:benchmarks,sec:backbones}). Adaptation lowered filtered MRR or Hits@10 by more than 0.05 in six of the 342 seed-0 evaluations (\cref{sec:ranking}). Gates that need fewer labels to fit and label-free objectives that preserve ranking quality are natural next steps.

Third, the evidence has a defined scope. The label allocation of \method{} was selected after the first evaluation, and the two prospective evaluations tested only the direction of the family-averaged gain, each with one adapted checkpoint per graph, so their intervals are conditional on those graphs and checkpoints (\cref{sec:protocol}). The panels were built from public releases selected under structural and licensing criteria and are not a uniform sample of deployment graphs. With query pools capped at 3{,}000, the labels are a large share of the pool (\cref{sec:protocol}; Supplementary~\cref{tab:app-counts}), and on the 13 generated medium splits, excluding queries with a reverse support edge to an acceptable answer cut the gain over the best gate baseline by nearly half (\cref{sec:benchmarks}). Several adaptations per graph and further large pools would widen this scope. Supplementary~\cref{app:limitations} discusses these and further limitations in full.

\section{Conclusions}
\label{sec:conclusion}

A knowledge graph foundation model can answer queries on an unseen graph, but not every answer is right and labels are scarce. \method{} certifies a subset of the answers under a fixed label budget by decoupling four stages according to what each one reads. Adaptation reads only the support facts and no labels, and the certificate is calibrated on labels drawn uniformly from the queries whose labels no earlier stage has read, so the predictor and the ranking can change while the finite-sample guarantee on the false-answer proportion holds. In two prospective evaluations with ULTRA under the equal-budget protocol at 800 and 1{,}300 labels, \method{} raised the family-averaged certified answer rate over the best gate baseline by $1.49$ and $1.66$ percentage points on regenerated graphs of the original families and by $6.05$ and $6.30$ points across twelve new families. With the same unscreened gate and label split, adaptation raised this rate in all five graph sets from these families at both budgets on ULTRA, TRIX and Flock. Across all experiments, none of the violation tests rejected.

Among the twelve new families, however, two supplied about three quarters of the mean gain, and at 400 labels the adapted model's own confidence with all labels given to the certificate certified more than \method{} in every evaluated set average. Future work will address the screen, which decides on which graphs \method{} proceeds to certification, and the label cost of screening and gate fitting, which limits \method{} at small budgets.

\section*{Acknowledgements}
\addcontentsline{toc}{section}{Acknowledgements}
This work was supported by the Chongqing Graduate Research and Innovation Project [grant number CYB260268].

\phantomsection\addcontentsline{toc}{section}{References}
\bibliographystyle{unsrtnat}
\bibliography{references}

\clearpage
\appendix
\setcounter{secnumdepth}{2}
\setcounter{table}{0}
\setcounter{figure}{0}
\setcounter{equation}{0}
\renewcommand{\thesection}{S\arabic{section}}
\renewcommand{\thetable}{S\arabic{table}}
\renewcommand{\thefigure}{S\arabic{figure}}
\renewcommand{\theequation}{S\arabic{equation}}
\phantomsection\addcontentsline{toc}{part}{Supplementary Material}
\noindent{\Large\bfseries Supplementary Material}\par

\noindent
This supplement gives the certificate and the proof of Proposition~\ref{prop:validity}, the
families, splits and graphs, the implementation details, the additional results, the violation
tests, the sensitivity to the target bound and the violation tolerance, the extended limitations,
and the statements on reproducibility, ethics and the use of
language models. Sections, tables, figures and equations of this supplement are numbered with the
prefix S. Cross-references without that prefix are to the main paper and use its numbering.

\section{The certificate and the proof of Proposition~\ref{prop:validity}}
\label{app:proof}

\paragraph{Setting.} Fix the query population $\Pop$ and its support graph. For a query $q$ let $Y(q)=1-e(q)$, so $Y(q)=1$ when the top-1 answer of the adapted model is correct. Let $\succ$ be the strict order on $\Ev$ that sorts queries by the gate score $s$ and breaks ties with independent uniform keys. Let $r(q)$ be the rank of $q$ under $\succ$, with $r(q)=1$ for the highest-scored query, and let $\tilde s(q)=(|\Ev|+1-r(q))/(|\Ev|+1)\in(0,1)$, so that a query ranked above another has the larger $\tilde s$. With the threshold $c=1/2$, the hypothesis attached to a never-labeled query $q$ is $H_q: Y(q)\le c$, that is, ``the answer to $q$ is wrong''. A selected set $\Rset$ of answered queries has false-answer proportion $\FDP(\Rset)=|\{q\in\Rset: H_q \text{ true}\}|/\max(1,|\Rset|)$.

\paragraph{Conformal selection with the clipped score.} Following \citet{jin2023selection} and Section 6 of \citet{song2026everywhere}, take the clipped nonconformity score $V(q,y)=M\,\mathds{1}\{y>c\}+c\,\mathds{1}\{y\le c\}-\tilde s(q)$ with any constant $M>2$. A labeled query $c'\in\Lcal$ has $V(c',Y(c'))=M-\tilde s(c')$ when its answer is correct and $c-\tilde s(c')$ when it is wrong; a never-labeled query $q$ is scored at the threshold, $V(q,c)=c-\tilde s(q)$. Because $M>2$, a correct calibration query never scores below a test query, and a wrong one does exactly when it is ranked above $q$. The conformal $p$-value of \citet{jin2023selection},
\[
p_q=\frac{\sum_{c'\in\Lcal}\mathds{1}\{V(c',Y(c'))<V(q,c)\}+V_q}{n_c+1},
\]
therefore equals \eqref{eq:pvalue}. The oracle $p$-value $p^\ast_q$ replaces $V(q,c)$ by $V(q,Y(q))$. For a query whose answer is wrong, $Y(q)=0\le c$ and $p^\ast_q=p_q$, which gives Lemma 6.3 of \citet{song2026everywhere}: for every $t$, the number of wrong answers in $\Rset(t)=\{q\in\U: p_q\le t\}$ is at most $\sum_{q\in\U}\mathds{1}\{p^\ast_q\le t\}$.

\paragraph{The envelope.} When the $n_c+m$ calibration and never-labeled queries are exchangeable, the oracle $p$-values follow a law $P_{n_c,m}$ that depends only on $(n_c,m)$ (Proposition 3.4 of \citet{song2026everywhere}). Following their Algorithm 1, we sample this law $J$ times and compute for each sample the statistic $T(F)=\sup_{t\in[t_0,r]}(F(t)-t)/(t(1-t))^{\beta}$ of its empirical distribution function $F$; we use $\beta=1/2$, $t_0=1/(n_c+1)$ and $r=1/2$. With $\hat T$ the $\lceil(1-\delta)(J+1)\rceil$-th smallest of the $J$ sampled statistics ($\hat T=\infty$ if that index exceeds $J$), their Theorem 4.1 gives $\Prob(T(F^\ast)\le\hat T)\ge1-\delta$, where $F^\ast$ is the empirical distribution function of the oracle $p$-values and the probability is over the data and the reference samples together. On this event $F^\ast(t)\le G(t)=\min\{1,\,t+\hat T(t(1-t))^{1/2}\}$ for $t\in[t_0,r]$, and $F^\ast(t)\le F^\ast(t_0)\le G(t_0)$ for $t<t_0$ by monotonicity. Theorem 6.4 of \citet{song2026everywhere} combines this with the lemma above:
\begin{equation}
\label{eq:simultaneous}
\Prob\Big(\FDP(\Rset(t))\le\frac{m\,G(t)}{\max(1,|\Rset(t)|)}\ \text{for all } t\le r\Big)\ge1-\delta .
\end{equation}
Because the reference samples are drawn afresh for every certificate, \eqref{eq:simultaneous} holds over the joint randomness of the labels and the procedure, not only on average over a fixed table of reference draws.

\paragraph{Proof of \cref{prop:validity}.} Condition on $\thetahat$, $\Scr$ and $\Lfit$.
\begin{enumerate}
    \item The screen depends only on $\thetahat$ and on the labels of $\Scr$. If it fails, or if $\Lcal$ or $\U$ is empty, $\Rset=\emptyset$ and $\FDP(\Rset)=0$. Assume that it passes and that $n_c\ge1$ and $m\ge1$.
    \item The $d$ inputs of the gate are functions of $\thetahat$, the support graph and the set $\Pop$ (the quantile normalization and the midranks use $\Pop$ without labels). The gate's standardization and coefficients, and the fallback when $\Lfit$ has a single class, depend only on $\Lfit$ and its labels, where $\Lfit$ consists of $\Scr$ and the first $n-n_c$ draws of $\Lab$. Hence $s$ is a fixed function on $\Ev'=\Ev\setminus\Lfit$.
    \item Because, given $\thetahat$ and $\Scr$, $\Lab$ is drawn uniformly without replacement from $\Ev$ in uniformly random order, its last $n_c$ draws $\Lcal$ are, given $\thetahat$, $\Scr$ and the first $n-n_c$ draws, a uniform random subset of $\Ev'$ of size $n_c$, and $\U=\Ev'\setminus\Lcal$. Listing $\Lcal$ and then $\U$, each in uniformly random order, gives a sequence of (query, label) pairs that is exchangeable given the finite set $\Ev'$. With the threshold $c$ constant and the tie-breaking keys, the uniforms $V_q$ and the reference samples drawn independently, Assumption 6.1 of \citet{song2026everywhere} holds conditionally.
    \item By \eqref{eq:simultaneous}, conditionally on $\thetahat$, $\Scr$ and $\Lfit$, with probability at least $1-\delta$ the bound $\FDP(\Rset(t))\le mG(t)/\max(1,|\Rset(t)|)$ holds for every $t\le 1/2$ simultaneously.
    \item \method{} selects $t^\ast$ from the observed $p$-values and $G$ so that $mG(t^\ast)\le\alpha|\Rset(t^\ast)|$, or answers nothing. On the event of step 4, $\FDP(\Rset(t^\ast))\le\alpha$, because the bound holds for all thresholds at once and in particular for the data-dependent $t^\ast$.
\end{enumerate}
Therefore $\Prob(\FDP(\Rset)>\alpha\mid\thetahat,\Scr,\Lfit)\le\delta$, and taking expectations gives $\Prob(\FDP(\Rset)>\alpha)\le\delta$. \hfill$\square$

\paragraph{Remarks.} (i) The adapted parameters may depend on any randomness that is independent of the labels, such as the nondeterminism of GPU kernels; the argument conditions on them, and therefore needs the draws of $\Lab$ to be uniform given $\thetahat$. \method{} fixes $\thetahat$ before it draws $\Scr$ and $\Lab$ and makes these draws independently of the adaptation. (ii) The statement is conditional on the query population $\Pop$, so it continues to hold when the graphs under study are chosen with their held-out answers, as our eligibility rule does. (iii) The violation tests check the realized violation frequency of every evaluated cell; they cannot prove the guarantee, which rests on the argument above. (iv) The original split is the case in which $\Lfit$ consists of the first $n/2$ draws of $\Lab$ alone and the inputs are normalized within $\Ev$; the same argument applies.

\section{Families, splits and graphs}
\label{app:data}

\paragraph{Families and releases.} Both panels of twelve families were fixed, with their candidate order, data releases, licenses, conversion rules and generator settings, before any model output on them was computed. For the initial preregistered panel, each file was retrieved on or before 12 October 2026; for the new-family panel, each file was retrieved on 29 or 30 November 2026. Every downloaded file is identified by its SHA-256 digest, which is released with the splits. The twelve families of the initial preregistered panel are:
\begin{itemize}
    \item \emph{Congress}: bill-status bulk data of the 118th United States Congress and the community-maintained congress-legislators data \citep{govinfo2026billstatus,congresslegislators2026}; public domain and CC0.
    \item \emph{Sodir}: 19 tables of the fact pages of the Norwegian Offshore Directorate \citep{sodir2026factpages}; NLOD 2.0.
    \item \emph{Kconfig}: the configuration symbols of the Linux kernel source release 7.2 \citep{linux2026kconfig}; GPL-2.0.
    \item \emph{CDDA}: the game data of Cataclysm: Dark Days Ahead, release 0.I-1 \citep{cdda2026release}; CC BY-SA 3.0.
    \item \emph{CORDIS}: Horizon 2020 projects, participants and topics from the CORDIS open data \citep{cordis2026h2020}; CC BY 4.0.
    \item \emph{DGCP}: 2023 award records of the Dominican Republic's public procurement directorate in the Open Contracting Data Standard \citep{dgcp2026ocds}; ODbL.
    \item \emph{Cinema Context}: the Resource Description Framework (RDF) release 1.0 \citep{denengelse2020cinemacontext} of the Dutch film distribution and exhibition database \citep{dibbets2010cinemacontext}; CC BY 4.0.
    \item \emph{EU ETS}: transactions, accounts and operators of the European Union Emissions Trading System registry \citep{euets2026unionregistry}; CC BY 4.0.
    \item \emph{Neotoma}: a snapshot of the Neotoma paleoecology database \citep{williams2018neotoma}; CC BY 4.0.
    \item \emph{Macrostrat}: the North American composite stratigraphic columns of Macrostrat \citep{peters2018macrostrat}; CC BY 4.0.
    \item \emph{Erasmus+}: mobility records of Key Action 1 projects started in 2014 \citep{erasmus2024mobility}; CC BY 4.0. Institutions without identifiers are keyed by normalized name and country; the derived splits contain identifiers only.
    \item \emph{Theatre}: the release \citep{bakkeren2018theatre} of the Dutch Theatre Production Database \citep{bakkeren2020theatre}, with productions that premiered from 1981 to 2015; CC BY 4.0.
\end{itemize}
The twelve families of the new-family panel, selected in fixed order as the first twelve qualifying candidates from 21 desk-screened candidates before any model output on them was computed, are:
\begin{itemize}
    \item \emph{Graceful17}: seventeenth-century papal curial benefice administration in Records in Contexts RDF \citep{sander2025graceful17}; CC BY 4.0.
    \item \emph{MSHA}: US Mine Safety and Health Administration 2010--2025 accident and enforcement records joined to mine and operator-history tables \citep{msha2026data}; US federal public domain.
    \item \emph{KiCad}: schematic symbol and printed circuit board footprint libraries of KiCad release 10.0.8 \citep{kicad2026libraries}; CC BY-SA 4.0 with library exception.
    \item \emph{FCDO}: 19 official International Aid Transparency Initiative XML activity exports of the UK Foreign, Commonwealth and Development Office \citep{fcdo2026iati}; Open Government Licence v3.0.
    \item \emph{ANS-Nomisma}: ancient coin-type corpora and archaeological coin-hoard inventories of the American Numismatic Society joined with Nomisma.org linked open data \citep{ansnomisma2026data}. The typology repository carries a CC0 1.0 dedication, while its approved records and the Nomisma catalog specify ODbL; the hoards use ODbL 1.0, the Nomisma authority data use CC BY 3.0, and the derived splits use ODbL 1.0.
    \item \emph{Taginfo}: OpenStreetMap Taginfo wiki tag specifications and external geospatial software tag-usage exports \citep{taginfo2026osm}. Both Taginfo exports use ODbL 1.0. The publicly released derived splits will carry attribution for OSM Wiki material under CC BY-SA 2.0.
    \item \emph{LDraw}: the LDraw.org official modular construction-part library, release 2026-11 \citep{ldraw2026library}. LDraw was the prespecified alternative when a redistribution grant for Rebrickable could not be verified. The library carries CC BY 4.0 and CC BY 2.0 notices.
    \item \emph{USDA PDP}: annual analytical residue databases of the US Department of Agriculture Pesticide Data Program for 2022--2024 \citep{usdapdp2024data}; US federal public domain.
    \item \emph{FRA}: US Federal Railroad Administration 2015--2025 accident and grade-crossing incident records joined to the active crossing inventory downloaded on 29 November 2026 \citep{fra2026safety}; US federal public domain.
    \item \emph{NHTSA ODI}: US National Highway Traffic Safety Administration safety recalls, defect investigations and NHTSA's 2020--2024 flat-file index of manufacturer communications \citep{nhtsa2026odi}; US federal work for the agency compilations and fields used.
    \item \emph{MathlibGraph}: declaration- and module-level dependency multinetwork of Lean~4 Mathlib \citep{mathlibgraph2026}; Apache-2.0.
    \item \emph{CJEU}: Wicker's extract of official European Union CELLAR and InfoCuria case-law metadata and citation graph, covering the Court of Justice, the General Court and the former Civil Service Tribunal (2014--2026 slice) \citep{wicker2026cjeu}. CJEU qualified after the World Bank Temporary Trade Barriers Database \citep{bown2025ttbd} yielded no split with 1,839 distinct test queries. Official CELLAR metadata are dedicated to the public domain under CC0 1.0 alongside the EU reuse framework (Decision 2011/833/EU), directory-code metadata come from InfoCuria, and the extraction pipeline uses Apache-2.0.
\end{itemize}
The two panels have no families in common. None of their twenty-four families belongs to a backbone pretraining family (Freebase, WordNet, Wikidata) or appears in the benchmark graphs used during method development; earlier desk screens had listed unprobed catalog entries for Nomisma and CELLAR without constructing graphs or running any model on them.

\paragraph{Conversion to triples.} Each release was converted into typed entity identifiers and relations by family-specific rules fixed in advance. Duplicate triples keep their first occurrence; for symmetric relations one direction per pair is kept; relations whose objects take fewer than 30 distinct entities are removed. \Cref{tab:app-families} summarizes the resulting graphs.

\paragraph{Entities and relations per family.}
\begin{itemize}
    \item \emph{Congress}: bills, amendments, members, committees, subcommittees and policy subjects; 23 relations for sponsorship and original or later cosponsorship of bills and amendments, amendments of bills and amendments, identical, related and procedurally related bills, referral to, reporting by, discharge from and markup by committees, membership and leadership roles in committees and subcommittees, and subjects.
    \item \emph{Sodir}: wellbores, licenses, fields, discoveries, facilities, pipelines, companies, areas and lithostratigraphic units; 34 relations for licensees, operators and owners, the license, facility and operator of each wellbore, discoveries and fields with their areas, blocks and licenses, pipeline endpoints, reclassified and parent wellbores, hydrocarbons and the formation at total depth, and parent stratigraphic units.
    \item \emph{Kconfig}: configuration symbols, menus, choices and source directories; 12 relations for direct dependencies and dependencies of enclosing if blocks, selects with their conditions, implies, defaults with their source symbols and conditions, prompt conditions, symbols used in ranges, membership in menus and choices, and the directory that defines a symbol.
    \item \emph{CDDA}: items, item groups, monsters, monster groups and species, terrain, recipes, requirements, mutations, professions, materials, qualities and ammunition types; 38 relations for recipe components, tools, qualities, byproducts, books and proficiencies, disassembly, group membership, drops, harvests, upgrades and zombification of monsters, materials, ammunition and pockets of items, vehicle parts, terrain bashing, opening and transformation, and prerequisites, cancellations and successors of mutations.
    \item \emph{CORDIS}: projects, organizations, topics, calls, funding schemes, legal bases, countries and regions at level 3 of the Nomenclature of Territorial Units for Statistics; 12 relations for the coordinator, participant, partner, third-party and international-partner roles of organizations in projects, the topic, call, sub-call, funding scheme and legal basis of each project, and the country and region of each organization.
    \item \emph{DGCP}: procuring entities and suppliers; a relation from the procuring entity to each supplier of an active 2023 award, and from each winning supplier to every losing tenderer of a process with a single 2023 award, both typed by the most frequent two-digit segment of the United Nations Standard Products and Services Code of the award's items, which gives 97 relations.
    \item \emph{Cinema Context}: films, cinemas, companies, persons and addresses; 18 relations for distribution, screening, location, operation, corporate parent and part-of links, and 13 roles of persons in companies.
    \item \emph{EU ETS}: registry accounts, installations and activity types; one relation per transaction type, from the transferring to the acquiring account, with 13 types, and each installation's operator account and activity.
    \item \emph{Neotoma}: sites, collections, taxa and their groups, constituent databases, geopolitical units, depositional environments and substrates; 12 relations for the taxa a record contains, its site, region, environment and substrate, part-of and broader links, higher taxa and synonyms, ecological groups, constituent databases and types.
    \item \emph{Macrostrat}: units, columns, sections, stratigraphic names and concepts, time intervals, lithologies and environments; 11 relations for the column and section of each unit, superposition, the top and base intervals, nested intervals, names, concepts and name hierarchies, lithologies and environments.
    \item \emph{Erasmus+}: organizations, cities and countries; one relation per mobility activity, from the sending to the receiving organization, with 14 activities, and the city and country of each organization.
    \item \emph{Theatre}: productions, persons, organizations, venues and original titles; 40 relations for the premiere venue, producer and original title of each production and 37 roles of persons in productions.
    \item \emph{Graceful17}: curial events, archival entries, sources, objects, persons, institutions, places, category types and years; 13 relations for event years, governing rules, places, participants, documenting sources, authorizations, constituents, expressions, categories, subordination, jurisdiction and containment.
    \item \emph{MSHA}: mines, operators, controllers, contractors, counties, MSHA offices, industry codes, equipment manufacturers and models, and safety standards. The 22 relations cover mine locations and offices, industry classifications, current and historical operators and controllers, contractor and equipment links, contested safety provisions, and penalty decisions.
    \item \emph{KiCad}: schematic symbols and symbol libraries, footprints and footprint libraries, 3D models and package libraries, pin signals, footprint filters and keywords. The 19 relations cover symbol inheritance, library membership, keywords, footprint filters and defaults, pin electrical types, and links from footprints to 3D models and their libraries. In the frozen parser, a regular expression could begin matching inside a connector description at the substring ``(pin number'' and consume the next pin's name. This dropped 360 passive-pin facts and produced 360 spurious pin-identifier triples, which the 30-object filter removed. One dropped fact corresponded to an unsampled test query in KiCad FB-50. The prospective confirmation applies to the frozen splits. The effect of regenerating KiCad with those facts restored was not measured.
    \item \emph{FCDO}: aid activities, participating organizations, sectors identified by three- and five-digit Development Assistance Committee codes, recipient countries, locations and budget items. The 10 relations link aid activities to implementing organizations and organizations receiving commitments or disbursements, recipient countries, locations, budget items and sectors, and record activity and sector hierarchies and sibling activities.
    \item \emph{ANS-Nomisma}: coin types, coin hoards, denominations, mints, regions, persons, organizations, dynasties and numismatic concepts. The 18 relations describe coin types, denominations, authorities, issuers, mints, portraits and deities, together with hoard classifications, affiliations, numismatic roles, regions and dynasties.
    \item \emph{Taginfo}: OpenStreetMap keys, key-value tags, tag groups and software projects. The 11 relations cover wiki links and redirects, key and group membership, tag combinations and implications, project use of keys, and project use of tags on nodes, areas, ways and relations.
    \item \emph{LDraw}: construction parts, subparts, standard and high-resolution primitives, colors, textures, categories, keywords, sets and library updates. The 19 relations describe part, subpart and primitive references, shortcuts, colors, textures, categories, keywords, set appearances and library updates.
    \item \emph{USDA PDP}: food samples, sampling sites, commodities, crop varieties, pesticide analytes, US states and countries of origin. The 12 relations cover sampling sites, commodities and varieties, countries of origin, states of distribution, packing and growing, and quantified detections, trace detections and presumptive violations.
    \item \emph{FRA}: railroads, highway-rail crossings, stations, subdivisions, counties, quiet zones and accident causes. The 27 relations cover railroads, equipment accidents and their causes, track ownership and operation, subdivisions, stations, counties, crossing incidents, shared and separate trackage, adjacent crossings and quiet zones.
    \item \emph{NHTSA ODI}: safety recalls, defect investigations, vehicle products and makes, manufacturers, hierarchical components and Federal Motor Vehicle Safety Standards; 14 relations for manufacturer filings and recalls, defective and noncompliant products, component hierarchies, safety standards, investigations, triggered recalls and technical-service-bulletin component repairs.
    \item \emph{MathlibGraph}: Lean~4 declarations, modules and tactics. The 23 relations cover dependencies among declarations, constructor membership, typeclass instances, structure inheritance, additive translations, defining modules, tactic use, and public and private imports.
    \item \emph{CJEU}: judicial cases, judges, court formations, participating agents, procedural outcomes, case-law directory codes, subject-matter descriptors, legal acts, treaty provisions and international agreements. The 23 relations cover judges, court formations, participating agents, procedural outcomes, case-law and subject classifications, citations to judgments and legal instruments, and the interpretation, confirmation, annulment and infringement of acts.
\end{itemize} The mean degree, twice the number of triples over the number of entities in the largest connected component of the graph with directions and relations ignored, selects the generator setting: a family uses the FB setting of the InGram generator when its mean degree is closer, on a logarithmic scale, to that of FB15k-237, from which InGram derives its FB splits, than to that of NELL-995, from which it derives its NL splits; otherwise it uses the NL setting.

\begin{table}[htbp]
\centering
\caption{The twenty-four families of the initial preregistered panel and the new-family panel after conversion to triples. Mean degree: computed on the largest connected component, as in the text. Setting: the InGram generator setting chosen by mean degree. Graphs: splits for which some generator seed met the size rule.}
\label{tab:app-families}
\footnotesize
\begin{tabular}{l rrr r c c}
\toprule
Family & Relations & Entities & Triples & Mean degree & Setting & Graphs \\
\midrule
\multicolumn{7}{l}{\emph{Initial panel (12 families, 29 graphs)}} \\
Congress & 23 & 25{,}646 & 344{,}497 & 26.87 & FB & 3 \\
Sodir & 34 & 14{,}813 & 76{,}474 & 10.42 & NL & 2 \\
Kconfig & 12 & 24{,}061 & 127{,}527 & 10.60 & NL & 2 \\
CDDA & 38 & 18{,}867 & 92{,}706 & 10.40 & NL & 3 \\
CORDIS & 12 & 83{,}766 & 442{,}268 & 10.56 & NL & 3 \\
DGCP & 97 & 11{,}397 & 131{,}912 & 23.17 & FB & 3 \\
Cinema Context & 18 & 57{,}435 & 172{,}919 & 6.44 & NL & 1 \\
EU ETS & 15 & 67{,}096 & 255{,}196 & 8.61 & NL & 3 \\
Neotoma & 12 & 126{,}755 & 1{,}309{,}071 & 20.90 & FB & 3 \\
Macrostrat & 11 & 46{,}276 & 207{,}183 & 8.95 & NL & 3 \\
Erasmus+ & 16 & 43{,}358 & 171{,}007 & 7.89 & NL & 1 \\
Theatre & 40 & 195{,}924 & 694{,}920 & 7.21 & NL & 2 \\
\addlinespace[2pt]
\multicolumn{7}{l}{\emph{New-family panel (12 families, 28 graphs)}} \\
Graceful17 & 13 & 76{,}759 & 372{,}950 & 9.72 & NL & 1 \\
MSHA & 22 & 60{,}888 & 344{,}942 & 11.33 & NL & 2 \\
KiCad & 19 & 94{,}909 & 723{,}893 & 15.28 & FB & 3 \\
FCDO & 10 & 14{,}553 & 125{,}045 & 17.18 & FB & 3 \\
ANS-Nomisma & 18 & 67{,}146 & 285{,}601 & 8.56 & NL & 2 \\
Taginfo & 11 & 15{,}143 & 214{,}673 & 28.55 & FB & 2 \\
LDraw & 19 & 50{,}955 & 304{,}611 & 11.96 & NL & 3 \\
USDA PDP & 12 & 35{,}207 & 162{,}465 & 9.23 & NL & 2 \\
FRA & 27 & 96{,}420 & 463{,}736 & 9.62 & NL & 2 \\
NHTSA ODI & 14 & 31{,}818 & 192{,}520 & 12.10 & NL & 2 \\
MathlibGraph & 23 & 66{,}948 & 1{,}391{,}712 & 41.58 & FB & 3 \\
CJEU & 23 & 15{,}798 & 166{,}770 & 21.11 & FB & 3 \\
\bottomrule
\end{tabular}
\end{table}

\paragraph{Splits and queries.} For each family and each target share of 100\%, 75\% and 50\% of the inference triples with new relations, the InGram generator \citep{lee2023ingram} was run with seeds 1 to 10, and the first seed was kept whose split had at least 1,839 distinct test queries and a new relation in its inference graph; seven family and target combinations in the initial panel and eight in the new-family panel had no such seed (the eight new-family combinations were Graceful17 NL-75 and NL-50; MSHA, ANS-Nomisma, USDA PDP and FRA NL-75; Taginfo FB-100; NHTSA ODI NL-50). We name a graph by its family and the generator's name for its setting, so that CORDIS NL-100 is the CORDIS split, in the NL setting, in which all inference triples have new relations. The support graph is the inference graph's observed part. After dropping test triples that repeat a support fact, we form a query in each direction for every remaining test triple and deduplicate by anchor, relation and direction. The answer set collects the answers from all splits that share the support graph, and only support facts are filtered. A query population $\Pop$ holds up to 3,000 of these queries, drawn uniformly. \Cref{tab:app-splits,tab:app-nf6-splits} give the split sizes of the two panels, and \cref{tab:app-panel-pops,tab:app-nf6-pops} the eligibility and the screen of every graph. For the initial panel, the first two replicates regenerate every split with the next two seeds that pass the same rule, up to seed 20, and the third replicate, generated after \method{}'s label allocation and the code had been fixed and before any model output on it, takes the first passing seed up to seed 40; 27 of the 29 rows found one, in all 12 families, and Sodir NL-50 and CDDA NL-75 did not (\cref{tab:app-rep-pops}). The new-family panel was regenerated with the prespecified code before any model output on it was computed. The regenerated splits had the same digests as the splits checked during selection (28 graphs across 12 families; 27 eligible, with USDA PDP NL-50 at 93.4\% adapted top-1 error; 19 passing the screen across 9 families). The earlier large pools rebuild the 17 evaluation graphs whose test split has more than 3,000 queries with the split's full query set (3,054 to 6,284 queries), and draw up to 20,000 queries from each of the six transductive benchmark graphs that pass the screen (NELL-995, DDB14 and YAGO3-10 have 3,291, 4,706 and 5,258 queries available, all used). In addition, from the ten unseen-family transductive benchmark source graphs we generated 13 medium-scale fully inductive splits with at least 1,839 distinct test queries across six source graphs in four families (17 of 30 rows failed in ten seeds) and, using eight times the medium test-seed count, nine 20,000-query pools across three source graphs in two families (DBpedia100k, Hetionet and YAGO3-10, three each; NELL23K and DDB14 were unreachable from their triple bounds of 14,144 and 17,826 queries, and 15 rows failed in ten seeds with at most 8,267 queries). For the twelve initial-panel source graphs, eight times the medium test-seed count yielded nine 20,000-query pools across four source graphs in four families (EU ETS and Theatre three each, CORDIS two, Neotoma one; 27 rows failed in ten seeds with at most 19,363 queries), each paired with its first 3,000 queries.

\begin{table}[htbp]
\centering
\caption{Split statistics of the 29 initial-panel graphs. Seed: the generator seed kept by the size rule. Relations (new): relations in the inference graph and, in parentheses, those absent from the training graph.}
\label{tab:app-splits}
\footnotesize
\begin{tabular}{l c rrrr rr}
\toprule
 & & Training graph & \multicolumn{3}{c}{Inference graph triples} & \multicolumn{2}{c}{Inference graph} \\
\cmidrule(lr){4-6}\cmidrule(lr){7-8}
Graph & Seed & triples & Support & Valid. & Test & Entities & Relations (new) \\
\midrule
Congress FB-100 & 1 & 3{,}102 & 37{,}399 & 12{,}466 & 12{,}467 & 5{,}204 & 9 (9) \\
Congress FB-75 & 1 & 3{,}102 & 14{,}338 & 4{,}779 & 4{,}780 & 5{,}109 & 22 (9) \\
Congress FB-50 & 1 & 27{,}924 & 67{,}390 & 22{,}464 & 22{,}464 & 7{,}863 & 23 (6) \\
Sodir NL-100 & 4 & 4{,}017 & 7{,}096 & 2{,}365 & 2{,}366 & 4{,}626 & 12 (12) \\
Sodir NL-50 & 5 & 9{,}312 & 4{,}203 & 1{,}401 & 1{,}401 & 3{,}198 & 28 (11) \\
Kconfig NL-100 & 4 & 4{,}353 & 7{,}018 & 2{,}340 & 2{,}340 & 6{,}979 & 4 (4) \\
\bottomrule
\end{tabular}
\end{table}

\begin{sidewaystable}
\centering
\caption{Eligibility and screen of the 29 initial-panel graphs. $N$: queries in $\Pop$. Top-1 error on the whole query population $\Pop$ for the adapted backbone, the unmodified backbone and the training-graph control. Screen: the largest fraction of the 300 screening queries, ranked by softmax response (SR) or score margin, whose empirical error is at most 0.2; a graph passes when either fraction reaches 0.10 under the adapted backbone. The unmodified backbone's screen statistics are reported and play no role in the decision. Graphs that are not eligible are not screened.}
\label{tab:app-panel-pops}
\footnotesize
\begin{tabular}{l rr rrr c cc cc c}
\toprule
 & & & \multicolumn{3}{c}{Top-1 error (\%)} & & \multicolumn{2}{c}{Screen, adapted} & \multicolumn{2}{c}{Screen, unmodified} & \\
\cmidrule(lr){4-6}\cmidrule(lr){8-9}\cmidrule(lr){10-11}
Graph & $N$ & New rel. & Adapted & Unmod. & Train. graph & Eligible & SR & Margin & SR & Margin & Passed \\
\midrule
Congress FB-100 & 3{,}000 & 9 & 69.8 & 87.5 & 86.1 & $\checkmark$ & 0.017 & 0.007 & 0.000 & 0.000 & $\times$ \\
Congress FB-75 & 3{,}000 & 9 & 85.7 & 88.6 & 90.2 & $\times$ &  &  &  &  &  \\
Congress FB-50 & 3{,}000 & 6 & 72.1 & 84.4 & 83.5 & $\checkmark$ & 0.057 & 0.067 & 0.033 & 0.003 & $\times$ \\
Sodir NL-100 & 2{,}099 & 12 & 47.1 & 53.9 & 57.0 & $\checkmark$ & 0.243 & 0.327 & 0.210 & 0.217 & $\checkmark$ \\
Sodir NL-50 & 1{,}867 & 11 & 65.6 & 66.5 & 66.9 & $\checkmark$ & 0.223 & 0.203 & 0.127 & 0.157 & $\checkmark$ \\
Kconfig NL-100 & 2{,}690 & 4 & 93.8 & 93.3 & 93.0 & $\times$ &  &  &  &  &  \\
\bottomrule
\end{tabular}
\end{sidewaystable}

\FloatBarrier
{\footnotesize
\begin{longtable}{l r rr c cc c}
\caption{The 78 graphs of the three regenerated replicates, with the columns of \cref{tab:app-panel-pops} except the number of new relations, the training-graph control and the unmodified backbone's screen statistics. Regeneration repeats the split generation, the adaptation and the screen.}\label{tab:app-rep-pops}\\
\toprule
 & & \multicolumn{2}{c}{Top-1 error (\%)} & & \multicolumn{2}{c}{Screen, adapted} & \\
\cmidrule(lr){3-4}\cmidrule(lr){6-7}
Graph & $N$ & Adapted & Unmod. & Eligible & SR & Margin & Passed \\
\midrule
\endfirsthead
\caption[]{(continued)}\\
\toprule
 & & \multicolumn{2}{c}{Top-1 error (\%)} & & \multicolumn{2}{c}{Screen, adapted} & \\
\cmidrule(lr){3-4}\cmidrule(lr){6-7}
Graph & $N$ & Adapted & Unmod. & Eligible & SR & Margin & Passed \\
\midrule
\endhead
\bottomrule
\endfoot
\multicolumn{8}{l}{\emph{Replicate 1}} \\
Congress FB-100 (Replicate 1) & 2{,}546 & 68.5 & 90.0 & $\checkmark$ & 0.133 & 0.057 & $\checkmark$ \\
Congress FB-75 (Replicate 1) & 2{,}020 & 77.5 & 82.0 & $\checkmark$ & 0.033 & 0.027 & $\times$ \\
Congress FB-50 (Replicate 1) & 3{,}000 & 87.8 & 93.2 & $\times$ &  &  &  \\
Sodir NL-100 (Replicate 1) & 2{,}345 & 60.1 & 63.6 & $\checkmark$ & 0.390 & 0.340 & $\checkmark$ \\
Kconfig NL-100 (Replicate 1) & 2{,}277 & 61.8 & 83.0 & $\checkmark$ & 0.123 & 0.057 & $\checkmark$ \\
Kconfig NL-50 (Replicate 1) & 3{,}000 & 60.5 & 66.9 & $\checkmark$ & 0.120 & 0.233 & $\checkmark$ \\
CDDA NL-100 (Replicate 1) & 3{,}000 & 58.6 & 70.8 & $\checkmark$ & 0.073 & 0.117 & $\checkmark$ \\
\end{longtable}
}
\FloatBarrier

\begin{table}[htbp]
\centering
\caption{Split statistics of the 28 graphs of the new-family panel, with the columns of \cref{tab:app-splits}.}
\label{tab:app-nf6-splits}
\footnotesize
\begin{tabular}{l c rrrr rr}
\toprule
 & & Training graph & \multicolumn{3}{c}{Inference graph triples} & \multicolumn{2}{c}{Inference graph} \\
\cmidrule(lr){4-6}\cmidrule(lr){7-8}
Graph & Seed & triples & Support & Valid. & Test & Entities & Relations (new) \\
\midrule
Graceful17 NL-100 & 1 & 1{,}470 & 14{,}044 & 4{,}681 & 4{,}682 & 8{,}022 & 3 (3) \\
MSHA NL-100 & 1 & 13{,}211 & 41{,}290 & 13{,}763 & 13{,}764 & 6{,}035 & 8 (8) \\
MSHA NL-50 & 3 & 41{,}772 & 11{,}781 & 3{,}927 & 3{,}927 & 4{,}857 & 22 (8) \\
KiCad FB-100 & 9 & 1{,}835 & 21{,}570 & 7{,}190 & 7{,}191 & 3{,}221 & 7 (7) \\
KiCad FB-75 & 1 & 6{,}660 & 8{,}155 & 2{,}719 & 2{,}719 & 3{,}286 & 18 (11) \\
KiCad FB-50 & 2 & 6{,}377 & 20{,}425 & 6{,}808 & 6{,}809 & 7{,}999 & 18 (9) \\
\bottomrule
\end{tabular}
\end{table}

\begin{sidewaystable}
\centering
\caption{Eligibility and screen of the 28 graphs of the new-family panel, with the definitions of \cref{tab:app-panel-pops}. USDA PDP NL-50 is ineligible (adapted top-1 error 93.4\%); 19 graphs across 9 families pass the screen.}
\label{tab:app-nf6-pops}
\footnotesize
\begin{tabular}{l rr rr c cc cc c}
\toprule
 & & & \multicolumn{2}{c}{Top-1 error (\%)} & & \multicolumn{2}{c}{Screen, adapted} & \multicolumn{2}{c}{Screen, unmodified} & \\
\cmidrule(lr){4-5}\cmidrule(lr){7-8}\cmidrule(lr){9-10}
Graph & $N$ & New rel. & Adapted & Unmod. & Eligible & SR & Margin & SR & Margin & Passed \\
\midrule
Graceful17 NL-100 & 3{,}000 & 3 & 56.8 & 51.2 & $\checkmark$ & 0.333 & 0.350 & 0.323 & 0.273 & $\checkmark$ \\
MSHA NL-100 & 3{,}000 & 8 & 70.4 & 74.4 & $\checkmark$ & 0.003 & 0.003 & 0.000 & 0.000 & $\times$ \\
MSHA NL-50 & 3{,}000 & 8 & 66.0 & 72.3 & $\checkmark$ & 0.087 & 0.150 & 0.087 & 0.120 & $\checkmark$ \\
KiCad FB-100 & 2{,}176 & 7 & 12.1 & 29.0 & $\checkmark$ & 1.000 & 1.000 & 0.873 & 0.040 & $\checkmark$ \\
KiCad FB-75 & 1{,}930 & 11 & 26.5 & 32.4 & $\checkmark$ & 0.717 & 0.467 & 0.700 & 0.300 & $\checkmark$ \\
KiCad FB-50 & 3{,}000 & 9 & 52.3 & 58.4 & $\checkmark$ & 0.267 & 0.193 & 0.253 & 0.090 & $\checkmark$ \\
\bottomrule
\end{tabular}
\end{sidewaystable}
\FloatBarrier

\paragraph{Standard benchmarks and newly generated benchmark splits.} The 27 published benchmark graphs and the 13 medium-scale fully inductive splits newly generated from the ten unseen-family transductive benchmark source graphs are listed by protocol tier in \cref{tab:app-cov-meta}: NELL-995 \citep{xiong2017deeppath}, NELL23K \citep{lv2020dackgr}, DDB14 \citep{wang2021pathcon}, KG20C \citep{tran2025kg20c}, YAGO3-10 \citep{dettmers2018conve}, DBpedia100k \citep{ding2018dbpedia}, PharmKG8K \citep{zheng2021pharmkg}, Hetionet \citep{himmelstein2017hetionet}, AristoV4 \citep{chen2021relation} and ConceptNet100k \citep{malaviya2020commonsense} (transductive, and source graphs of the newly generated medium splits); the inductive splits of NELL, Freebase and WordNet \citep{teru2020grail}, the small split of ILPC \citep{galkin2022ilpc} and HM 3k \citep{hamaguchi2017knowledge,liu2021indigo} (inductive); the NL and WK splits of InGram \citep{lee2023ingram} and Metafam \citep{zhou2023mtdea} (published fully inductive); and the validation queries of the backbone's three pretraining graphs. For YAGO3-10 and DBpedia100k in the transductive tier we use the test queries that were not used during development. The benchmark references identify the datasets. Evaluation used ULTRA's published dataset loaders, including the RED-GNN split of NELL-995 and the BiQUE files for ConceptNet100k.

\begin{table}[htbp]
\centering
\caption{The 27 published benchmark graphs and the 13 newly generated unseen-family fully inductive splits from benchmark source graphs: queries, top-1 error of the unmodified and adapted backbones, the screen statistics of the adapted backbone, eligibility and screen outcome. Eligibility requires an adapted top-1 error below 0.8, enough queries for $B=400$ ($100$ further labels after the 300-label screen; $N\ge1{,}839$ for the newly generated splits) and rule evidence; ineligible graphs (such as Hetionet FB-50 among the newly generated splits, at 87.6\% adapted top-1 error) are not screened.}
\label{tab:app-cov-meta}
\footnotesize
\begin{tabular}{ll r rr cc cc}
\toprule
 & & & \multicolumn{2}{c}{Top-1 error (\%)} & \multicolumn{2}{c}{Screen, adapted} & & \\
\cmidrule(lr){4-5}\cmidrule(lr){6-7}
Protocol tier & Graph & $N$ & Unmod. & Adapted & SR & Margin & Eligible & Screened \\
\midrule
Transductive, unseen family & NELL-995 & 3{,}000 & 46.2 & 36.2 & 0.690 & 0.703 & $\checkmark$ & $\checkmark$ \\
 & NELL23K & 3{,}000 & 68.2 & 67.4 & 0.090 & 0.070 & $\checkmark$ & $\times$ \\
 & DDB14 & 3{,}000 & 77.7 & 66.6 & 0.133 & 0.183 & $\checkmark$ & $\checkmark$ \\
 & KG20C & 3{,}000 & 81.6 & 70.6 & 0.083 & 0.050 & $\checkmark$ & $\times$ \\
 & YAGO3-10 & 3{,}000 & 54.2 & 42.8 & 0.543 & 0.493 & $\checkmark$ & $\checkmark$ \\
 & DBpedia100k & 3{,}000 & 57.6 & 50.3 & 0.260 & 0.267 & $\checkmark$ & $\checkmark$ \\
\bottomrule
\end{tabular}
\end{table}

\section{Implementation details}
\label{app:implementation}

\subsection{Gate inputs}
\label{app:features}

All inputs are computed from the backbone's scores for the query and from the support graph; none reads a label. \Cref{tab:app-features} lists the 32 static features. The graph features read every support fact in both directions, the reverse direction as the inverse relation, and keep parallel facts as separate edges. Personalized PageRank restarts at the anchor with probability 0.15 (damping factor 0.85), moves from an entity along one of its facts chosen uniformly at random, and is computed with ten power iterations from the restart vector, without a convergence test. It was computed for every query, so its indicator in \cref{tab:app-features} is zero throughout. Path features enumerate simple paths from the anchor to the predicted answer under three search budgets: paths of length at most two with 20 node expansions, and paths of length at most three with 200 and with 2,000 node expansions. The search is breadth-first by path length. It extends the paths of each length in the order in which it found them, scans the facts of a path's last entity in increasing order of the neighboring entity's index, then of relation and fact index, and skips entities already on the path; a path that reaches the predicted answer is recorded and not extended. One expansion scans the facts of one path's last entity, the search stops once the budget is spent, and the three budgets are read off one search to the largest. The path-support features take the three shortest paths with ties broken by fact index.

\begin{table}[htbp]
\centering
\caption{The 32 static features of the gate. ``Known answers'' are entities that already form a support fact with the anchor and the query relation; they are removed from the candidates.}
\label{tab:app-features}
\footnotesize
\begin{tabular}{p{3.6cm} p{9.4cm}}
\toprule
Features & Definition \\
\midrule
Confidence (3) & softmax response and entropy of the softmax over the candidates; score margin between the top-1 and the runner-up \\
Known answers (3) & probability mass that the softmax over all entities puts on known answers; score gap between the top-1 and the best known answer; $\log(1+{}$number of known answers$)$ \\
Candidates (1) & logarithm of the number of candidates \\
Anchor (3) & $\log(1+{}$degree$)$ of the anchor: total, outgoing and incoming \\
Relation (3) & $\log(1+{}$support facts of the query relation$)$ and its percentile among relations; $\log(1+{}$support facts of the query relation that point to the predicted answer$)$ \\
Half links (6) & whether the anchor already has a support fact of the query relation and whether the predicted answer is already the object of one, as two indicators and as a one-hot code over the four combinations \\
PageRank (2) & personalized PageRank of the predicted answer from the anchor, and an indicator that it was not computed \\
Paths (9) & one-hot code of the smallest search budget that finds a path (or none); $\log(1+{}$number of paths$)$ under each budget; $\log(1+{}$number of relation templates$)$ under the middle budget; indicator that the smallest budget finds a path \\
Path support (2) & number of distinct support facts on the three shortest paths (at most 12), under the middle and the largest budget \\
\bottomrule
\end{tabular}
\end{table}

\paragraph{Rule evidence.} For each of the backbone's top 10 candidates, simple paths of length at most three are enumerated from the anchor by the same search with 200 node expansions. Each path's sequence of relations is a template $T$ whose rule $T\Rightarrow r$ for the query relation $r$ gets the partial-completeness confidence \citep{galarraga2015amie} on the support graph with five pseudo-negatives added to the denominator \citep{meilicke2019anyburl}. A candidate's evidence $\sigma$ is the largest confidence among the templates that reach it. The five columns are $\sigma$ of the top-1; its differences to $\sigma$ of the runner-up and to the largest $\sigma$ among candidates 2 to 10; an indicator that the top-1 has positive evidence at least as large as every other candidate; and an indicator that no template with positive confidence reaches the top-1.

\paragraph{Normalization and fit.} Continuous static features are mapped to their within-graph quantiles over $\Pop$, and each rule-evidence value to its midrank within $\Pop$ divided by the size of $\Pop$; the original split used $\Ev$ instead. The logistic regression uses scikit-learn's default L2 penalty with $C=1$ and at most 5,000 iterations, on inputs standardized with the mean and standard deviation of $\Lfit$ and clipped to $[-6,6]$. The fallback for a single-class $\Lfit$ uses the source gate on the adapted model's static features; it was never used in the initial panel or in any evaluation of \method{} across all sets, backbones and follow-ups.

\subsection{Baselines}
\label{app:baselines}

Under the shared-screen protocol, all baselines use the same 300-label screen and are certified by the same certificate on the same $n=B-300$ further labels as the original split, and baselines that require no target fitting give all $n$ further labels to the certificate. Under the equal-budget protocol at total budget $B$, unscreened baselines run on the full query population $\Pop$ without a screen: scorers that require no target fitting give all $B$ labels to the certificate, and the target static gate fits on the first $B/2$ labels and calibrates on the remaining $B/2$. For the KMM-weighted source gate, we recompute selective kernel mean matching on the full population $\Pop$ under the equal-budget protocol. The shared-screen protocol uses the post-screen population $\Ev$.
\begin{itemize}
    \item \emph{Source gate}: \method{}'s standardized logistic regression over the 32 static features, fit on 9,000 labeled queries from the validation splits of the three pretraining graphs answered by the unmodified backbone. Only the continuous features are quantile-normalized within each graph.
    \item \emph{Target static gate}: the same model fit on $\Lfit$ and certified with $\Lcal$; if $\Lfit$ has one class, it falls back to the source gate.
    \item \emph{Softmax response} and \emph{score margin} of the backbone.
    \item \emph{Source-calibrated temperature}: a variant of temperature scaling \citep{guo2017calibration} that fits the temperature to top-1 correctness instead of the label: the softmax at the temperature that minimizes the binary negative log-likelihood of top-1 correctness on the 9,000 source queries, over a logarithmic grid of 241 values from 0.05 to 20.
    \item \emph{Source-trained correctness classifier}: a histogram gradient boosting classifier with scikit-learn's default settings, trained on the 9,000 source queries with the 37 inputs of \method{}, scoring one minus the predicted probability of an error \citep{kamath2020selective}.
    \item \emph{Checkpoint disagreement}: the probability that ULTRA's released four-graph checkpoint assigns to the answer of the three-graph checkpoint.
    \item \emph{KMM-weighted source gate}: selective kernel mean matching \citep{laghuvarapu2026kmmcp} on the static features (Gaussian kernel with the median bandwidth, approximated by 4,096 random Fourier features) chooses half of the target queries as an overlap set and weights the source queries \citep{huang2006kmm}; the source gate is refit with these weights, and queries outside the overlap set are ranked after all others.
    \item A query-level adaptation of the neighborhood score diffusion of \citet{zargarbashi2023daps}, $s=(1-\lambda)\,\mathrm{sr}+\lambda\cdot{}$(mean softmax response of neighboring queries), selects $\lambda=0$ on the source graphs and therefore equals softmax response.
\end{itemize}

\paragraph{KMM-CP under its own protocol.} KMM-CP constructs conformal prediction sets using selective kernel mean matching, so we also ran it as published, with prediction-set coverage as the outcome rather than certified answers. The conformity score is the rank of the best true answer, the prediction set contains the candidates ranked at most $q$, and 9,000 labeled source queries form the calibration set. Selective kernel mean matching selects half of $\Ev$ and weights the source queries, and coverage is stated for the selected half. The references are unweighted calibration on the source queries and split conformal prediction with 100 or 500 uniform target labels. \Cref{tab:app-kmmcp} reports the cutoffs and coverages.

\subsection{Fine-tuning pipelines}
\label{app:finetune}

For CORDIS, EU ETS and Neotoma, ULTRA's released three-graph checkpoint was fine-tuned on the training graph of each evaluation graph with the published objective and optimizer settings (AdamW, learning rate $5\times10^{-4}$, 256 strict negatives) for three epochs, with batch size 64 as in the paper or 16 as in the released code. A checkpoint was kept after every epoch, and one was selected in four ways: (i) highest filtered mean reciprocal rank (MRR) on the published validation split, which uses labels outside our budget; (ii) highest filtered MRR, or lowest top-1 error, on the first half of the further or total target labels ($n/2$ under the shared-screen protocol, $B/2$ under the equal-budget protocol), using those queries' answer sets for checkpoint selection and reserving the second half of the target labels for the certificate; (iii) highest MRR on the first 300 target labels; and (iv) the last epoch. The selected model was certified with its softmax response or score margin (with all $n$ further labels or all $B$ labels when no target labels select a checkpoint, with the second half under (ii), or with the $B-300$ further labels under (iii)), or with the gate of \method{}. For checkpoint choice (iii) with the gate, the two protocols differ in gate fitting. The first 300 labels select the checkpoint. Under the shared-screen protocol the gate fits on the first half of the further labels and calibrates on the other half. Under the equal-budget protocol it fits on the first $\max(300,B/2)$ labels, including the 300 used for selection, and calibrates on the remainder. Pipelines (ii) to (iv) use no labels beyond the budget; pipeline (i) is reported separately as using extra validation labels. Specifically, checkpoint selection (i) follows the published filtered validation protocol, whose filter set contains the support facts together with all validation positives and all test positives, so that checkpoint selection uses test truth outside the budget (reusing the same validation queries across the three epochs). Validation and test queries can also overlap, so these pipelines can certify answers that are known validation answers. For example, in one repetition on CORDIS NL-100 at $B=800$, 5 of 1,012 certified queries also appeared in the validation split and 3 had their top-1 answer equal to a validation true answer. For this extra-validation group, ``never-labeled'' therefore holds only relative to the $B$ drawn target queries. The initial panel's graphs were fine-tuned with the three seeds used for adaptation and the replicates' graphs with one seed, which gave 52 runs for CORDIS and EU ETS and 18 for Neotoma.

\subsection{Rule baseline}
\label{app:rules}

We implemented a variant of the baseline of \citet{meilicke2026simple} on each target support graph. With $\rho$ and $\sigma$ ranging over relations and their inverses, it uses four rule patterns: $\rho(X,c)$ with the share of $\rho$'s facts whose object is $c$; $\rho(X,c)\leftarrow\exists Y\,\sigma(X,Y)$ for $\sigma$ other than $\rho$ and its inverse; $\rho(X,c)\leftarrow\sigma(X,d)$; and $\rho(X,Y)\leftarrow\sigma(X,Y)$ for $\sigma\ne\rho$, each with the confidence of its pattern counted on the support graph. One predictor uses these confidences and another adds five pseudo-negatives to every denominator. Where the published baseline scores a candidate by its highest-confidence rule, we rank candidates by AnyBURL's max+ aggregation over the four highest confidences \citep{meilicke2019anyburl}, which orders them by the highest confidence and breaks its ties by the next ones. Remaining ties are broken by entity identifier, and the scores certified are the top-1 rule confidence and its margin over the runner-up. A query that no rule reaches keeps its place with confidence zero and counts as an error.

\subsection{Alternative certificates}
\label{app:certs}

Each alternative certificate keeps the scores, screening outcome and calibration set $\Lcal$ (under both the original split on screened graphs in the shared-screen protocol and \method{} under the equal-budget protocol at $B=800$ and $1{,}300$) and replaces only the rule that sets the score threshold. As with the deployed certificate, only the never-labeled queries $\U$ above the threshold are answered.
\begin{itemize}
    \item \emph{Hypergeometric certificate with a union bound.} Thresholds are fixed at the quantiles of the scores on $\Lcal\cup\U$, the queries the gate was not fit on, for the 16 coverages 0.02, 0.04, 0.06, 0.08, 0.10, 0.12, 0.15, 0.18, 0.21, 0.24, 0.28, 0.32, 0.36, 0.40, 0.45 and 0.50, without labels. At threshold $j$, let $M_j$ be the number of queries of $\Lcal\cup\U$ above it, $n_j$ the number of calibration queries above it and $e_j$ their errors. Because $\Lcal$ is a uniform sample of $\Lcal\cup\U$, $e_j$ given $n_j$ is hypergeometric with the unknown number $K_j$ of errors among the $M_j$ queries, and the exact upper confidence bound $K^{\mathrm{up}}_j$ at level $\delta/16$ holds for all thresholds at once with probability at least $1-\delta$. Threshold $j$ is certified when $K^{\mathrm{up}}_j-e_j\le\alpha(M_j-n_j)$, which bounds the false-answer proportion among the $M_j-n_j$ never-labeled queries above it, and the certified threshold with the largest coverage is deployed. This is the same guarantee as \eqref{eq:guarantee}.
    \item \emph{Learn then Test with a binomial test} \citep{angelopoulos2025ltt}. A label-free lattice of coverages in steps of 0.02, starting where a level-$\delta$ binomial test could reject an observed risk of $\alpha/2$, is converted into score thresholds as above. Fixed-sequence testing walks from the smallest coverage upward, rejects the hypothesis that the risk above the threshold exceeds $\alpha$ when the binomial probability of at most the observed number of errors among the accepted calibration queries is at most $\delta$, stops at the first non-rejection, and deploys the threshold corresponding to the last rejected hypothesis.
    \item \emph{Selection with guaranteed risk (SGR)} \citep{geifman2017selective}. A bisection over the number of accepted calibration queries runs for $\lceil\log_2 n_c\rceil$ steps; a candidate is certified when the Clopper--Pearson upper bound on its risk at level $\delta/\lceil\log_2 n_c\rceil$ is at most $\alpha$, and the certified candidate with the largest coverage is deployed.
\end{itemize}
Learn then Test and SGR bound the risk under the distribution of the score, not the false-answer proportion of the never-labeled set.

\subsection{Second backbone, perturbations, support size, starting points and source graphs}
\label{app:variants}

\paragraph{TRIX.} The released TRIX entity-prediction checkpoint, pretrained on the same three graphs, was adapted with TRIX's own link-prediction objective and the same recipe as ULTRA across all 107 graphs of the initial panel and its three replicates and all 28 graphs of the new-family panel at seed 0, plus seeds 1 and 2 on the 14 screened initial-panel graphs. Its shared-screen and equal-budget baselines run on the unmodified TRIX, with the source gate trained on TRIX's source-graph scores.

\paragraph{Flock.} The released Flock entity-prediction checkpoint, pretrained on the same three graphs, runs with the configuration that Flock's own scripts use on the inductive benchmarks, among them the splits of the InGram generator \citep{lee2023ingram}: in each of six refinements, 16 random walks of length 128 start from the query's anchor, 16 from random entities and 16 from edges sampled evenly over relations, and inference averages 16 samples. The walks are drawn from generators seeded by each batch's anchors, relations and directions, never by an answer, and the model runs in deterministic mode, so a checkpoint's scores do not depend on what ran before. On the first inductive split of FB15k-237 \citep{teru2020grail}, our forward pass yields a filtered MRR of 0.5029, and Flock's own evaluation yields 0.5015. Adaptation used Flock's objective, binary cross-entropy against 256 strict negatives weighted by self-adversarial sampling at temperature 1, with the same recipe as ULTRA: on the 14 screened initial-panel graphs at seed 0 it took 789 to 4{,}000 batches per graph and 2.04 GPU-hours in all on shared cards, and the same recipe and 4{,}000-batch cap were applied across all 107 graphs of the four initial-panel sets, all 28 graphs of the new-family panel, and seeds 1 and 2 on the 14 screened initial-panel graphs. Its shared-screen and equal-budget baselines run on the unmodified Flock, with the source gate trained on Flock's scores for the same source queries as ULTRA's.

\paragraph{Structural perturbations.} ULTRA builds a graph over relations from the support facts. We perturbed this relation graph at four levels: rewiring that preserves degrees and reciprocal pairs; relabeling relation nodes within classes of equal degree profile; arbitrary relabeling of relation nodes; and random endpoints for every edge type. The entity-level support graph, the queries and the answers are unchanged. Adaptation and every later forward pass used the same perturbed relation graph, and the baselines ran on the unmodified backbone with the same perturbed graph; equal-budget runs at $B=800$ and $1{,}300$ re-evaluated the screen on each perturbed graph's adapted model in every repetition.

\paragraph{Support-graph size.} Nested random subsets keep 25\%, 50\% and 75\% of the support facts, each with its inverse. The relation graph is rebuilt on the kept facts, the queries and held-out answers stay the same, and removed support facts of the same anchor and relation count as acceptable answers, because the system no longer knows them. Adaptation, rule-evidence extraction and (in equal-budget runs at $B=800$ and $1{,}300$) screening are repeated on each reduced support graph. The number of adaptation batches is determined by the number of retained support triples.

\paragraph{Starting checkpoints.} Adaptation started from ULTRA's released four-graph and fifty-graph checkpoints instead of the three-graph checkpoint; none of the three checkpoints was pretrained on any of the four evaluation graphs.

\paragraph{Source graphs of a pretrained gate.} The gate of \method{}, trained on source graphs instead of target labels and certified with all $n=B-300$ further labels under the shared-screen protocol, was trained on 13 sets of source graphs: the seven non-empty subsets of the three pretraining graphs, the three graphs together with one of Hetionet, PharmKG8K, DDB14, KG20C or Metafam, and all eight. $D(Z)$ is the energy distance between the target query population's 37 gate inputs and those of the source mixture, estimated by a U-statistic.

\subsection{Software and compute}

Models ran with PyTorch 2.1.2 and PyTorch Geometric 2.4.0 under Python 3.10.20 on NVIDIA H100 PCIe GPUs. Gates, rule baselines and certificates ran on CPUs under Python 3.12.7 with NumPy 1.26.4, SciPy 1.13.1 and scikit-learn 1.5.1; the graph features also used NumPy 1.26.4. Random streams for label draws, tie-breaking keys, randomized $p$-values and reference samples are derived from the graph identifier, the budget and the draw index, so all methods see the same labels in every draw.

\section{Additional results}
\label{app:results}

Unless noted otherwise, tables under the shared-screen protocol report certified answer rates in percent ($|\Rset|/(N-B)=|\Rset|/|\U|$ on screened graphs at total target-label budgets $B=400$, $800$ and $1{,}300$, corresponding to $n=100$, $500$ and $1{,}000$ further labels after the 300-label screen) and paired differences of the original split minus the comparison in percentage points over 200 paired label draws, with family values averaging the family's screened graphs equally. Tables under the equal-budget protocol report certified answer rates in percent ($|\Rset|/(N-B)$ across all generated graphs, with the 300-label screen redrawn in every repetition and a failed screen giving zero) and paired differences of \method{} minus the comparison at equal total budgets $B$, with graphs weighted equally within each family and all families weighted equally within each set (in the newly generated benchmark-pool summaries of \cref{tab:app-s38-pools,tab:app-rev-sens}, pools are averaged within a source graph, source graphs within a family, then families). Where results are summarized across set-by-family or setting comparisons, a \emph{cell} is one evaluated comparison unit (one set-by-family pair at a fixed budget unless noted), and \emph{H/L/I} counts the cells whose two-sided 95\% paired interval lies wholly above zero, lies wholly below zero, or covers zero, respectively. A dagger ($^\dagger$) marks a two-sided 95\% interval that covers zero.

\FloatBarrier
\subsection{Allocation selection, prospective confirmations and large pools}
\label{app:revised}

\begin{figure}[htbp]
\centering
\includegraphics[width=\textwidth]{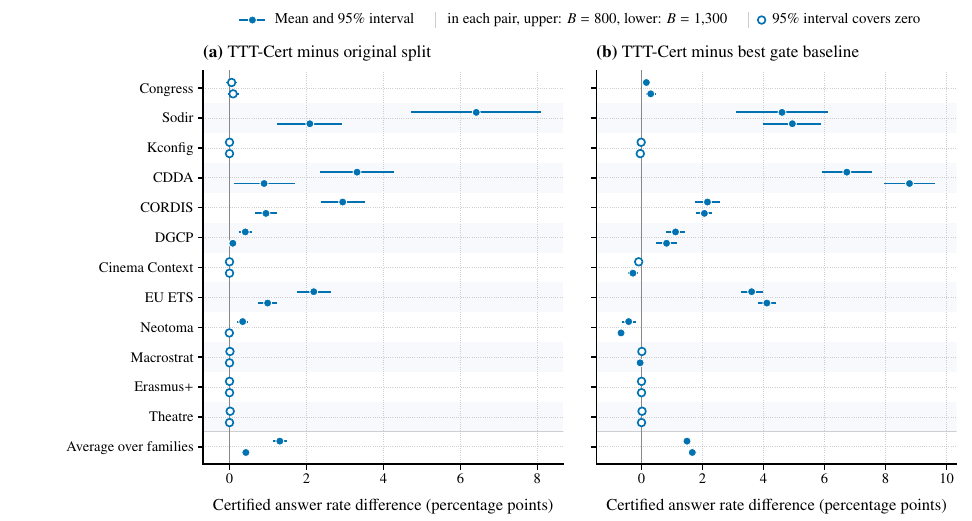}
\caption{First prospective confirmation on Replicate 3 (27 graphs, 12 families), run once after \method{}'s allocation was fixed, under the equal-budget protocol at total budgets $B=800$ and $1{,}300$ labels over 200 repetitions, with the screen redrawn in each and graphs weighted equally within each family. Within each row, the upper mark is $B=800$ and the lower $B=1{,}300$; circles show the mean difference in certified answer rate and horizontal segments its 95\% interval, and a circle is filled when its interval excludes zero. The bottom row is the average over the 12 families, on which the confirmation criterion rests. Solid gray vertical lines mark zero.}
\label{fig:app-confirm}
\end{figure}

\Cref{tab:app-select} gives the selection of \method{}'s label allocation on the 80 generated graphs of the initial panel and the first two replicates under the equal-budget protocol. \Cref{tab:app-r3-fam,tab:app-r3-ops} report its first prospective confirmation on Replicate 3 per family and in labels and answers, and \cref{tab:app-nf6-fam,tab:app-nf6-ops} its second prospective confirmation on the new-family panel per family (alongside shared-screen gains of the original split on the nine families with a screened graph) and in labels and answers. Both prospective confirmations required lower 95\% bounds above zero at $B=800$ and $1{,}300$ for \method{}'s family-averaged gains over the original split and over the best gate baseline, with no rejected violation test of \method{}. The initial evaluation's five-point threshold, condition on the area under the risk--coverage curve (AURC) and deployment-time limit were not part of the prospective criterion. On the new-family panel, the redrawn 300-label screen passed in 70.65\% of repetitions when weighted equally across families (69.13\%, or 3{,}871 of 5{,}600, pooled across graphs and repetitions); at 1{,}300 labels in \cref{tab:app-nf6-fam}, \method{} minus the original split on LDraw was $+0.06$ $[-0.00, 0.13]$ percentage points, and against the best gate baseline Graceful17 was $-0.42$ $[-0.82, -0.02]$ and LDraw was $-0.15$ $[-0.29, -0.01]$. \Cref{tab:app-r3-cond} reports \method{}'s allocation under the shared-screen protocol across all five sets, \cref{tab:app-r3-trix} shared-screen TRIX results on Replicate 3, and \cref{tab:app-big,tab:app-s38-pools,tab:app-rev-exposure,tab:app-rev-sens} the earlier large pools, the 49 newly generated unseen-family fully inductive splits and 20,000-query pools, and the reverse-equivalent support-edge exposure and subset-rescoring sensitivity analysis across all six generated evaluation sets. \Cref{fig:app-confirm} plots the per-family differences of \cref{tab:app-r3-fam} with their 95\% intervals.

On the 23 earlier large pools (\cref{tab:app-big}), no interval against the original split lay below zero, and 37 of the 46 pool-by-budget cells against the best gate baseline lay wholly above zero (with 2 below zero where the certified answer rate was under 1\%), reaching up to 8{,}820 certified answers on average on Hetionet. On the 49 newly generated pools, we evaluated \method{} under the equal-budget protocol at 800 and 1{,}300 labels. Across the 49 newly generated splits and 20,000-query pools (\cref{tab:app-s38-pools}; 98 pool-by-budget cells), 65 of the 98 paired intervals lay wholly above zero and none lay wholly below zero against the original split, and 64 of 98 lay wholly above zero against the best gate baseline (23 of 36 on the full 20,000-query pools, with none wholly below zero). Three medium-split intervals favored the best gate baseline: NELL-995 NL-50 was $-4.91$ $[-6.51, -3.32]$ and $-6.49$ $[-8.01, -4.98]$ percentage points at $B=800$ and $1{,}300$, and Hetionet FB-75 was $-0.15$ $[-0.28, -0.02]$ at $B=1{,}300$. Against the unscreened same gate on the adapted backbone, all ten group averages ($-0.04$ to $-1.23$ points) and 35 of the 98 cells lay below zero (on the 3{,}000-query prefix of DBpedia100k NL-50 at $B=1{,}300$, the difference from the unscreened adapted gate was $-6.32$ $[-7.53, -5.12]$). Against the adapted softmax response, 48 of 98 cells lay above zero and 19 below zero (on the full 20{,}000-query EU ETS NL-100 pool at $B=800$, the difference from adapted softmax response was $-3.12$ $[-3.75, -2.49]$, and on the 20,000-query pools from initial-panel source graphs, \method{} minus adapted softmax response averaged $-0.53$ $[-1.04, -0.02]$ points at $B=800$ and $+0.58$ $[0.12, 1.03]$ at $B=1{,}300$). On the medium split NELL-995 NL-50, adaptation raised filtered MRR from 0.417 to 0.475 and Hits@10 from 0.622 to 0.721, yet lowered the certified answer rate of both the screened gate ($-7.09$ and $-8.82$ points) and the unscreened gate ($-7.09$ and $-8.76$). On ten newly generated splits, \method{} returned no certified answers in 86\% to 100\% of repetitions, and its difference from the original split ranged from $-0.26$ to $+0.71$ points (against the original split, medium DBpedia100k NL-100 was $+0.46$ $[0.06, 0.87]$ at $B=800$): the full and prefix pools of DBpedia100k NL-100 and Hetionet FB-50, five medium splits (Hetionet FB-50 and FB-75, DBpedia100k NL-75 and NL-100, and NELL-995 NL-100), and the three full Theatre splits with their prefixes. Comparing the eighteen 20,000-query fully inductive pools with their matched 3,000-query prefixes, family-equal certified answer rates were 35.08\% and 37.20\% on the benchmark 20,000-query pools versus 35.29\% and 37.29\% on their prefixes (gains over the best gate baseline $+5.26$ and $+5.33$ versus $+5.93$ and $+5.95$), and 9.91\% and 12.48\% on the initial-panel 20,000-query pools versus 10.00\% and 11.57\% on their prefixes ($+4.51$ and $+5.69$ versus $+5.06$ and $+5.34$); the gain over the best gate baseline changed sign on EU ETS NL-100 at $B=800$ ($-0.76$ on the 20,000-query pool versus $+1.24$ on the prefix) and on CORDIS NL-75 at $B=1{,}300$ ($+4.06$ versus $-0.16$) besides near-zero pools. Mean certified answer counts rose in 31 of the 36 matched graph-by-budget pairs, tied at zero in four, and fell from 1.84 to 0 in one (Theatre NL-75 at $B=800$), reaching up to a mean of 18{,}091 certified answers on Hetionet FB-100 at $B=800$ (94.2\% certified answer rate) against 2{,}069 on its 3,000-query prefix. Under the registered reverse-edge rule of \cref{tab:app-rev-exposure}, the only exposure outside the new pools was Sodir NL-50 on the initial panel, at 0.43\%.

\begin{table}[htbp]
\centering
\caption{Selection of \method{}'s label allocation under the equal-budget protocol on the 80 generated graphs of the initial panel and the first two replicates: each candidate's certified answer rate minus that of the original split (percentage points) at total budgets $B=800$ and $1{,}300$ labels, averaged over the 12 families of each set, and the mean over the six cells. Reuse: the gate fit on the 300 screening labels and all $B-300$ further labels given to the certificate. Pooled: the gate fit on the screening labels and the first half of the further labels, the certificate on the second half. \method{}: the gate fit on the first half of all $B$ labels, the screening labels included. The rule, fixed before the runs, takes the highest mean among the candidates that are above the original split in all six cells; candidates within 0.05 points of the highest tie, and a tie goes to the larger smallest difference.}
\label{tab:app-select}
\footnotesize
\begin{tabular}{l rrrrrr r}
\toprule
 & \multicolumn{2}{c}{Initial panel} & \multicolumn{2}{c}{Replicate 1} & \multicolumn{2}{c}{Replicate 2} & \\
\cmidrule(lr){2-3}\cmidrule(lr){4-5}\cmidrule(lr){6-7}
Candidate $-$ original split & 800 & 1{,}300 & 800 & 1{,}300 & 800 & 1{,}300 & Mean \\
\midrule
Reuse & +1.58 & +0.21 & +1.51 & +0.28 & +1.05 & +0.13 & +0.80 \\
Pooled & +0.94 & +0.44 & +0.93 & +0.42 & +0.58 & +0.19 & +0.58 \\
\method{} & +1.61 & +0.60 & +1.46 & +0.58 & +1.07 & +0.29 & \textbf{+0.93} \\
\bottomrule
\end{tabular}
\end{table}

\begin{table}[htbp]
\centering
\caption{First prospective confirmation on Replicate 3 (27 graphs, 12 families) under the equal-budget protocol, per family: \method{} minus the original split and minus the best gate baseline, and, without the screen, the same gate's rate on the adapted backbone minus its rate on the unmodified backbone, in certified answer rate (percentage points) at total budgets $B=800$ and $1{,}300$ labels over 200 repetitions. $^\dagger$: the 95\% interval covers zero.}
\label{tab:app-r3-fam}
\footnotesize
\begin{tabular}{l rr rr rr}
\toprule
 & \multicolumn{2}{c}{\method{} $-$ original split} & \multicolumn{2}{c}{\method{} $-$ best gate baseline} & \multicolumn{2}{c}{Adaptation, unscreened gate} \\
\cmidrule(lr){2-3}\cmidrule(lr){4-5}\cmidrule(lr){6-7}
Family & 800 & 1{,}300 & 800 & 1{,}300 & 800 & 1{,}300 \\
\midrule
Congress & +0.05$^{\dagger}$ & +0.09$^{\dagger}$ & +0.16 & +0.30 & +0.42 & +0.97 \\
Sodir & +6.41 & +2.09 & +4.61 & +4.95 & $-$1.05$^{\dagger}$ & +0.52$^{\dagger}$ \\
Kconfig & +0.00$^{\dagger}$ & +0.00$^{\dagger}$ & $-$0.01$^{\dagger}$ & $-$0.04$^{\dagger}$ & +0.25 & +0.44 \\
CDDA & +3.31 & +0.90 & +6.73 & +8.78 & +6.09 & +7.69 \\
CORDIS & +2.94 & +0.95 & +2.16 & +2.06 & +0.71 & +0.61 \\
DGCP & +0.41 & +0.09 & +1.11 & +0.82 & +4.00 & +4.49 \\
Cinema Context & +0.00$^{\dagger}$ & +0.00$^{\dagger}$ & $-$0.09$^{\dagger}$ & $-$0.28 & +0.09$^{\dagger}$ & $-$0.12$^{\dagger}$ \\
EU ETS & +2.19 & +0.99 & +3.61 & +4.11 & +1.61 & +2.44 \\
Neotoma & +0.34 & $-$0.01$^{\dagger}$ & $-$0.42 & $-$0.67 & $-$0.28$^{\dagger}$ & +0.17$^{\dagger}$ \\
Macrostrat & +0.01$^{\dagger}$ & +0.00$^{\dagger}$ & +0.01$^{\dagger}$ & $-$0.05 & $-$0.04$^{\dagger}$ & $-$0.05 \\
Erasmus+ & +0.00$^{\dagger}$ & +0.00$^{\dagger}$ & +0.00$^{\dagger}$ & +0.00$^{\dagger}$ & +0.00$^{\dagger}$ & +0.04$^{\dagger}$ \\
Theatre & +0.02$^{\dagger}$ & +0.00$^{\dagger}$ & +0.02$^{\dagger}$ & +0.00$^{\dagger}$ & +0.09$^{\dagger}$ & +0.01$^{\dagger}$ \\
\bottomrule
\end{tabular}
\end{table}

\begin{table}[htbp]
\centering
\caption{First prospective confirmation on Replicate 3 under the equal-budget protocol: labels acquired, certified answers, certified answer rate and the fraction of repetitions without a certified answer, averaged over the 12 families, for the main policies at total budgets $B=800$ and $1{,}300$ labels. The screened policies stop after 300 labels when the screen fails; the other policies spend all $B$ labels.}
\label{tab:app-r3-ops}
\footnotesize
\begin{tabular}{l r rrrr}
\toprule
Policy & $B$ & Labels & Certified answers & Rate (\%) & No answer \\
\midrule
\method{} (screened) & 800 & 463 & 121.7 & 6.14 & 0.74 \\
Original split (screened) & 800 & 463 & 97.5 & 4.84 & 0.78 \\
Unscreened gate & 800 & 800 & 129.5 & 6.55 & 0.70 \\
Best gate baseline & 800 & 800 & 96.7 & 4.65 & 0.78 \\
Adapted softmax response & 800 & 800 & 110.5 & 5.58 & 0.71 \\
Same gate, unmodified backbone & 800 & 800 & 114.3 & 5.56 & 0.76 \\
\addlinespace[2pt]
\method{} (screened) & 1{,}300 & 625 & 102.2 & 6.96 & 0.73 \\
Original split (screened) & 1{,}300 & 625 & 96.4 & 6.54 & 0.73 \\
Unscreened gate & 1{,}300 & 1{,}300 & 110.8 & 7.56 & 0.66 \\
Best gate baseline & 1{,}300 & 1{,}300 & 83.5 & 5.30 & 0.76 \\
Adapted softmax response & 1{,}300 & 1{,}300 & 86.2 & 5.76 & 0.68 \\
Same gate, unmodified backbone & 1{,}300 & 1{,}300 & 95.3 & 6.13 & 0.73 \\
\bottomrule
\end{tabular}
\end{table}

\begin{table}[htbp]
\centering
\caption{Second prospective confirmation on the new-family panel (28 graphs, 12 families), per family: equal-budget differences in certified answer rate (percentage points) at total budgets $B=800$ and $1{,}300$ labels over 200 repetitions across all 12 families, and, in the last two columns, the gain of the original split over the best gate baseline under the shared-screen protocol on the nine families with a screened graph (n/a: no graph passes the recorded screen, or contrast not computed in that row). FCDO and KiCad together account for 75.4\% and 72.9\% of the 12-family mean gain over the best gate baseline, the median family gains are 0.75 and 1.39 points, and Graceful17 and LDraw fall below zero at $B=1{,}300$. Bottom rows: Family mean and a hindsight descriptive robustness check excluding KiCad's three graphs (11 families, 25 graphs, 800 remaining ULTRA policy cells with 0 Holm rejections; 95\% intervals $[2.03, 2.46]$ and $[0.77, 1.07]$ over the original split, $[5.20, 5.63]$ and $[5.55, 5.97]$ over the best gate baseline). In the Family mean row, the first six means cover all 12 families and the final two cover the nine families with a passing recorded screen. For individual families, a dagger marks a two-sided 95\% interval containing zero in the first six columns or a minimum one-sided lower bound at or below zero in the final two. The family-mean row uses two-sided 95\% intervals in all eight columns.}
\label{tab:app-nf6-fam}
\footnotesize
\setlength{\tabcolsep}{4.2pt}
\begin{tabular}{l rr rr rr rr}
\toprule
 & \multicolumn{2}{c}{\method{} $-$ original split} & \multicolumn{2}{c}{\method{} $-$ best gate baseline} & \multicolumn{2}{c}{Adaptation, unscreened gate} & \multicolumn{2}{c}{Orig.\ split, screened} \\
\cmidrule(lr){2-3}\cmidrule(lr){4-5}\cmidrule(lr){6-7}\cmidrule(lr){8-9}
Family & 800 & 1{,}300 & 800 & 1{,}300 & 800 & 1{,}300 & 800 & 1{,}300 \\
\midrule
Graceful17 & +4.78 & +0.68 & +0.18$^{\dagger}$ & $-$0.42 & +0.15$^{\dagger}$ & $-$0.57 & $-$1.17$^{\dagger}$ & +0.25$^{\dagger}$ \\
MSHA & +0.78 & +0.62 & +0.90 & +1.61 & $-$0.07$^{\dagger}$ & +0.05$^{\dagger}$ & +1.52 & +3.01 \\
KiCad & +4.24 & +1.12 & +12.98 & +12.22 & +9.61 & +9.26 & +13.70 & +13.25 \\
FCDO & +3.44 & +0.98 & +41.74 & +42.87 & +25.83 & +24.99 & +39.41 & +41.43 \\
ANS-Nomisma & +2.41 & +0.92 & +5.39 & +4.22 & +1.96 & +1.85 & +8.61 & +4.09 \\
Taginfo & +1.52 & +0.65 & +0.17$^{\dagger}$ & +0.67 & $-$0.43$^{\dagger}$ & $-$0.66 & +1.00 & +1.34 \\
LDraw & +0.11 & +0.06$^{\dagger}$ & $-$0.04$^{\dagger}$ & $-$0.15 & $-$0.22 & $-$0.27 & n/a & n/a \\
USDA PDP & +0.00$^{\dagger}$ & +0.00$^{\dagger}$ & +0.00$^{\dagger}$ & +0.00$^{\dagger}$ & +0.00$^{\dagger}$ & $-$0.01$^{\dagger}$ & n/a & n/a \\
FRA & +1.89 & +1.90 & +4.53 & +6.63 & +0.87 & +0.92 & +2.92 & +4.62 \\
NHTSA ODI & +4.92 & +2.25 & +0.59$^{\dagger}$ & +1.17$^{\dagger}$ & +2.10 & +2.40 & +2.00$^{\dagger}$ & +6.65 \\
MathlibGraph & +0.66 & +0.74 & +0.33$^{\dagger}$ & +1.10 & +0.77 & +1.69 & n/a & n/a \\
CJEU & +4.24 & +1.28 & +5.78 & +5.70 & +3.28 & +3.47 & +4.86 & +5.93 \\
\midrule
Family mean & +2.41 & +0.93 & +6.05 & +6.30 & +3.65 & +3.59 & +8.09 & +8.95 \\
Excl.\ KiCad (with hindsight) & +2.25 & +0.92 & +5.42 & +5.76 & n/a & n/a & n/a & n/a \\
\bottomrule
\end{tabular}
\end{table}

\begin{table}[htbp]
\centering
\caption{Second prospective confirmation on the new-family panel under the equal-budget protocol: labels acquired, certified answers, certified answer rate and the fraction of repetitions without a certified answer, averaged over the 12 families, at total budgets $B=800$ and $1{,}300$ labels.}
\label{tab:app-nf6-ops}
\footnotesize
\begin{tabular}{l r rrrr}
\toprule
Policy & $B$ & Labels & Certified answers & Rate (\%) & \shortstack{No certified answers\\(fraction of repetitions)} \\
\midrule
\method{} (screened) & 800 & 653 & 364.5 & 22.28 & 0.45 \\
Original split (screened) & 800 & 653 & 321.8 & 19.87 & 0.52 \\
Unscreened gate & 800 & 800 & 372.2 & 22.81 & 0.42 \\
Best gate baseline & 800 & 800 & 255.3 & 16.24 & 0.54 \\
Adapted softmax response & 800 & 800 & 244.0 & 15.53 & 0.54 \\
Same gate, unmodified backbone & 800 & 800 & 309.5 & 19.16 & 0.42 \\
\addlinespace[2pt]
\method{} (screened) & 1{,}300 & 1{,}007 & 270.7 & 23.60 & 0.41 \\
Original split (screened) & 1{,}300 & 1{,}007 & 258.7 & 22.67 & 0.44 \\
Unscreened gate & 1{,}300 & 1{,}300 & 279.0 & 24.36 & 0.35 \\
Best gate baseline & 1{,}300 & 1{,}300 & 187.8 & 17.30 & 0.49 \\
Adapted softmax response & 1{,}300 & 1{,}300 & 171.7 & 15.80 & 0.49 \\
Same gate, unmodified backbone & 1{,}300 & 1{,}300 & 235.0 & 20.77 & 0.34 \\
\bottomrule
\end{tabular}
\end{table}

\begin{table}[htbp]
\centering
\caption{\method{}'s label allocation evaluated under the shared-screen protocol on the screened graphs of all five sets, using the label draws of the initial evaluation at total budgets $B=400$, $800$ and $1{,}300$ labels ($100$, $500$ and $1{,}000$ further labels after the 300-label screen): paired differences in certified answer rate on the original split's never-labeled queries (percentage points), family averages. \method{} fits on the 300 screening labels and any further labels needed to reach $\max(300,B/2)$. The best gate baseline and adapted softmax response share the recorded screen and use only further labels for fitting or calibration. At $B=400$, \method{} coincides with Reuse. Adapted SR: adapted softmax response with all $B-300$ further labels given to the certificate. $^\dagger$: the 95\% interval covers zero.}
\label{tab:app-r3-cond}
\footnotesize
\begin{tabular}{l c rrr rrr rrr}
\toprule
 & & \multicolumn{3}{c}{\method{} $-$ original split} & \multicolumn{3}{c}{\method{} $-$ best gate baseline} & \multicolumn{3}{c}{\method{} $-$ adapted SR} \\
\cmidrule(lr){3-5}\cmidrule(lr){6-8}\cmidrule(lr){9-11}
Set & Families & 400 & 800 & 1{,}300 & 400 & 800 & 1{,}300 & 400 & 800 & 1{,}300 \\
\midrule
Initial panel & 8 & +9.05 & +4.70 & +2.42 & +11.15 & +15.37 & +14.47 & +4.17 & +7.67 & +9.18 \\
Replicate 1 & 8 & +7.48 & +2.58 & +1.05 & +8.47 & +6.66 & +5.88 & +0.58 & +1.21 & +2.06 \\
Replicate 2 & 8 & +9.59 & +2.28 & +0.87 & +7.19 & +5.40 & +4.22 & +4.33 & +2.33 & +2.18 \\
\addlinespace[2pt]
Replicate 3 & 6 & +4.46 & +3.03 & +1.25 & +4.24 & +7.39 & +6.14 & +1.34 & +3.85 & +4.93 \\
New-family panel & 9 & +12.63 & +3.68 & +1.65 & +14.75 & +11.77 & +10.60 & +11.89 & +11.68 & +11.83 \\
\bottomrule
\end{tabular}
\end{table}

\begin{table}[htbp]
\centering
\caption{TRIX and ULTRA under the shared-screen protocol on the ten screened graphs of Replicate 3 at total budgets $B=400$, $800$ and $1{,}300$ labels, chosen for TRIX before any TRIX output (equal-budget TRIX and Flock results across all five sets are in \cref{tab:app-backbones}): \method{}'s allocation on the shared screen minus the original split and minus the best gate baseline of the same backbone, in certified answer rate (percentage points) over 200 label draws. $^\dagger$: the 95\% interval covers zero.}
\label{tab:app-r3-trix}
\footnotesize
\begin{tabular}{l r rr rr}
\toprule
 & & \multicolumn{2}{c}{TRIX} & \multicolumn{2}{c}{ULTRA} \\
\cmidrule(lr){3-4}\cmidrule(lr){5-6}
Graph & $B$ & \shortstack{\method{} $-$\\original split} & \shortstack{\method{} $-$\\best gate baseline} & \shortstack{\method{} $-$\\original split} & \shortstack{\method{} $-$\\best gate baseline} \\
\midrule
Sodir NL-100 & 400 & +2.70 & +1.30$^{\dagger}$ & +6.03 & +4.66 \\
 & 800 & $-$1.34$^{\dagger}$ & +1.47$^{\dagger}$ & +3.67 & +8.92 \\
 & 1{,}300 & +0.84$^{\dagger}$ & +4.59 & +1.94 & +7.11 \\
\addlinespace[1pt]
CDDA NL-100 & 400 & +6.52 & +7.05 & +6.39 & +7.01 \\
 & 800 & +11.80 & +16.81 & +9.28 & +17.28 \\
 & 1{,}300 & +8.07 & +13.82 & +4.91 & +17.43 \\
\bottomrule
\end{tabular}
\end{table}

\begin{sidewaystable}
\centering
\caption{Earlier large pools under the equal-budget protocol at total budgets $B=800$ and $1{,}300$ labels over 100 repetitions (both the 17 full-split pools in the top block and the six capped transductive benchmark controls in the bottom block use 100 repetitions). Top: the 17 evaluation graphs of the initial panel and the first two replicates whose test split has more than 3,000 queries, rebuilt with all queries of the split. Bottom: up to 20,000 queries drawn from each of six transductive benchmark graphs. Labels / $N$: the budget as a share of the pool. \method{} rate: \method{}'s certified answers over $N-B$. Differences in percentage points. $^\dagger$: the 95\% interval covers zero.}
\label{tab:app-big}
\footnotesize
\begin{tabular}{l r rr rr rr rr rr}
\toprule
 & & \multicolumn{2}{c}{Labels / $N$ (\%)} & \multicolumn{2}{c}{\method{} rate (\%)} & \multicolumn{2}{c}{\method{} $-$ original split} & \multicolumn{2}{c}{\method{} $-$ best gate baseline} & \multicolumn{2}{c}{Adaptation, unscreened gate} \\
\cmidrule(lr){3-4}\cmidrule(lr){5-6}\cmidrule(lr){7-8}\cmidrule(lr){9-10}\cmidrule(lr){11-12}
Pool & $N$ & 800 & 1{,}300 & 800 & 1{,}300 & 800 & 1{,}300 & 800 & 1{,}300 & 800 & 1{,}300 \\
\midrule
CDDA NL-100 & 3{,}218 & 24.9 & 40.4 & 8.3 & 11.2 & +4.27 & +1.98 & +7.40 & +9.27 & +6.85 & +7.28 \\
CORDIS NL-100 & 4{,}980 & 16.1 & 26.1 & 45.4 & 49.2 & +4.58 & +1.64 & +3.08 & +3.99 & +2.58 & +3.26 \\
CORDIS NL-50 & 3{,}423 & 23.4 & 38.0 & 32.6 & 34.3 & +4.62 & +1.20 & +12.08 & +9.67 & +9.06 & +6.77 \\
EU ETS NL-50 & 4{,}455 & 18.0 & 29.2 & 38.0 & 40.9 & +5.02 & +2.45 & +22.64 & +20.62 & +14.34 & +15.68 \\
Neotoma FB-100 & 3{,}122 & 25.6 & 41.6 & 13.0 & 21.4 & +6.50 & +5.65 & +8.25 & +15.70 & +11.91 & +22.34 \\
Congress FB-75 (Replicate 2) & 3{,}671 & 21.8 & 35.4 & 0.1 & 0.5 & $-$0.01$^{\dagger}$ & +0.14$^{\dagger}$ & $-$0.11$^{\dagger}$ & +0.26$^{\dagger}$ & $-$0.12$^{\dagger}$ & +0.33$^{\dagger}$ \\
\bottomrule
\end{tabular}
\end{sidewaystable}

\FloatBarrier
{\footnotesize
\setlength{\tabcolsep}{2.25pt}
\begin{longtable}{l r rr rr rr rr rr}
\caption{Newly generated unseen-family fully inductive splits: family-equal group summaries and per-pool results under the equal-budget protocol at total budgets of 800 and 1,300 labels (100 repetitions on 20,000-query splits, 200 on medium splits and 3,000-query prefixes). At 1,300 total labels, the Reuse candidate, which fits its gate only on the 300 screening labels, fell below the original split by 2.95 points on medium NELL-995 NL-50 and 1.57 on medium NELL-995 NL-100. Adapted softmax response fell below unmodified softmax response at both budgets on medium YAGO3-10 FB-50 and on both the full EU ETS NL-100 pool and its prefix. The original split fell below the best gate baseline at 800 labels on medium AristoV4 NL-100 and NELL-995 NL-50, the YAGO3-10 FB-50 prefix, both CORDIS NL-75 pools, and the full EU ETS NL-100 pool, and at 1,300 labels on medium Hetionet FB-75 and NELL-995 NL-50 and on the CORDIS NL-75 prefix. $^{\dagger}$: 95\% interval covers zero.}\label{tab:app-s38-pools}\\
\toprule
 & & \multicolumn{2}{c}{\method{} rate (\%)} & \multicolumn{2}{c}{\shortstack{\method{}\\$-$ orig.\ split}} & \multicolumn{2}{c}{\shortstack{\method{}\\$-$ best gate baseline}} & \multicolumn{2}{c}{\shortstack{Adapted $-$ unmod.,\\unscreened gate}} & \multicolumn{2}{c}{\shortstack{\method{}\\$-$ adapt.\ SR}} \\
\cmidrule(lr){3-4}\cmidrule(lr){5-6}\cmidrule(lr){7-8}\cmidrule(lr){9-10}\cmidrule(lr){11-12}
Group or pool & $N$ & 800 & 1{,}300 & 800 & 1{,}300 & 800 & 1{,}300 & 800 & 1{,}300 & 800 & 1{,}300 \\
\midrule
\endfirsthead
\caption[]{(continued)}\\
\toprule
 & & \multicolumn{2}{c}{\method{} rate (\%)} & \multicolumn{2}{c}{\shortstack{\method{}\\$-$ orig.\ split}} & \multicolumn{2}{c}{\shortstack{\method{}\\$-$ best gate baseline}} & \multicolumn{2}{c}{\shortstack{Adapted $-$ unmod.,\\unscreened gate}} & \multicolumn{2}{c}{\shortstack{\method{}\\$-$ adapt.\ SR}} \\
\cmidrule(lr){3-4}\cmidrule(lr){5-6}\cmidrule(lr){7-8}\cmidrule(lr){9-10}\cmidrule(lr){11-12}
Group or pool & $N$ & 800 & 1{,}300 & 800 & 1{,}300 & 800 & 1{,}300 & 800 & 1{,}300 & 800 & 1{,}300 \\
\midrule
\endhead
\bottomrule
\endfoot
\multicolumn{12}{l}{\emph{Family-equal group averages}} \\
Benchmark, medium splits (13) &  & 13.68 & 14.93 & +3.01 & +0.85 & +2.91 & +2.84 & +1.43 & +1.07 & +6.78 & +7.98 \\
Benchmark, 20,000-query splits (9) &  & 35.08 & 37.20 & +3.45 & +0.93 & +5.26 & +5.33 & +5.40 & +5.31 & +9.35 & +8.04 \\
Benchmark, 3,000-query prefixes (9) &  & 35.29 & 37.29 & +3.76 & +0.84 & +5.93 & +5.95 & +5.35 & +5.35 & +12.52 & +12.00 \\
Panel, 20,000-query splits (9) &  & 9.91 & 12.48 & +2.31 & +1.63 & +4.51 & +5.69 & +3.82 & +4.93 & $-$0.53 & +0.58 \\
Panel, 3,000-query prefixes (9) &  & 10.00 & 11.57 & +2.37 & +0.98 & +5.06 & +5.34 & +4.19 & +4.65 & +0.18$^{\dagger}$ & +1.08 \\
\addlinespace[2pt]
\multicolumn{12}{l}{\emph{Benchmark, medium splits (13)}} \\
DBpedia100k NL-50 & 3{,}000 & 8.3 & 11.8 & +3.90 & +1.98 & +7.95 & +10.96 & +4.12 & +5.01 & +3.36 & +6.73 \\
\end{longtable}
}

\begin{table}[htbp]
\centering
\caption{Reverse-equivalent support-edge exposure across all six generated evaluation sets (184 pools in all, counting 3,000-query prefixes separately from their 20,000-query parents). Registered rule (Reg.): a query is exposed if an acceptable answer is linked to the query entity by a reverse support edge whose relation pair has at least 50\% reverse overlap in the support graph (at least 10 triples). The resulting count is a lower bound on the hindsight count. The rule misses relations below the threshold, including 34\%-reversed team matchups in NELL-995 and predecessor/successor and spouse links in DBpedia100k. Marriage links in YAGO3-10 qualify, and the rule can also join distinct facts such as county seat and part-of in DBpedia100k. Hindsight broad rule (Hindsight): any reverse support edge between the query entity and an acceptable answer regardless of relation, evaluated with hindsight as an upper bound on direct reverse restatement that counts both inverse restatements of the same fact and distinct inverse facts (such as student mobility one way and staff teaching mobility the other way on Erasmus+). Under the registered rule, only PharmKG8K FB-50 (582/2,271, 25.63\%) and PharmKG8K FB-75 (310/2,560, 12.11\%) reach 1\%, and outside the new pools the only registered exposure is Sodir NL-50 on the initial panel, at 0.43\%.}
\label{tab:app-rev-exposure}
\footnotesize
\begin{tabular}{l r rr rr rr}
\toprule
 & & \multicolumn{2}{c}{Pools with any exposed queries} & \multicolumn{2}{c}{At least $1\%$} & \multicolumn{2}{c}{Max share (\%)} \\
\cmidrule(lr){3-4}\cmidrule(lr){5-6}\cmidrule(lr){7-8}
Evaluation set & Pools & Reg. & Hindsight & Reg. & Hindsight & Reg. & Hindsight \\
\midrule
Newly generated splits & 49 & 11 & 41 & 2 & 30 & 25.63 & 41.10 \\
Initial panel & 29 & 1 & 17 & 0 & 10 & 0.43 & 54.75 \\
Replicate 1 & 26 & 0 & 15 & 0 & 7 & 0.00 & 42.90 \\
Replicate 2 & 25 & 0 & 13 & 0 & 7 & 0.00 & 55.54 \\
Replicate 3 & 27 & 0 & 15 & 0 & 9 & 0.00 & 39.43 \\
New-family panel & 28 & 0 & 6 & 0 & 3 & 0.00 & 6.07 \\
\midrule
Total & 184 & 12 & 107 & 2 & 66 & 25.63 & 55.54 \\
\bottomrule
\end{tabular}
\end{table}

\begin{table}[htbp]
\centering
\caption{Descriptive sensitivity to reverse-equivalent support edges under the equal-budget protocol at total budgets $B=800$ and $1{,}300$ labels: family-equal paired differences (percentage points) when saved equal-budget decisions are rescored on the subset of never-labeled queries without a reverse-edge witness, holding adaptation, screens, fitted policies and best-gate-baseline selections fixed. Full: full never-labeled set (denominator $N-B$); Reg.: unexposed under the registered rule (20 group intervals on the newly generated splits; n/a: set below the registered 1\% trigger); Hindsight: unexposed under the hindsight broad rule (40 group intervals across all ten groups). On the Reg.\ and Hindsight subsets, each repetition divides certified unexposed answers by the number of unexposed never-labeled queries in that repetition rather than by $N-B$. All 20 registered and all 40 hindsight group-level intervals keep lower 95\% bounds above zero. Rescoring on queries unexposed under the hindsight rule changed the \method{} minus original-split difference by at most 0.05 percentage points across the initial panel and its three replicates. On the new-family panel, the change rounded to 0.01 points at each budget. Bottom: three medium splits highlighted in the text, with \method{}'s pooled error rate on answers kept after the hindsight removal. The certificate bounds the false-answer proportion among the answers originally released. The rescored subset has no separate certificate (for example, 58.1\% pooled error on PharmKG8K FB-50 at $B=800$). $^\dagger$: 95\% interval covers zero.}
\label{tab:app-rev-sens}
\footnotesize
\setlength{\tabcolsep}{4pt}
\begin{tabular}{l r rrr rrr r}
\toprule
 & & \multicolumn{3}{c}{\method{} $-$ original split} & \multicolumn{3}{c}{\method{} $-$ best gate baseline} & \shortstack{Hindsight\\err.\ (\%)} \\
\cmidrule(lr){3-5}\cmidrule(lr){6-8}
Group or pool & $B$ & Full & Reg. & Hindsight & Full & Reg. & Hindsight & \\
\midrule
\multicolumn{9}{l}{\emph{Family-equal group averages (saved decisions rescored on unexposed queries)}} \\
Benchmark, medium splits (13) & 800 & +3.01 & +2.73 & +2.75 & +2.91 & +1.92 & +1.62 &  \\
 & 1{,}300 & +0.85 & +0.82 & +0.82 & +2.84 & +1.91 & +1.53 &  \\
Benchmark, 20,000-query splits (9) & 800 & +3.45 & +3.45 & +3.41 & +5.26 & +5.25 & +5.12 &  \\
 & 1{,}300 & +0.93 & +0.93 & +0.89 & +5.33 & +5.32 & +5.12 &  \\
Benchmark, 3,000-query prefixes (9) & 800 & +3.76 & +3.76 & +3.72 & +5.93 & +5.93 & +5.80 &  \\
\bottomrule
\end{tabular}
\end{table}

\FloatBarrier
\subsection{The initial preregistered evaluation}

\Cref{tab:app-pop-rates,tab:app-pop-aurc} give the per-graph certified answer rates, gains and AURC on the 14 screened initial-panel graphs under the original split and shared-screen protocol, \cref{tab:app-counts} the share of each graph's query pool that receives a label and the certified answers in absolute numbers, \cref{tab:app-verdict} the preregistered decision per family, and \cref{tab:app-named} the eight baselines and the same gate on the unmodified backbone (equal-budget comparisons for \method{} across all four initial-panel sets at $B=400$, $800$ and $1{,}300$ are in \cref{tab:app-s34-named}). Under the original split and shared-screen protocol at $B=800$ and $1{,}300$, the original split certified more and had a lower AURC than each of the eight unmodified-backbone baselines on seven of the eight screened families (every two-sided 95\% interval excluding zero), averaging $10.84$ to $17.81$ percentage points higher than the individual baselines across the eight families at $B=800$ and $12.21$ to $22.72$ points higher at $B=1{,}300$; the exception was Macrostrat, where the source-trained correctness classifier certified 0.52\% and 1.16\% against 0.22\% and 0.09\% for the original split (\cref{tab:app-named}). Six families (Sodir, Kconfig, CDDA, CORDIS, EU ETS and Neotoma) kept this result under all three adaptation seeds and both finite-population certificates, whereas DGCP missed it with one seed at $B=800$ (\cref{tab:app-c1swap}).

\begin{table}[htbp]
\centering
\caption{Per-graph certified answer rates (\%) on the 14 screened initial-panel graphs under the shared-screen protocol at total budgets $B=400$, $800$ and $1{,}300$ labels: the original split; the source gate, the target static gate and the same gate on the unmodified backbone; the same gate on the training-graph control (trained with the same recipe and number of updates on the dataset's training graph); and the source gate and static gate on the adapted backbone.}
\label{tab:app-pop-rates}
\footnotesize
\begin{tabular}{l r r rr r r rr}
\toprule
 & & Adapted & \multicolumn{2}{c}{Unmodified} & Unmodified & Training graph & \multicolumn{2}{c}{Adapted} \\
\cmidrule(lr){4-5}\cmidrule(lr){8-9}
Graph & $B$ & Orig.\ split & Src.\ gate & Tgt.\ gate & Same gate & Same gate & Src.\ gate & Static gate \\
\midrule
Sodir NL-100 & 400 & 0.37 & 1.29 & 0.35 & 0.76 & 0.39 & 0.34 & 0.00 \\
 & 800 & 12.61 & 1.25 & 6.47 & 15.35 & 19.46 & 0.30 & 7.31 \\
 & 1{,}300 & 18.66 & 0.73 & 13.30 & 20.76 & 23.51 & 0.21 & 10.48 \\
Sodir NL-50 & 400 & 0.00 & 0.18 & 0.00 & 0.38 & 0.00 & 0.79 & 0.00 \\
 & 800 & 9.30 & 3.57 & 3.38 & 7.28 & 8.17 & 7.12 & 3.06 \\
 & 1{,}300 & 12.59 & 3.85 & 5.28 & 11.76 & 12.12 & 7.32 & 6.15 \\
\bottomrule
\end{tabular}
\end{table}

\begin{table}[htbp]
\centering
\caption{Per-graph gain of the original split over the graph's best gate baseline under the shared-screen protocol at total budgets $B=800$ and $1{,}300$ labels on the 14 screened initial-panel graphs, and AURC on the never-labeled queries (lower is better) for the original split, the two gate baselines and the same gate on the unmodified backbone.}
\label{tab:app-pop-aurc}
\footnotesize
\begin{tabular}{l r r cccc}
\toprule
 & & & \multicolumn{4}{c}{AURC} \\
\cmidrule(lr){4-7}
Graph & $B$ & Gain & Orig.\ split & Src.\ gate & Tgt.\ gate & Same gate \\
\midrule
Sodir NL-100 & 800 & +6.14 & 0.261 & 0.331 & 0.302 & 0.278 \\
 & 1{,}300 & +5.37 & 0.252 & 0.332 & 0.292 & 0.271 \\
Sodir NL-50 & 800 & +5.73 & 0.366 & 0.417 & 0.397 & 0.376 \\
 & 1{,}300 & +7.31 & 0.360 & 0.420 & 0.390 & 0.369 \\
Kconfig NL-50 & 800 & +25.91 & 0.238 & 0.495 & 0.363 & 0.336 \\
 & 1{,}300 & +24.35 & 0.233 & 0.494 & 0.357 & 0.331 \\
CDDA NL-100 & 800 & +3.08 & 0.271 & 0.380 & 0.348 & 0.330 \\
 & 1{,}300 & +7.51 & 0.257 & 0.379 & 0.333 & 0.315 \\
CORDIS NL-100 & 800 & +2.73 & 0.162 & 0.222 & 0.188 & 0.189 \\
 & 1{,}300 & +4.28 & 0.155 & 0.221 & 0.185 & 0.185 \\
CORDIS NL-75 & 800 & +2.75 & 0.195 & 0.238 & 0.199 & 0.193 \\
 & 1{,}300 & +2.08 & 0.193 & 0.239 & 0.196 & 0.191 \\
CORDIS NL-50 & 800 & +13.25 & 0.246 & 0.407 & 0.305 & 0.297 \\
 & 1{,}300 & +9.41 & 0.239 & 0.407 & 0.297 & 0.290 \\
DGCP FB-50 & 800 & +5.06 & 0.245 & 0.436 & 0.317 & 0.303 \\
 & 1{,}300 & +11.62 & 0.233 & 0.436 & 0.307 & 0.292 \\
EU ETS NL-100 & 800 & $-$2.97 & 0.404 & 0.454 & 0.431 & 0.428 \\
 & 1{,}300 & $-$3.99 & 0.383 & 0.454 & 0.418 & 0.415 \\
EU ETS NL-50 & 800 & +22.98 & 0.185 & 0.352 & 0.297 & 0.275 \\
 & 1{,}300 & +22.67 & 0.178 & 0.352 & 0.288 & 0.268 \\
Neotoma FB-100 & 800 & +5.70 & 0.186 & 0.344 & 0.240 & 0.241 \\
 & 1{,}300 & +12.88 & 0.174 & 0.344 & 0.230 & 0.231 \\
Neotoma FB-75 & 800 & +52.31 & 0.159 & 0.684 & 0.623 & 0.609 \\
 & 1{,}300 & +50.93 & 0.156 & 0.686 & 0.620 & 0.606 \\
Macrostrat NL-75 & 800 & +0.20 & 0.370 & 0.406 & 0.388 & 0.378 \\
 & 1{,}300 & +0.02 & 0.356 & 0.411 & 0.379 & 0.367 \\
Macrostrat NL-50 & 800 & +0.05 & 0.544 & 0.599 & 0.564 & 0.546 \\
 & 1{,}300 & +0.08 & 0.534 & 0.599 & 0.557 & 0.537 \\
\bottomrule
\end{tabular}
\end{table}

\begin{table}[htbp]
\centering
\caption{Labels and certified answers per screened initial-panel graph under the original split and shared-screen protocol at total budgets $B=800$ and $1{,}300$ labels ($500$ and $1{,}000$ further labels after the 300-label screen). $N$: queries in $\Pop$, the 300 screening queries included. Labeled: share of $\Pop$ that receives a label. Certified: never-labeled queries answered by the original split and by the graph's best gate baseline, which receives the same labels, averaged over 200 draws. Added per 100 labels: certified answers of the original split minus the baseline's, per 100 labels.}
\label{tab:app-counts}
\footnotesize
\begin{tabular}{l r rrrr rrrr}
\toprule
 & & \multicolumn{4}{c}{$B=800$} & \multicolumn{4}{c}{$B=1{,}300$} \\
\cmidrule(lr){3-6}\cmidrule(lr){7-10}
 & & Labeled & \multicolumn{2}{c}{Certified} & Added per & Labeled & \multicolumn{2}{c}{Certified} & Added per \\
\cmidrule(lr){4-5}\cmidrule(lr){8-9}
Graph & $N$ & (\%) & Orig.\ split & \shortstack{Best gate\\baseline} & 100 labels & (\%) & Orig.\ split & \shortstack{Best gate\\baseline} & 100 labels \\
\midrule
Sodir NL-100 & 2{,}099 & 38.1 & 164 & 84 & +10.0 & 61.9 & 149 & 106 & +3.3 \\
Sodir NL-50 & 1{,}867 & 42.8 & 99 & 38 & +7.6 & 69.6 & 71 & 30 & +3.2 \\
Kconfig NL-50 & 2{,}698 & 29.7 & 631 & 139 & +61.5 & 48.2 & 534 & 194 & +26.2 \\
CDDA NL-100 & 3{,}000 & 26.7 & 89 & 21 & +8.5 & 43.3 & 152 & 24 & +9.8 \\
CORDIS NL-100 & 3{,}000 & 26.7 & 899 & 839 & +7.5 & 43.3 & 796 & 723 & +5.6 \\
CORDIS NL-75 & 2{,}997 & 26.7 & 981 & 920 & +7.5 & 43.4 & 810 & 775 & +2.7 \\
CORDIS NL-50 & 3{,}000 & 26.7 & 596 & 304 & +36.4 & 43.3 & 552 & 392 & +12.3 \\
DGCP FB-50 & 2{,}126 & 37.6 & 161 & 94 & +8.4 & 61.1 & 196 & 100 & +7.4 \\
EU ETS NL-100 & 2{,}448 & 32.7 & 2 & 51 & $-$6.1 & 53.1 & 6 & 52 & $-$3.5 \\
EU ETS NL-50 & 3{,}000 & 26.7 & 712 & 207 & +63.2 & 43.3 & 674 & 288 & +29.6 \\
Neotoma FB-100 & 3{,}000 & 26.7 & 187 & 62 & +15.7 & 43.3 & 307 & 88 & +16.8 \\
Neotoma FB-75 & 1{,}961 & 40.8 & 623 & 15 & +75.9 & 66.3 & 364 & 28 & +25.9 \\
Macrostrat NL-75 & 1{,}976 & 40.5 & 5 & 2 & +0.3 & 65.8 & 1 & 0 & +0.0 \\
Macrostrat NL-50 & 2{,}453 & 32.6 & 1 & 0 & +0.1 & 53.0 & 1 & 0 & +0.1 \\
\bottomrule
\end{tabular}
\end{table}

\begin{sidewaystable}
\centering
\caption{Preregistered decision per family on the eight screened families of the initial panel under the original split and shared-screen protocol at total budgets $B=800$ and $1{,}300$ labels. Gain: estimated family gain over the best gate baseline. Lower: smallest one-sided lower bound at level $0.05/8$ over all assignments of the two gate baselines to the family's graphs. AURC bound: one-sided upper bound at level $0.05/8$ of the family AURC difference between the original split and the target static gate on the unmodified backbone. Cost ratio: largest deployment wall-clock ratio to the best gate baseline over graphs and budgets (median of three repeats). Rate: original split at $B=1{,}300$. Effect: at both budgets, an estimated family gain of at least five percentage points over the best gate baseline, positive one-sided lower bounds at level $0.05/8$ for every assignment of the two gate baselines to the family's graphs, a nonpositive one-sided upper bound at level $0.05/8$ on the AURC difference from the target static gate, and no rejected violation test of the original split or either gate baseline on any of the family's screened graphs at that budget. Cost criterion met: on each of the family's screened graphs at both budgets, the median deployment wall-clock ratio to its best gate baseline is at most 1.5. 20\%: a family-mean certified answer rate of at least 20\% and no rejected violation test for the original split on any of the family's screened graphs at $B=1{,}300$.}
\label{tab:app-verdict}
\footnotesize
\begin{tabular}{l c rrr rrr r r ccc}
\toprule
 & & \multicolumn{3}{c}{$B=800$} & \multicolumn{3}{c}{$B=1{,}300$} & & & & & \\
\cmidrule(lr){3-5}\cmidrule(lr){6-8}
Family & Graphs & Gain & Lower & AURC bound & Gain & Lower & AURC bound & Cost ratio & Rate & Effect & Cost criterion met & 20\% \\
\midrule
Sodir & 2 & +5.93 & +4.51 & $-$0.034 & +6.34 & +5.12 & $-$0.034 & 0.80 & 15.63 & $\checkmark$ & $\checkmark$ & $\times$ \\
Kconfig & 1 & +25.91 & +23.97 & $-$0.124 & +24.35 & +22.54 & $-$0.122 & 0.82 & 38.19 & $\checkmark$ & $\checkmark$ & $\checkmark$ \\
CDDA & 1 & +3.08 & +1.75 & $-$0.074 & +7.51 & +6.00 & $-$0.074 & 0.81 & 8.92 & $\times$ & $\checkmark$ & $\times$ \\
CORDIS & 3 & +6.25 & +5.33 & $-$0.029 & +5.26 & +4.80 & $-$0.030 & 0.84 & 42.34 & $\checkmark$ & $\checkmark$ & $\checkmark$ \\
DGCP & 1 & +5.06 & +2.75 & $-$0.070 & +11.62 & +9.85 & $-$0.071 & 0.86 & 23.75 & $\checkmark$ & $\checkmark$ & $\checkmark$ \\
EU ETS & 2 & +10.01 & +8.85 & $-$0.068 & +9.34 & +8.38 & $-$0.072 & 0.82 & 20.09 & $\checkmark$ & $\checkmark$ & $\checkmark$ \\
Neotoma & 2 & +29.00 & +27.28 & $-$0.257 & +31.90 & +30.05 & $-$0.258 & 0.83 & 36.59 & $\checkmark$ & $\checkmark$ & $\checkmark$ \\
Macrostrat & 2 & +0.12 & $-$0.11 & $-$0.017 & +0.05 & $-$0.08 & $-$0.021 & 0.84 & 0.09 & $\times$ & $\checkmark$ & $\times$ \\
\bottomrule
\end{tabular}
\end{sidewaystable}

\begin{sidewaystable}
\centering
\caption{Family certified answer rates (\%) on the eight screened families of the initial panel under the shared-screen protocol at total budgets $B=400$, $800$ and $1{,}300$ labels for the original split, the eight baselines on the unmodified backbone and the same gate on the unmodified backbone (for \method{} under the equal-budget protocol across all four initial-panel sets, see \cref{tab:app-s34-named}). SR: softmax response; Margin: score margin; Temp.: source-calibrated temperature; Src.\ gate and Tgt.\ gate: the gate baselines; Classif.: source-trained correctness classifier; Ckpt.: checkpoint disagreement; KMM: source gate weighted by kernel mean matching. $^\ast$: at $B=800$ and $1{,}300$, the original split does not both certify more and have a lower AURC than this baseline with 95\% intervals excluding zero.}
\label{tab:app-named}
\footnotesize
\begin{tabular}{l r r rrrrrrrr r}
\toprule
Family & $B$ & Orig.\ split & SR & Margin & Temp. & Src.\ gate & Tgt.\ gate & Classif. & Ckpt. & KMM & Same gate \\
\midrule
Sodir & 400 & 0.18 & 0.05 & 0.41 & 0.68 & 0.74 & 0.18 & 1.12 & 0.05 & 0.00 & 0.57 \\
 & 800 & 10.95 & 0.47 & 2.51 & 1.15 & 2.41 & 4.92 & 4.91 & 0.07 & 0.00 & 11.32 \\
 & 1{,}300 & 15.63 & 0.41 & 2.68 & 0.86 & 2.29 & 9.29 & 5.08 & 0.65 & 0.00 & 16.26 \\
\addlinespace[2pt]
Kconfig & 400 & 4.44 & 0.00 & 0.00 & 0.00 & 0.00 & 0.78 & 0.00 & 0.00 & 0.00 & 0.37 \\
 & 800 & 33.24 & 0.00 & 0.02 & 0.00 & 0.11 & 7.32 & 2.84 & 0.00 & 0.02 & 20.44 \\
 & 1{,}300 & 38.19 & 0.01 & 0.25 & 0.38 & 0.02 & 13.84 & 3.88 & 0.00 & 0.00 & 25.76 \\
\addlinespace[2pt]
CDDA & 400 & 0.55 & 0.00 & 0.00 & 0.11 & 0.00 & 0.26 & 0.00 & 0.00 & 0.00 & 0.00 \\
\bottomrule
\end{tabular}
\end{sidewaystable}

\FloatBarrier
\subsection{Ablations, certificates and seeds}

\Cref{tab:app-certs,tab:app-certs-viol} swap the certificate on the initial panel under the original split and shared-screen protocol (equal-budget certificate swaps and six-budget curves for \method{} across all four initial-panel sets are in \cref{tab:app-s34-certs,tab:app-s34-curve}), \cref{tab:app-c1swap} repeats the comparison with the eight baselines under two finite-population certificates and three adaptation seeds, \cref{tab:app-seeds} gives the shared-screen results under each adaptation seed (equal-budget multi-seed results across ULTRA, TRIX and Flock are in \cref{tab:app-backbones}), \cref{tab:app-sens} the one-factor changes of the adaptation recipe, and \cref{tab:app-attr,tab:app-place,tab:app-ablation} the per-family attribution summary, the training-graph control, and the variants of the gate and backbone.

On the 14 screened initial-panel graphs under the original split and shared-screen protocol, relative to the same gate on the unmodified backbone, adaptation raised the certified answer rate by 7.57 and 8.54 percentage points on average across the eight screened families at $B=800$ and $1{,}300$, representing about 71\% of the average gain over the best gate baseline at seed 0 and 68\% to 73\% across the three adaptation seeds (\cref{tab:app-attr,tab:app-seeds}). This share describes one ablation ordering of that shared-screen experiment, removing adaptation first and keeping the gate, and varies by family: adaptation added 28.69 and 30.73 points on Neotoma and 12.79 and 12.44 on Kconfig, whereas on Sodir the adaptation increment's 95\% interval covered zero while rule evidence contributed 5.77 and 7.31 points, and on Macrostrat (where no method in \cref{tab:main} certified more than 1.16\%) the increment's interval also covered zero.

Across the 80 generated graphs of the initial panel and the first two replicates under the equal-budget protocol without a screen (\cref{fig:adaptation}), the largest per-graph same-gate gain from adaptation at $B=800$, $+48.10$ percentage points, coincided with the largest reduction in top-1 error, $38.6$ points on Neotoma FB-75, whereas both backbones certified under 1\% on 39 graphs at $B=800$ and 36 at $B=1{,}300$. When each backbone instead used its own 300-label screen, \method{}'s increment on ULTRA was $+1.66$ to $+4.78$ points across the initial panel and its three replicates (\cref{tab:app-s34-named}) and $+6.99$ and $+7.35$ points on the new-family panel, which also reflects changed screen decisions. In the one-factor recipe sensitivity check on the 14 screened initial-panel graphs (\cref{tab:app-sens}), four of the seven changed recipes failed their screen on one or two graphs and certified nothing there; at four times the learning rate DGCP failed the screen, and its gain over the best gate baseline was $-7.07$ and $-12.13$ percentage points at $B=800$ and $1{,}300$ (whereas DGCP's row in \cref{tab:app-sens} gives the change from the stored recipe). In the gate-input ablation (\cref{tab:app-ablation}), the initial preregistered evaluation and both prospective evaluations fixed quantile normalization in advance, so dropping it after inspecting those results would give a variant that none of them tested.

\begin{table}[htbp]
\centering
\caption{Certificate swap on the eight screened families of the initial panel under the original split and shared-screen protocol at total budgets $B=800$ and $1{,}300$ labels, with the same scores and calibration labels: family certified answer rate (\%) of the original split and, in parentheses, its gain over the best gate baseline under the same certificate. The deployed certificate and the hypergeometric certificate with a union bound over a grid of coverages bound the false-answer proportion on the never-labeled set; Learn then Test with a binomial test and SGR bound the risk under the distribution of the score, a different guarantee.}
\label{tab:app-certs}
\footnotesize
\begin{tabular}{l r cccc}
\toprule
 & & \multicolumn{2}{c}{Never-labeled set} & \multicolumn{2}{c}{Score distribution} \\
\cmidrule(lr){3-4}\cmidrule(lr){5-6}
Family & $B$ & Deployed & Hypergeometric & Learn then Test & SGR \\
\midrule
Sodir & 800 & 11.0 (+5.93) & 4.8 (+2.91) & 14.9 (+5.04) & 7.8 (+4.72) \\
 & 1{,}300 & 15.6 (+6.34) & 11.2 (+6.05) & 24.4 (+8.09) & 18.6 (+6.96) \\
Kconfig & 800 & 33.2 (+25.91) & 28.9 (+26.10) & 38.2 (+25.80) & 32.7 (+27.61) \\
 & 1{,}300 & 38.2 (+24.35) & 36.0 (+27.16) & 42.1 (+22.97) & 39.9 (+25.78) \\
CDDA & 800 & 4.1 (+3.08) & 0.8 (+0.63) & 6.1 (+5.20) & 1.8 (+1.62) \\
 & 1{,}300 & 8.9 (+7.51) & 4.3 (+4.15) & 15.2 (+12.65) & 7.6 (+6.84) \\
CORDIS & 800 & 37.5 (+6.25) & 32.2 (+5.75) & 42.9 (+6.44) & 36.5 (+6.43) \\
 & 1{,}300 & 42.3 (+5.26) & 40.1 (+5.46) & 47.2 (+4.83) & 44.4 (+5.41) \\
DGCP & 800 & 12.1 (+5.06) & 6.1 (+3.68) & 20.1 (+10.61) & 9.8 (+4.87) \\
 & 1{,}300 & 23.7 (+11.62) & 19.7 (+11.55) & 33.6 (+14.51) & 28.3 (+14.27) \\
EU ETS & 800 & 16.3 (+10.01) & 13.3 (+11.21) & 20.4 (+11.23) & 15.6 (+11.64) \\
 & 1{,}300 & 20.1 (+9.34) & 18.6 (+11.81) & 24.0 (+7.67) & 21.4 (+9.77) \\
Neotoma & 800 & 31.1 (+29.00) & 26.7 (+26.19) & 32.6 (+30.64) & 29.4 (+28.83) \\
 & 1{,}300 & 36.6 (+31.90) & 31.4 (+29.80) & 36.4 (+27.40) & 38.0 (+34.06) \\
Macrostrat & 800 & 0.2 (+0.12) & 0.0 (+0.02) & 0.1 (+0.11) & 0.0 (+0.03) \\
 & 1{,}300 & 0.1 (+0.05) & 0.0 (+0.00) & 0.3 (+0.23) & 0.1 (+0.05) \\
\bottomrule
\end{tabular}
\end{table}

\begin{table}[htbp]
\centering
\caption{Draws with a realized false-answer proportion above $\alpha=0.2$ under each certificate. Top: initial-panel runs under the original split and shared-screen protocol, pooled over the 14 screened graphs and three budgets ($B=400$, $800$ and $1{,}300$; 8,400 draws per entry; percentages in parentheses). Bottom: equal-budget protocol on 107 graphs of the initial panel and its three replicates at $B=800$ and $1{,}300$, with 42,800 draws per entry (columns: \method{}; same allocation on unmodified backbone; source gate; target static gate). The two distribution-level certificates do not bound this finite-set quantity, so their counts are diagnostic only.}
\label{tab:app-certs-viol}
\footnotesize
\begin{tabular}{l rrrr}
\toprule
Certificate & Orig.\ split / \method{} & Same gate, unmodified & Source gate & Target static gate \\
\midrule
Deployed & 92 (1.10\%) & 95 (1.13\%) & 83 (0.99\%) & 87 (1.04\%) \\
Hypergeometric & 6 (0.07\%) & 5 (0.06\%) & 14 (0.17\%) & 7 (0.08\%) \\
Learn then Test & 404 (4.81\%) & 345 (4.11\%) & 210 (2.50\%) & 337 (4.01\%) \\
SGR & 71 (0.85\%) & 50 (0.60\%) & 63 (0.75\%) & 60 (0.71\%) \\
\midrule
\multicolumn{5}{l}{\emph{Equal-budget protocol on 107 graphs at $B=800$ and $1{,}300$ (42,800 draws)}} \\
Deployed & 175 (0.41\%) & 93 (0.22\%) & 116 (0.27\%) & 283 (0.66\%) \\
Hypergeometric & 31 (0.07\%) & 15 (0.04\%) & 15 (0.04\%) & 34 (0.08\%) \\
Learn then Test & 1{,}192 (2.79\%) & 710 (1.66\%) & 584 (1.36\%) & 1{,}211 (2.83\%) \\
SGR & 266 (0.62\%) & 144 (0.34\%) & 209 (0.49\%) & 251 (0.59\%) \\
\bottomrule
\end{tabular}
\end{table}

\begin{table}[htbp]
\centering
\caption{Comparison of the original split under the shared-screen protocol on the eight screened families of the initial panel against all eight baselines on the unmodified backbone at total budgets $B=800$ and $1{,}300$ labels, under two finite-population certificates and three adaptation seeds. Exceptions: families on which the original split does not both certify more and have a lower AURC than every baseline (with 95\% intervals excluding zero), with the number of baselines it does not beat.}
\label{tab:app-c1swap}
\footnotesize
\begin{tabular}{l c p{5.0cm} p{5.0cm}}
\toprule
Certificate & Seed & Exceptions at $B=800$ & Exceptions at $B=1{,}300$ \\
\midrule
Deployed & 0 & Macrostrat (3 of 8) & Macrostrat (4 of 8) \\
Deployed & 1 & DGCP (1 of 8); Macrostrat (8 of 8) & Macrostrat (3 of 8) \\
Deployed & 2 & Macrostrat (8 of 8) & Macrostrat (4 of 8) \\
Hypergeometric & 0 & Macrostrat (8 of 8) & Macrostrat (8 of 8) \\
Hypergeometric & 1 & DGCP (1 of 8); Macrostrat (8 of 8) & Macrostrat (8 of 8) \\
Hypergeometric & 2 & Macrostrat (8 of 8) & Macrostrat (8 of 8) \\
\bottomrule
\end{tabular}
\end{table}

\begin{table}[htbp]
\centering
\caption{Adaptation seeds 0 (the initial run), 1 and 2 on the 14 screened initial-panel graphs under the original split and shared-screen protocol at total budgets $B=800$ and $1{,}300$ labels, with unchanged screens and label draws (for equal-budget multi-seed runs across ULTRA, TRIX and Flock, see \cref{tab:app-backbones}): certified answer rate (\%) of the original split, gain over the best gate baseline, and adaptation increment over the same gate on the unmodified backbone. Robust: the gain is at least five points under all three seeds.}
\label{tab:app-seeds}
\footnotesize
\begin{tabular}{l r rrr rrr rrr c}
\toprule
 & & \multicolumn{3}{c}{Original split rate} & \multicolumn{3}{c}{Gain} & \multicolumn{3}{c}{Adaptation increment} & \\
\cmidrule(lr){3-5}\cmidrule(lr){6-8}\cmidrule(lr){9-11}
Family & $B$ & 0 & 1 & 2 & 0 & 1 & 2 & 0 & 1 & 2 & Robust \\
\midrule
Sodir & 800 & 10.95 & 7.33 & 10.21 & +5.93 & +2.31 & +5.19 & $-$0.37 & $-$3.99 & $-$1.11 & $\times$ \\
 & 1{,}300 & 15.63 & 12.49 & 15.85 & +6.34 & +3.21 & +6.56 & $-$0.63 & $-$3.77 & $-$0.42 & $\times$ \\
Kconfig & 800 & 33.24 & 33.51 & 35.01 & +25.91 & +26.19 & +27.68 & +12.79 & +13.07 & +14.56 & $\checkmark$ \\
 & 1{,}300 & 38.19 & 38.59 & 40.04 & +24.35 & +24.74 & +26.20 & +12.44 & +12.83 & +14.29 & $\checkmark$ \\
CDDA & 800 & 4.05 & 3.46 & 3.43 & +3.08 & +2.49 & +2.46 & +2.69 & +2.10 & +2.07 & $\times$ \\
 & 1{,}300 & 8.92 & 10.15 & 10.15 & +7.51 & +8.74 & +8.73 & +6.20 & +7.43 & +7.42 & $\checkmark$ \\
CORDIS & 800 & 37.53 & 39.38 & 38.43 & +6.25 & +8.09 & +7.14 & +4.89 & +6.73 & +5.78 & $\checkmark$ \\
 & 1{,}300 & 42.34 & 43.96 & 43.20 & +5.26 & +6.88 & +6.12 & +3.91 & +5.53 & +4.77 & $\checkmark$ \\
DGCP & 800 & 12.12 & 8.76 & 11.34 & +5.06 & +1.70 & +4.27 & +4.40 & +1.04 & +3.62 & $\times$ \\
 & 1{,}300 & 23.75 & 15.99 & 20.46 & +11.62 & +3.87 & +8.33 & +8.85 & +1.09 & +5.56 & $\times$ \\
EU ETS & 800 & 16.26 & 18.65 & 17.99 & +10.01 & +12.39 & +11.73 & +7.43 & +9.82 & +9.16 & $\checkmark$ \\
 & 1{,}300 & 20.09 & 22.22 & 22.19 & +9.34 & +11.47 & +11.44 & +6.96 & +9.09 & +9.06 & $\checkmark$ \\
Neotoma & 800 & 31.07 & 29.49 & 34.02 & +29.00 & +27.43 & +31.95 & +28.69 & +27.11 & +31.64 & $\checkmark$ \\
 & 1{,}300 & 36.59 & 33.93 & 40.78 & +31.90 & +29.24 & +36.09 & +30.73 & +28.07 & +34.92 & $\checkmark$ \\
Macrostrat & 800 & 0.22 & 0.13 & 0.08 & +0.12 & +0.03 & $-$0.01 & +0.04 & $-$0.05 & $-$0.10 & $\times$ \\
 & 1{,}300 & 0.09 & 0.18 & 0.10 & +0.05 & +0.14 & +0.05 & $-$0.11 & $-$0.02 & $-$0.11 & $\times$ \\
\bottomrule
\end{tabular}
\end{table}

\begin{table}[htbp]
\centering
\caption{One-factor changes of the adaptation recipe on the 14 screened initial-panel graphs under the shared-screen protocol with \method{}'s label allocation at total budgets $B=800$ and $1{,}300$ labels, using the recorded 300 screening labels and the label draws of the initial evaluation. Recipe: certified answer rate (\%) with the evaluation's adapted model; the other columns give each change's difference to it in percentage points, adapted once with seed 0. Each changed model is screened on its own predictions over the recorded 300 screening labels and certifies nothing where its screen fails. Family values weight graphs equally. The row ``Gain over best gate baseline'' gives the eight-family mean gain for each recipe, and the final row counts passing graphs.}
\label{tab:app-sens}
\footnotesize
\begin{tabular}{l r r rrrr rrr}
\toprule
 & & & \multicolumn{4}{c}{Learning rate} & \multicolumn{3}{c}{Number of updates} \\
\cmidrule(lr){4-7}\cmidrule(lr){8-10}
Family & $B$ & Recipe & $\times\frac14$ & $\times\frac12$ & $\times 2$ & $\times 4$ & $\times\frac13$ & $\times\frac23$ & $\times 2$ \\
\midrule
Sodir & 800 & 16.20 & $-$3.17 & $-$4.42 & +0.62 & $-$1.73 & $-$1.33 & $-$5.40 & $-$2.07 \\
 & 1{,}300 & 18.61 & $-$2.24 & $-$3.05 & +0.96 & $-$0.91 & $-$1.48 & $-$5.05 & +0.20 \\
Kconfig & 800 & 37.25 & +0.75 & +1.31 & +1.83 & +0.73 & +3.80 & $-$1.06 & +1.80 \\
 & 1{,}300 & 39.35 & +0.98 & +1.09 & +1.51 & +0.15 & +3.17 & $-$0.59 & +1.87 \\
CDDA & 800 & 8.88 & $-$1.07 & $-$3.05 & $-$2.72 & $-$0.67 & $-$5.94 & $-$4.89 & $-$2.69 \\
 & 1{,}300 & 12.61 & $-$1.66 & $-$1.65 & $-$3.10 & +1.11 & $-$7.29 & $-$5.00 & $-$0.94 \\
\bottomrule
\end{tabular}
\end{table}

\begin{table}[htbp]
\centering
\caption{Per-family stage-wise attribution on the eight screened families of the initial panel under the original split and shared-screen protocol at total budgets $B=800$ and $1{,}300$ labels: adaptation increment, better graph to adapt on, contribution of rule evidence, and robustness over three adaptation seeds.}
\label{tab:app-attr}
\footnotesize
\begin{tabular}{l rr cc rr cc}
\toprule
 & \multicolumn{2}{c}{Adaptation} & \multicolumn{2}{c}{Better training} & \multicolumn{2}{c}{Rule} & \multicolumn{2}{c}{Robust over} \\
 & \multicolumn{2}{c}{increment} & \multicolumn{2}{c}{graph} & \multicolumn{2}{c}{evidence} & \multicolumn{2}{c}{3 seeds} \\
\cmidrule(lr){2-3}\cmidrule(lr){4-5}\cmidrule(lr){6-7}\cmidrule(lr){8-9}
Family & 800 & 1{,}300 & 800 & 1{,}300 & 800 & 1{,}300 & 800 & 1{,}300 \\
\midrule
Sodir & $-$0.37$^{\dagger}$ & $-$0.63$^{\dagger}$ & training & training & +5.77 & +7.31 & $\times$ & $\times$ \\
Kconfig & +12.79 & +12.44 & neither & neither & +9.58 & +6.13 & $\checkmark$ & $\checkmark$ \\
CDDA & +2.69 & +6.20 & neither & support & $-$0.11$^{\dagger}$ & $-$0.95 & $\times$ & $\checkmark$ \\
CORDIS & +4.89 & +3.91 & support & support & +0.97 & +0.91 & $\checkmark$ & $\checkmark$ \\
DGCP & +4.40 & +8.85 & neither & neither & $-$1.10$^{\dagger}$ & +0.25$^{\dagger}$ & $\times$ & $\times$ \\
EU ETS & +7.43 & +6.96 & support & support & +1.48 & +0.49 & $\checkmark$ & $\checkmark$ \\
Neotoma & +28.69 & +30.73 & support & neither & $-$0.22$^{\dagger}$ & +0.17$^{\dagger}$ & $\checkmark$ & $\checkmark$ \\
Macrostrat & +0.04$^{\dagger}$ & $-$0.11$^{\dagger}$ & neither & neither & +0.12$^{\dagger}$ & +0.08 & $\times$ & $\times$ \\
\midrule
Mean & +7.57 & +8.54 & & & & & & \\
\bottomrule
\end{tabular}

\vspace{4pt}
\begin{minipage}{\textwidth}
\footnotesize
Adaptation increment: original split minus the same gate on the unmodified backbone (percentage points). Better training graph: support or training when, with the same gate and equal numbers of updates, the 95\% interval of the difference between adapting on the support graph and on the dataset's training graph excludes zero in the same direction under all three seeds; neither otherwise. Rule evidence: original split minus the same gate without the five rule-evidence columns, both on the adapted backbone. Robust over 3 seeds: the gain over the best gate baseline is at least five points under each of three adaptation seeds. $^\dagger$: the 95\% interval covers zero.
\end{minipage}
\end{table}

\begin{table}[htbp]
\centering
\caption{Original split minus the same gate on the training-graph control under the shared-screen protocol on the eight screened families of the initial panel at total budgets $B=400$, $800$ and $1{,}300$ labels, trained with the same seed and the same number of updates. Reading: support graph or training graph when the 95\% interval excludes zero in the same direction under all three seeds; neither otherwise.}
\label{tab:app-place}
\footnotesize
\begin{tabular}{l r rrr l}
\toprule
Family & $B$ & Seed 0 & Seed 1 & Seed 2 & Reading \\
\midrule
Sodir & 400 & $-$0.01$^{\dagger}$ & $-$0.18$^{\dagger}$ & $-$0.06$^{\dagger}$ & neither \\
 & 800 & $-$2.87 & $-$6.34 & $-$2.32 & training graph \\
 & 1{,}300 & $-$2.19 & $-$6.63 & $-$1.75 & training graph \\
Kconfig & 400 & +0.16$^{\dagger}$ & $-$1.85$^{\dagger}$ & +1.41$^{\dagger}$ & neither \\
 & 800 & $-$0.14$^{\dagger}$ & $-$3.92 & +1.92 & neither \\
 & 1{,}300 & +0.22$^{\dagger}$ & $-$3.22 & +1.96 & neither \\
CDDA & 400 & +0.28$^{\dagger}$ & +0.29$^{\dagger}$ & +0.30$^{\dagger}$ & neither \\
 & 800 & +1.38 & +0.15$^{\dagger}$ & +1.24 & neither \\
 & 1{,}300 & +3.01 & +2.64 & +6.05 & support graph \\
CORDIS & 400 & $-$1.76 & +0.63$^{\dagger}$ & +2.43 & neither \\
 & 800 & +1.21 & +2.72 & +2.65 & support graph \\
 & 1{,}300 & +0.65 & +2.65 & +2.98 & support graph \\
DGCP & 400 & $-$0.15$^{\dagger}$ & $-$0.21$^{\dagger}$ & $-$0.19$^{\dagger}$ & neither \\
 & 800 & +0.87$^{\dagger}$ & $-$2.02 & +0.33$^{\dagger}$ & neither \\
 & 1{,}300 & +5.03 & $-$1.94 & +2.24 & neither \\
EU ETS & 400 & +1.80 & +3.14 & +2.86 & support graph \\
 & 800 & +14.38 & +16.81 & +16.89 & support graph \\
 & 1{,}300 & +15.73 & +18.49 & +19.76 & support graph \\
Neotoma & 400 & +11.78 & +6.21 & +4.69 & support graph \\
 & 800 & +20.09 & +3.30 & +7.61 & support graph \\
 & 1{,}300 & +15.01 & $-$2.71 & +9.92 & neither \\
Macrostrat & 400 & $-$0.10$^{\dagger}$ & +0.00$^{\dagger}$ & +0.00$^{\dagger}$ & neither \\
 & 800 & +0.11$^{\dagger}$ & +0.03$^{\dagger}$ & $-$0.05$^{\dagger}$ & neither \\
 & 1{,}300 & $-$0.12$^{\dagger}$ & +0.07$^{\dagger}$ & $-$0.04$^{\dagger}$ & neither \\
\bottomrule
\end{tabular}
\end{table}

\begin{sidewaystable}
\centering
\caption{Original split minus variants of its gate or backbone under the shared-screen protocol on the eight screened families of the initial panel at total budgets $B=400$, $800$ and $1{,}300$ labels. Unmodified backbone: the same gate without adaptation. Training-graph control: the same gate on the backbone trained with the same recipe and number of updates on the dataset's training graph. The remaining columns change the gate on the adapted backbone: without the five rule-evidence columns, with only them, without quantile normalization, and the same 37 inputs with a logistic regression trained on the three pretraining graphs and all $B-300$ further labels given to the certificate. The initial preregistered evaluation and both prospective evaluations fixed quantile normalization in advance.}
\label{tab:app-ablation}
\footnotesize
\begin{tabular}{l r rrrrrr}
\toprule
Family & $B$ & \makecell{Unmodified\\backbone} & \makecell{Training-graph\\control} & \makecell{No\\rule evidence} & \makecell{Rule\\evidence only} & \makecell{No\\quantile normalization} & \makecell{Source-pretrained\\gate} \\
\midrule
Sodir & 400 & $-$0.39$^{\dagger}$ & $-$0.01$^{\dagger}$ & +0.18$^{\dagger}$ & +0.01$^{\dagger}$ & $-$0.18$^{\dagger}$ & $-$1.04 \\
 & 800 & $-$0.37$^{\dagger}$ & $-$2.87 & +5.77 & +4.67 & +0.04$^{\dagger}$ & +5.62 \\
 & 1{,}300 & $-$0.63$^{\dagger}$ & $-$2.19 & +7.31 & +6.15 & $-$0.40$^{\dagger}$ & +9.91 \\
\addlinespace[2pt]
Kconfig & 400 & +4.06 & +0.16$^{\dagger}$ & +2.52 & $-$2.94 & +1.44$^{\dagger}$ & $-$15.33 \\
 & 800 & +12.79 & $-$0.14$^{\dagger}$ & +9.58 & +0.38$^{\dagger}$ & $-$1.36 & $-$0.62$^{\dagger}$ \\
 & 1{,}300 & +12.44 & +0.22$^{\dagger}$ & +6.13 & +3.02 & $-$0.20$^{\dagger}$ & +3.28 \\
\addlinespace[2pt]
CDDA & 400 & +0.55$^{\dagger}$ & +0.28$^{\dagger}$ & +0.18$^{\dagger}$ & +0.38$^{\dagger}$ & +0.19$^{\dagger}$ & $-$0.48$^{\dagger}$ \\
\bottomrule
\end{tabular}
\end{sidewaystable}

\FloatBarrier
\subsection{Adapted confidence, fine-tuning and one-hop rules}

\begin{figure}[htbp]
\centering
\includegraphics[width=\textwidth]{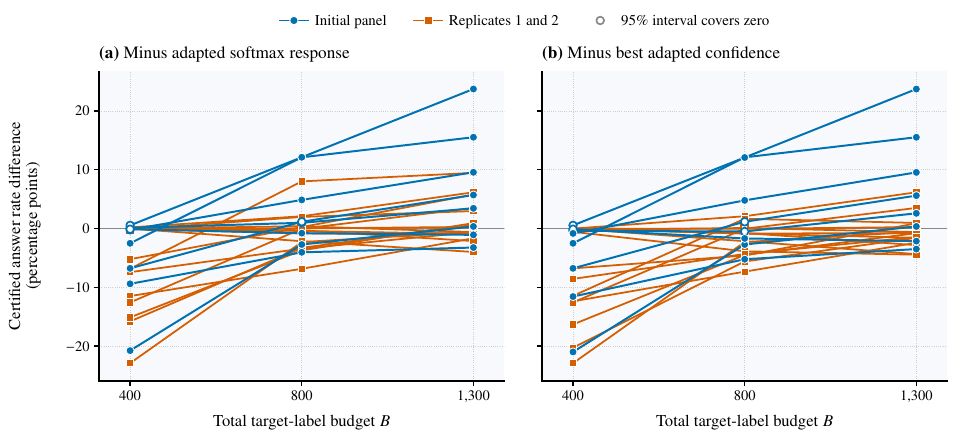}
\caption{Original split under the shared-screen protocol minus the adapted backbone's own confidence across the 24 screened set $\times$ family cells of the initial panel (blue circles) and the first two regenerated replicates (orange squares) at total budgets $B=400$, $800$ and $1{,}300$ labels ($100$, $500$ and $1{,}000$ further labels after the 300-label screen) over 200 label draws (equal-budget comparisons for \method{} across all 48 cells are in \cref{tab:app-s34-alt}): (a) adapted softmax response and (b) best of softmax response, score margin and source-calibrated temperature, chosen per cell with hindsight. The original split fits its gate on half of the $B-300$ further labels, whereas the adapted confidence scores give all $B-300$ further labels to the certificate. Each line traces one cell's mean difference; filled markers have 95\% intervals excluding zero. Solid gray lines mark zero.}
\label{fig:app-adapted}
\end{figure}

\Cref{tab:app-alt} summarizes cell counts and cell mean-difference ranges against the best gate baseline, adapted confidence scores, fine-tuning and one-hop rules under both the original split in the shared-screen protocol and \method{} in the equal-budget protocol. Under the shared-screen protocol on screened graphs, \cref{tab:app-adapted} and \cref{fig:app-adapted} compare the original split with the adapted backbone's own confidence (where the largest initial-panel advantages over the best adapted confidence at $B=800$ were $12.11$, $12.08$ and $4.79$ points on Kconfig, DGCP and Sodir, and with equal calibration samples on four selected initial-panel graphs in \cref{tab:app-trix-own} the gate certified more than adapted softmax response in 7 of 8 cells on ULTRA and 8 of 8 on TRIX), \cref{tab:app-ft} compares with the fine-tuning pipelines, and \cref{tab:app-rule,tab:app-rule-rank} compare with the one-hop rule scorers in certified answer rate and in ranking quality (where the rule predictors ranked answers below unmodified ULTRA by 0.016 to 0.059 in mean filtered MRR across the four sets).

Across all 107 graphs of the initial panel and its three replicates (48 set-by-family cells per budget), \cref{tab:app-s34-named,tab:app-s34-alt} report \method{} under the equal-budget protocol at $B=400$, $800$ and $1{,}300$ against the eight unmodified-backbone baselines, the adapted backbone's softmax response and margin, and one-hop rules. Against the unmodified-backbone baselines (\cref{tab:app-s34-named}), at $B\ge800$ lower cells concentrated in families whose redrawn screen passed in fewer than half of repetitions (all 5 and 7 lower cells against the best gate baseline at $B=800$ and $1{,}300$, mean pass rates $23.5\%$ and $15.9\%$, and 30 of 34 and 40 of 41 across the eight baselines), although losses also occurred when the screen passed: on Replicate 3 at $B=1{,}300$, Neotoma trailed the best gate baseline by $0.67$ points, $0.61$ of which came from draws where the screen passed, and on Replicate 3 at $B=800$, Sodir passed the screen in every draw and trailed the source-trained correctness classifier by $2.00$ points. At $B=400$, 5 of the 12 lower cells against the best gate baseline had screen pass rates strictly above half (with Replicate 2's Kconfig at $50\%$), and set-average intervals lay below zero against the best gate baseline on Replicate 2 ($-0.44$, $[-0.63, -0.26]$; $9/12/27$ cells), against the unscreened same gate on the unmodified backbone on Replicate 2 ($-0.79$) and Replicate 3 ($-1.22$; $7/15/26$), and against the source-trained correctness classifier on Replicate 3 ($-0.62$; $15/12/21$).

On the 40 previously screened graphs of the initial panel and the first two replicates with temperature-scaled scores of the adapted model (24 cells; \cref{tab:app-s34-alt}), comparing \method{} under the equal-budget protocol against the best of adapted softmax response, score margin and temperature gave $2/20/2$, $7/12/5$ and $10/10/4$ cells at $B=400$, $800$ and $1{,}300$, where 18 of 20, 10 of 12 and 8 of 10 lower cells had screen pass rates strictly above half (with Replicate 2's Macrostrat at $50\%$ at all three budgets). For fine-tuning across the 21 graphs of CORDIS, EU ETS and Neotoma (10 settings per family across two batch sizes, three seeds on the initial panel and seed 0 on Replicates 1 and 2; \cref{tab:app-ft,tab:app-s34-ft,tab:app-s34-ft-seeds}), under the shared-screen protocol with the original split (\cref{tab:app-ft}) the original split was higher in all 20 EU ETS cells ($+8.73$ to $+23.74$ points), higher in 5 CORDIS cells and lower in 1 at $B=800$, and higher in 5 and lower in 3 at $B=1{,}300$ ($-1.93$ to $+3.89$), and on Neotoma higher in 5 of 6 initial-panel cells and lower in all 4 replicate cells at $B=800$ ($-3.12$ to $-5.24$) and higher in 6 and lower in 2 at $B=1{,}300$; when certified by own confidence alone, adapted softmax response beat the best own-confidence fine-tuning pipeline in all 10 EU ETS settings, 8 of 10 CORDIS settings and 9 of 10 Neotoma settings at each budget. Under the equal-budget protocol at $B=800$ and $1{,}300$ (\cref{tab:app-s34-ft}), \method{} gave $20/0/0$ cells on EU ETS ($+8.99$ to $+24.24$ points), $12/7/1$ on CORDIS ($-2.18$ to $+3.89$, with 4 of 7 lower cells in Replicate 2), and $12/5/3$ on Neotoma ($-1.53$ to $+28.51$, with 4 of 5 lower cells in Replicate 2) against in-budget fine-tuning, and $20/0/0$, $10/7/3$ and $13/5/2$ against extra-validation fine-tuning; \cref{tab:app-s34-ft-seeds} gives the three-family initial-panel averages with 95\% intervals for seeds 1 and 2, complementing seed 0 in \cref{tab:alt,tab:app-s34-ft}. \Cref{tab:app-s34-certs,tab:app-s34-curve} report equal-budget results under alternative certificates and across six budgets; in \cref{tab:app-s34-certs}, in every family cell favoring the best gate baseline, the screen pass rate was at most 42.5\%.

\begin{table}[htbp]
\centering
\caption{Higher/lower/inconclusive (H/L/I) cell counts and smallest-to-largest cell mean differences (percentage points) against the best gate baseline, adapted confidence scores, fine-tuning and one-hop rules, under the original split in the shared-screen protocol on screened graphs (top two blocks) and under \method{} in the equal-budget protocol (bottom two blocks) at total budgets $B=400$, $800$ and $1{,}300$ labels. The full-panel equal-budget comparisons cover 107 graphs. The adapted-temperature comparison uses 40 previously screened graphs, and fine-tuning uses 21 previously screened graphs from CORDIS, EU ETS and Neotoma.}
\label{tab:app-alt}
\footnotesize
\input{figures/tab_app_alt}

\vspace{4pt}
\begin{minipage}{\textwidth}
\footnotesize
H/L/I: number of cells in which the paired two-sided 95\% interval lies wholly above zero, wholly below zero, or covers zero; second line: smallest and largest cell mean difference (percentage points). Upper two blocks (original split under the shared-screen protocol on screened graphs): 24 set $\times$ family cells of the initial panel and the first two replicates, three per-set averages for the prespecified rule scorer, and ten settings per family for fine-tuning (two batch sizes across the initial panel's three seeds and the first two replicates). Lower two blocks (\method{} under the equal-budget protocol at $B=400$, $800$ and $1{,}300$, where unscreened alternatives spend all $B$ labels without a screen): 48 set $\times$ family cells across the initial panel and all three replicates (24 cells across the 40 previously screened graphs of the initial panel and the first two replicates when adapted temperature is included), and ten settings per family at $B=800$ and $1{,}300$ for fine-tuning.
\end{minipage}
\end{table}

\begin{table}[htbp]
\centering
\caption{Original split under the shared-screen protocol on the screened graphs of the initial panel and the first two replicates at total budgets $B=400$, $800$ and $1{,}300$ labels minus the adapted backbone's own confidence with all $B-300$ further labels given to the certificate: best of softmax response, score margin and source-calibrated temperature (chosen per cell with hindsight), and adapted softmax response alone. $^\dagger$: the 95\% interval covers zero.}
\label{tab:app-adapted}
\footnotesize
\input{figures/tab_app_adapted}
\end{table}

\begin{table}[htbp]
\centering
\caption{Original split under the shared-screen protocol on screened graphs and adapted softmax response (Adapted SR, all $B-300$ further labels to the certificate) minus the best fine-tuning pipeline in each setting, chosen with hindsight, at total budgets $B=800$ and $1{,}300$ labels across the 21 screened graphs of CORDIS, EU ETS and Neotoma in the initial panel and the first two replicates (equal-budget comparisons for \method{} are in \cref{tab:app-s34-ft,tab:app-s34-ft-seeds}). In budget: pipelines that select checkpoints with target or screening labels or take the last epoch. Extra validation: pipelines that select checkpoints on the published validation split. Both include the same gate on the fine-tuned backbone. Own confidence: pipelines under any of the four checkpoint selections that certify with the fine-tuned model's softmax response or score margin, without the gate.}
\label{tab:app-ft}
\footnotesize
\input{figures/tab_app_ft}
\end{table}

\begin{table}[htbp]
\centering
\caption{Original split under the shared-screen protocol on screened graphs and adapted softmax response (Adapted SR) minus the best of the four one-hop rule scorers (two confidence variants, top-1 confidence or margin, all $B-300$ further labels to the certificate), chosen per cell with hindsight, at total budgets $B=400$, $800$ and $1{,}300$ labels across the initial panel and the first two replicates (equal-budget results for \method{} across all four sets are in \cref{tab:app-s34-alt}). $^\dagger$: the 95\% interval covers zero.}
\label{tab:app-rule}
\footnotesize
\begin{tabular}{ll rrr rrr}
\toprule
 & & \multicolumn{3}{c}{Original split minus best rule scorer} & \multicolumn{3}{c}{Adapted SR minus best rule scorer} \\
\cmidrule(lr){3-5}\cmidrule(lr){6-8}
Set & Family & 400 & 800 & 1{,}300 & 400 & 800 & 1{,}300 \\
\midrule
Initial panel & Sodir & $-$1.29 & +2.61 & +6.56 & $-$1.08 & $-$2.26 & $-$3.01 \\
 & Kconfig & +4.44 & +32.46 & +35.72 & +6.94 & +20.35 & +20.19 \\
 & CDDA & +0.44$^{\dagger}$ & +3.98 & +8.90 & +0.33$^{\dagger}$ & +3.00 & +5.46 \\
 & CORDIS & +7.36 & +34.56 & +38.17 & +28.10 & +37.27 & +37.81 \\
 & DGCP & $-$0.88$^{\dagger}$ & +6.40 & +17.85 & $-$1.43 & $-$5.73 & $-$5.88 \\
 & EU ETS & $-$9.78 & $-$2.49 & +0.48 & $-$0.38$^{\dagger}$ & +1.55 & +3.71 \\
\bottomrule
\end{tabular}
\end{table}

\begin{table}[htbp]
\centering
\caption{Filtered MRR and Hits@10 of the backbone and one-hop rule predictors, averaged over the 50 screened graphs of the initial panel and its three replicates: unmodified and adapted ULTRA, the rule predictor with the published confidences, and with five pseudo-negatives.}
\label{tab:app-rule-rank}
\footnotesize
\input{figures/tab_app_rule_rank}
\end{table}

\begin{table}[htbp]
\centering
\caption{\method{} under the equal-budget protocol at total budgets $B=400$, $800$ and $1{,}300$ labels across all 107 graphs of the initial panel and its three replicates (48 set $\times$ family cells per budget): H/L/I cell counts and family-equal set averages (percentage points) against the eight baselines on the unmodified backbone, the same gate on the unmodified backbone without and with screening, and the per-graph best gate baseline. Unscreened baselines spend all $B$ labels. $^\dagger$: 95\% interval covers zero. H/L/I counts cells whose paired interval lies wholly above zero, lies wholly below zero, or includes zero, respectively.}
\label{tab:app-s34-named}
\footnotesize
\input{figures/tab_app_s34_named}
\end{table}

\begin{table}[htbp]
\centering
\caption{\method{} under the equal-budget protocol at total budgets $B=400$, $800$ and $1{,}300$ labels against the adapted backbone's own confidence (unscreened, all $B$ labels given to the certificate; 48 cells across four sets for softmax response and margin, 24 cells across the 40 previously screened graphs of the initial panel and the first two replicates with the adapted model's temperature-scaled scores) and against the one-hop rule scorers (48 cells). $^\dagger$: 95\% interval covers zero. H/L/I counts cells whose paired interval lies wholly above zero, lies wholly below zero, or includes zero, respectively.}
\label{tab:app-s34-alt}
\footnotesize
\input{figures/tab_app_s34_alt}
\end{table}

\begin{table}[htbp]
\centering
\caption{\method{} under the equal-budget protocol at total budgets $B=800$ and $1{,}300$ labels minus the best fine-tuning pipeline (chosen with hindsight) in each of ten settings per family across the 21 previously screened graphs of CORDIS, EU ETS and Neotoma in the initial panel and the first two replicates: best of eleven in-budget pipelines and best of three extra-validation pipelines, both including the same gate on the fine-tuned backbone. The final block reports the seed-0 equal-weight mean across the three families with paired two-sided 95\% $t$ intervals over 200 repetitions. The published validation ranking filters all validation and test positives, and validation queries can overlap test queries. In the extra-validation columns, ``never-labeled'' therefore holds only relative to the $B$ drawn target queries (\cref{app:finetune}). $^\dagger$: 95\% interval covers zero.}
\label{tab:app-s34-ft}
\footnotesize
\input{figures/tab_app_s34_ft}
\end{table}

\begin{table}[htbp]
\centering
\caption{\method{} under the equal-budget protocol at total budgets $B=800$ and $1{,}300$ labels minus fine-tuning on the seven previously screened initial-panel graphs across CORDIS, EU ETS and Neotoma for seeds 1 and 2 (batch sizes 64 and 16): three-family equal-weight mean paired differences in certified answer rate (percentage points) with two-sided 95\% intervals, complementing seed 0 in \cref{tab:alt} (in budget) and in the final block of \cref{tab:app-s34-ft}. $^\dagger$: two-sided 95\% interval includes zero.}
\label{tab:app-s34-ft-seeds}
\footnotesize
\input{figures/tab_app_s34_ft_seeds}
\end{table}

\begin{table}[htbp]
\centering
\caption{Certificate swap for \method{} under the equal-budget protocol across all 107 graphs of the initial panel and its three replicates at total budgets $B=800$ and $1{,}300$ labels: H/L/I cell counts, family-equal set averages (percentage points), and largest realized never-labeled violation count out of 200 repetitions at each budget (for Learn then Test at $B=1{,}300$, $32/200$ occurs in two source-gate cells; under SGR at $B=1{,}300$, four family cells remain significantly below the deployed certificate despite higher set averages). Learn then Test and SGR bound risk under the score distribution rather than false-answer proportion on the realized finite set, so their realized-set violation counts are diagnostic only. In every family cell favoring the best gate baseline, the screen pass rate was at most 42.5\%. $^\dagger$: 95\% interval covers zero. H/L/I counts cells whose paired interval lies wholly above zero, lies wholly below zero, or includes zero, respectively.}
\label{tab:app-s34-certs}
\footnotesize
\input{figures/tab_app_s34_certs}
\end{table}

\FloatBarrier

\begin{table}[htbp]
\centering
\caption{Equal-budget curve across all 107 graphs of the initial panel and its three replicates for total budgets $B=400$ to $1{,}300$ labels: H/L/I cell counts and family-equal set averages (percentage points) of \method{} minus the best gate baseline and minus the unscreened same gate on the unmodified backbone. $^\dagger$: 95\% interval covers zero. H/L/I counts cells whose paired interval lies wholly above zero, lies wholly below zero, or includes zero, respectively.}
\label{tab:app-s34-curve}
\footnotesize
\input{figures/tab_app_s34_curve}
\end{table}

\subsection{Screening and label allocation}
\label{app:allocation}

\begin{figure}[htbp]
\centering
\includegraphics[width=0.75\textwidth]{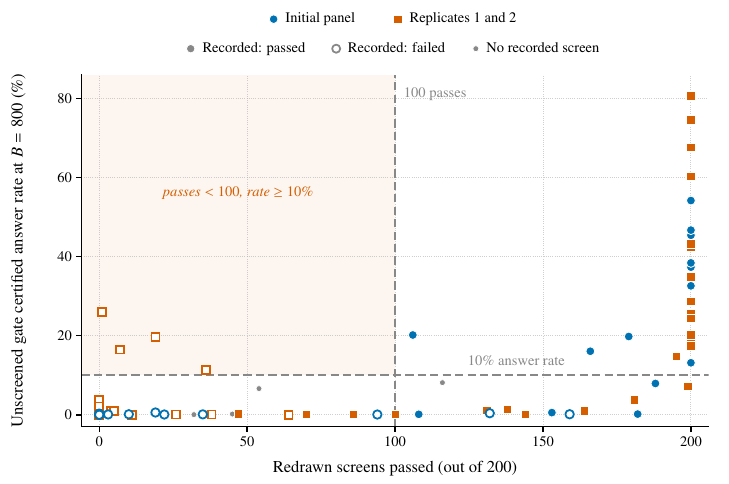}
\caption{Redrawn screens against the unscreened gate under the equal-budget protocol on the 80 generated graphs of the initial panel (blue circles) and first two replicates (orange squares) over 200 repetitions at $B=800$: redrawn screens passed (first 300 labels of each repetition's permutation) versus certified answer rate (\%) when the gate fits on the first half of the 800 labels and certifies with the second. Filled and open markers denote passed and failed recorded screens; small gray markers have no recorded screen. Dashed lines mark the thresholds of \cref{tab:app-screen-gate}, and the shaded quadrant marks the region of the graphs listed there.}
\label{fig:app-screen}
\end{figure}

\Cref{tab:app-policies,tab:app-policy-ops,tab:app-policy-fam,tab:app-screen-gate} compare the original split with other policies under the equal-budget protocol on all 80 generated graphs of the initial panel and the first two replicates, with Replicate 3 and the new-family panel added in \cref{tab:app-policies}, and \cref{tab:app-reuse,tab:app-reuse-fam} reuse the screening labels under the shared-screen protocol on the 40 graphs whose recorded screen passed. Both were designed after the initial preregistered evaluation. \Cref{fig:app-screen} places every generated graph of the initial panel and the first two replicates by how often its redrawn screen passes and how much the unscreened gate certifies.

Across the 69 eligible graphs of the initial panel and the first two replicates that had a recorded screen, 18 of the 40 graphs with a passing recorded screen passed some but not all of the 200 redrawn screens, and 18 of the 29 whose recorded screen failed passed at least one; on four replicate graphs, the redrawn screen passed at most 36 of 200 times while the unscreened gate certified 11.25\% to 26.03\% at $B=800$ (\cref{tab:app-screen-gate,fig:app-screen}). Per label acquired, the comparison between screened and unscreened policies depends on the weighting (\cref{tab:app-policy-ops}): on the initial panel at $B=800$, the mean of the graph-level ratios within each family, averaged equally over the 12 families, favors the unscreened gate over the original split (23.94 versus 19.44 certified answers per 100 labels), whereas dividing the family-average certified answers by the family-average acquired labels favors the screened original split (27.99 versus 23.94). Under the shared-screen protocol on the screened graphs of all five sets (\cref{tab:app-r3-cond}), \method{}'s certified answer rate exceeded that of the best gate baseline by 4.22 to 15.37 percentage points across sets and budgets. Both used the same 300 labels for screening. \method{} also used them to fit its gate. Isolating the change in normalization scope from $\Ev$ to $\Pop$ (\cref{tab:app-reuse}, ``Original split ($\Pop$) minus original split'') moved the original split by at most 0.11 percentage points in the nine set averages of the initial panel and first two replicates and by at most 0.47 points in any single family.

\begin{table}[htbp]
\centering
\caption{Policies under the equal-budget protocol at total budgets $B=800$ and $1{,}300$ labels (screening labels included) across all five sets: paired differences in certified answer rate ($|\Rset|/(N-B)$, percentage points), averaged over the 12 families of each set with graphs weighted equally within a family, over 200 repetitions with the screen redrawn in each. Best gate baseline: the source gate or the target static gate, each spending all $B$ labels, chosen for each graph and budget with hindsight (the target static gate on ties). Original split: the earlier label split (screening labels used only for screening, further labels split evenly). Unscreened gate: \method{}'s gate without the screen, fit on half of the $B$ labels and certified with the other half. Reuse: the gate fit on the 300 screening labels and all $B-300$ further labels given to the certificate. Adapted SR: adapted softmax response with all $B$ labels given to the certificate; Screened: the same behind \method{}'s screen, a contrast not reported for Replicate 3 or the new-family panel. $^\dagger$: the 95\% interval covers zero.}
\label{tab:app-policies}
\footnotesize
\setlength{\tabcolsep}{4pt}
\input{figures/tab_app_policies}
\end{table}

\begin{table}[htbp]
\centering
\caption{Original split minus the best gate baseline under the equal-budget protocol in certified answer rate (percentage points) per family across the initial panel and the first two replicates at total budgets $B=800$ and $1{,}300$ labels, with the definitions of \cref{tab:app-policies}. $^\dagger$: the 95\% interval covers zero.}
\label{tab:app-policy-fam}
\footnotesize
\input{figures/tab_app_policy_fam}
\end{table}

\begin{table}[htbp]
\centering
\caption{Generated graphs of the initial panel and the first two replicates whose redrawn screen passes in fewer than half of the 200 repetitions while the unscreened gate certifies at least 10\% of never-labeled queries under the equal-budget protocol at $B=800$. Recorded screen: the initial 300-label screen run when the graph was first evaluated.}
\label{tab:app-screen-gate}
\footnotesize
\input{figures/tab_app_screen_gate}
\end{table}

\begin{table}[htbp]
\centering
\caption{Labels and answers under the equal-budget protocol at total budgets $B=800$ and $1{,}300$ labels across the initial panel and the first two replicates, averaged over the 12 families of each set. Labels: labels acquired; a screened policy stops after 300 labels when its screen fails. Certified answers: never-labeled queries answered. No answer: fraction of repetitions with no certified answer. Answers per 100 labels: the mean of the graph-level ratios within each family, averaged equally over the 12 families (family-weighted mean of graph ratios), and 100 times the family-average certified answers divided by the family-average labels in this table (ratio of means); the two differ for screened policies, whose label counts vary across graphs.}
\label{tab:app-policy-ops}
\footnotesize
\input{figures/tab_app_policy_ops}
\end{table}

\begin{table}[htbp]
\centering
\caption{Reusing the screening labels under the shared-screen protocol on the 40 graphs of the initial panel and first two replicates whose recorded screen passed (eight families per set) at total budgets $B=400$, $800$ and $1{,}300$ labels, using the recorded 300 screening labels and the label draws of the initial evaluation: paired differences in certified answer rate on never-labeled queries (percentage points), family averages. Original split: gate inputs normalized over $\Ev$ and gate fit on the first half of the $B-300$ further labels. Reuse: gate fit on the 300 screening labels and all $B-300$ further labels given to the certificate. Pooled: gate fit on the 300 screening labels plus the first half of the $B-300$ further labels, certificate on the second half. Orig.\ split ($\Pop$): the original label split with gate inputs normalized over $\Pop$, as reuse and pooling require, isolating the normalization scope. Adapted SR: adapted softmax response with all $B-300$ further labels given to the certificate. AURC lower / higher: family cells in which the AURC of reuse is below or above that of the original split with the 95\% interval excluding zero. $^\dagger$: the 95\% interval covers zero.}
\label{tab:app-reuse}
\footnotesize
\setlength{\tabcolsep}{4pt}
\input{figures/tab_app_reuse}
\end{table}

\begin{table}[htbp]
\centering
\caption{Reuse minus the original split and pooled minus the original split ($\Pop$-normalized) per family under the shared-screen protocol at total budgets $B=400$, $800$ and $1{,}300$ labels (percentage points), with the definitions of \cref{tab:app-reuse}. $^\dagger$: the 95\% interval covers zero.}
\label{tab:app-reuse-fam}
\footnotesize
\input{figures/tab_app_reuse_fam}
\end{table}

\FloatBarrier
\subsection{Scope}

\begin{figure}[htbp]
\centering
\includegraphics[width=\textwidth]{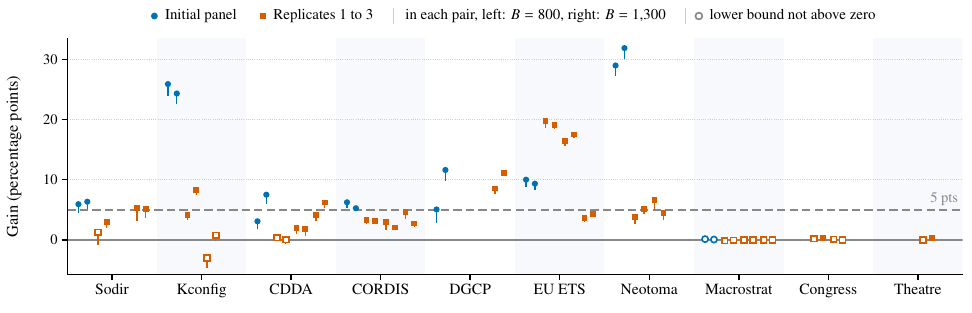}
\caption{Family gain over the best gate baseline under the shared-screen protocol with the original split on the initial panel (blue circles) and on its three independently regenerated replicates (orange squares) at total budgets $B=800$ and $1{,}300$ labels ($500$ and $1{,}000$ further labels after the 300-label screen); regeneration repeats split generation, adaptation and screening (for the 12 new families, see \cref{tab:app-scope-regen,tab:app-nf6-fam}). Within each family, from left, the slots are the initial panel, then Replicates 1, 2 and 3; in each pair, the left marker shows $B=800$ and the right $B=1{,}300$. Each marker is the estimated gain over 200 label draws; its vertical segment extends to the smallest one-sided lower bound over all per-graph gate-baseline assignments at level 0.05 divided by the number of families with a screened graph in that set. A filled marker indicates that the bound is above zero. A slot is empty when the set has no screened graph for that family. Solid gray: zero; dashed: five points.}
\label{fig:app-regen}
\end{figure}

\begin{figure}[htbp]
\centering
\includegraphics[width=\textwidth]{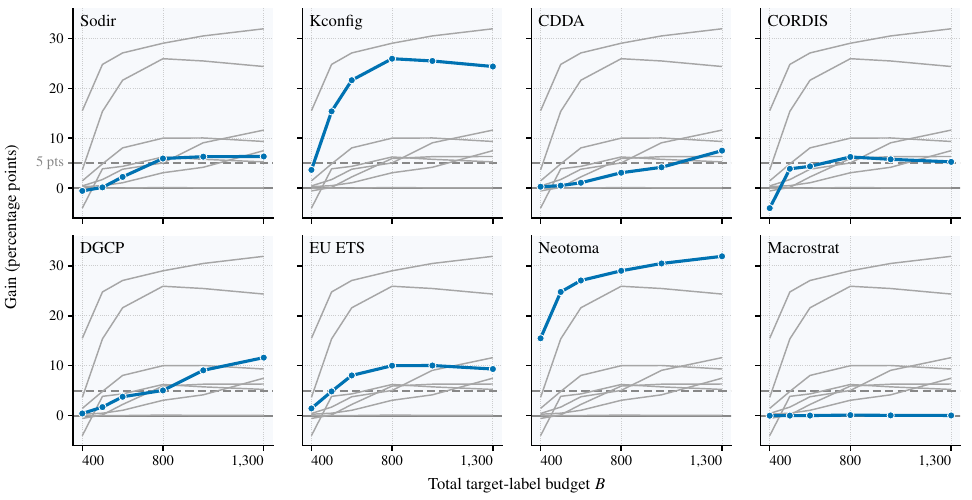}
\caption{Within-family mean gain in certified answer rate (percentage points) over the best gate baseline across total target-label budgets $B=400$ to $1{,}300$ on the eight screened families of the initial panel, using the original split under the shared-screen protocol (300 shared screening labels included in $B$, 200 draws per graph). Blue: highlighted family; gray: the other seven families; solid line: zero; dashed line: five points.}
\label{fig:app-budget-split}
\end{figure}

\Cref{tab:app-scope-regen} covers all five sets. \Cref{fig:app-regen} plots the initial panel and its three replicates. \Cref{fig:app-budget-split} plots the gain of each screened initial-panel family over the best gate baseline from $B=400$ to $1{,}300$. \Cref{tab:app-cov} lists all 27 published benchmark graphs and all 13 newly generated benchmark splits. It reports gains on graphs that passed the screen, at the budgets they supported. \Cref{tab:app-backbones} compares TRIX, Flock and ULTRA under the equal-budget protocol across all five generated sets at seed 0 and under adaptation seeds 0, 1 and 2 on the 14 screened initial-panel graphs (alongside shared-screen results on four initial-panel graphs for TRIX in \cref{tab:app-trix,tab:app-trix-own} and on the 14 screened initial-panel graphs for Flock in \cref{tab:app-flock,tab:app-flock-pops}), and \cref{tab:app-perturb,tab:app-size} report structural perturbations and reduced support graphs under both the original split in the shared-screen protocol and \method{} in the equal-budget protocol.

Under the shared-screen protocol with the original split (\cref{tab:app-scope-regen,fig:app-regen}), in Replicates 1 and 2, CORDIS, EU ETS and Neotoma had positive minimum one-sided lower bounds at both $B=800$ and $1{,}300$, Kconfig in one replicate and CDDA in the other, and only EU ETS met the five-point criterion in both ($16.46$ to $19.72$ points). In Replicate 3, Sodir, CDDA, CORDIS, DGCP and EU ETS had positive minimum lower bounds and Sodir and DGCP met the five-point criterion, while EU ETS and CORDIS stayed below five points; Kconfig reversed at $B=800$ in Replicate 2 ($-3.04$ points), and neither Kconfig nor Neotoma had a screened graph in Replicate 3. The 24- to 32-point initial-panel gains of Kconfig and Neotoma did not recur on regenerated splits (where their gains were at most 8.2 points); those large initial gains arose where adaptation lowered top-1 error sharply (for example from 84.3\% to 45.7\% on Neotoma FB-75) while the unmodified static gate certified little. On the nine screened families of the new-family panel under the shared-screen protocol with the original split (\cref{tab:app-nf6-fam,tab:app-scope-regen}), seven had positive minimum lower bounds at both budgets (MSHA, KiCad, FCDO, ANS-Nomisma, Taginfo, FRA and CJEU), six certified at least 20\% at $B=1{,}300$, and two met the five-point criterion: KiCad ($+13.70$ and $+13.25$ points) and FCDO ($+39.41$ and $+41.43$), with minimum, median and maximum gains across the nine screened families of $-1.17$, $+2.92$ and $+39.41$ points at $B=800$ and $+0.25$, $+4.62$ and $+41.43$ at $B=1{,}300$. On the nine screened newly generated benchmark medium splits under the shared-screen protocol with the original split (\cref{tab:app-cov}), family-weighted certified answer rates at $B=400$, $800$ and $1{,}300$ were 2.3\%, 15.1\% and 19.9\% for the original split, 1.2\%, 10.1\% and 14.4\% for the target static gate, and 0.5\%, 2.3\% and 3.0\% for the source gate (family-averaged differences over the target static gate of 1.2, 5.0 and 5.4 points; intervals lay below zero on NELL-995 NL-50 at $B=800$ and $1{,}300$, $-1.71$ and $-5.14$ points with adaptation increments $-3.63$ and $-6.75$, and on AristoV4 NL-100 at $B=400$, $-0.78$).

\begin{table}[htbp]
\centering
\caption{Summary of the five generated sets under the shared-screen protocol with the original split at total budgets $B=800$ and $1{,}300$ labels: number of families with a screened graph (Fam.), number of screened graphs, families meeting the effect criterion of \cref{tab:app-verdict} at both budgets (Effect criterion), families with positive one-sided lower bounds at both budgets, and families meeting the 20\% utility endpoint of \cref{tab:app-verdict} at $B=1{,}300$ (20\% utility endpoint).}
\label{tab:app-scope-regen}
\footnotesize
\input{figures/tab_app_scope_regen}
\end{table}

Across backbones (\cref{tab:app-backbones,tab:app-flock-pops}), on the 14 screened initial-panel graphs unmodified Flock had a mean filtered MRR of 0.353 against 0.305 for unmodified ULTRA. Under the equal-budget protocol at $B=800$ and $1{,}300$ (\cref{tab:app-backbones}), the gain of \method{} on Flock over the best gate baseline on Replicate 2 at seed 0 was $-0.46$ $[-0.59, -0.34]$ and $-0.42$ $[-0.54, -0.31]$ percentage points; on Replicate 3, the paired difference in that gain, Flock minus ULTRA, was $+0.39$ $[+0.18, +0.60]$ and $-0.03$ $[-0.20, +0.14]$ points; and on the 14 screened initial-panel graphs, ULTRA seed 2 minus seed 0 in that gain was $+2.25$ $[1.84, 2.67]$ and $+2.74$ $[2.36, 3.11]$ points. The eight experiment blocks of the four-set multi-backbone study totaled 9{,}536 cells, with no Holm-adjusted rejection and at most 11 violations in 200 draws (\cref{tab:app-validity}).

Under structural perturbations of the relation graph on the four selected initial-panel graphs (\cref{tab:app-perturb}), all four graphs favored \method{} over the best gate baseline at every perturbation level after re-adaptation under the equal-budget protocol at $B=800$ and $1{,}300$. With 25\%, 50\%, 75\% and 100\% of the support facts retained under the equal-budget protocol (\cref{tab:app-size}), \method{}'s four-graph mean certified answer rates were 15.5\%, 22.7\%, 25.3\% and 33.5\% at $B=800$, and 19.9\%, 29.1\%, 28.9\% and 37.1\% at $B=1{,}300$. At 50\% support on CORDIS NL-100, \method{}'s differences from the unscreened gate on the unmodified backbone were $-4.62$ and $-6.14$ percentage points at $B=800$ and $1{,}300$, whereas \cref{tab:app-size} gives $-2.66$ and $-3.02$ against the best gate baseline. On Kconfig NL-50 at 25\% support, \method{} certified zero answers, and its difference from the best gate baseline was $-0.02$ $[-0.05, +0.02]$ points at both budgets.

\begin{table}[htbp]
\centering
\caption{Gain of the original split over the best gate baseline and adaptation increment over the same gate on the unmodified backbone under the shared-screen protocol at total budgets $B=400$, $800$ and $1{,}300$ labels ($100$, $500$ and $1{,}000$ further labels after the 300-label screen). \Cref{tab:app-cov} lists all 27 published benchmark graphs and all 13 newly generated benchmark splits. It reports gains on graphs that passed the screen, at the budgets they supported (with the 9-graph tier mean shown below the newly generated splits). On the medium YAGO3-10 FB-75 split, adaptation reduced the original split's certified answer rate by 1.49 and 1.35 points at $B=800$ and $1{,}300$. Not run: ineligible graph not screened. Empty cells: the further-label budget exceeds $0.65|\Ev|$ for that graph, or the graph is not eligible or fails the screen. $^\dagger$: 95\% interval covers zero.}
\label{tab:app-cov}
\footnotesize
\input{figures/tab_app_cov}
\end{table}

\begin{table}[htbp]
\centering
\caption{Comparisons across TRIX, Flock and ULTRA under the equal-budget protocol at total budgets $B=800$ and $1{,}300$ labels (percentage points in certified answer rate over 200 repetitions, with the screen redrawn in each): family-equal set averages at seed 0 across all five generated sets (135 graphs per backbone), and separate family-equal averages for adaptation seeds 0, 1 and 2 on the 14 screened initial-panel graphs (8 families). Seeds 1 and 2 reproduce seed 0's positive direction while varying in magnitude. $^\dagger$: 95\% interval covers zero.}
\label{tab:app-backbones}
\footnotesize
\input{figures/tab_app_backbones}

\vspace{4pt}
\begin{minipage}{\textwidth}
\footnotesize
The 95\% intervals for paired differences in allocation gain from ULTRA included zero in all ten comparisons for TRIX and in eight for Flock. Per cell, the allocation gain had the same sign as ULTRA, counting families where both are zero, in 8 to 12 of the 12 families on TRIX and in 9 to 12 on Flock; the gain over the best gate baseline had the same sign as ULTRA, counting families where both are zero, in 7 to 10 families on TRIX and in 4 to 10 on Flock. On Replicate 2 at $B=800$, Flock had the same sign as ULTRA, counting families where both are zero, in 4 of the 12 families (three strictly, DGCP, EU ETS and Neotoma, plus Erasmus+ where both are zero), with opposite signs on CDDA, Congress, CORDIS, Kconfig, Macrostrat and Theatre. Against its own adapted softmax response across the ten set-by-budget cells, Flock trailed in three: Replicate 1 at $B=800$ ($-0.61$ $[-0.73, -0.49]$ percentage points) and Replicate 2 at $B=800$ and $1{,}300$ ($-0.65$ $[-0.76, -0.54]$ and $-0.21$ $[-0.32, -0.11]$).
\end{minipage}
\end{table}

\begin{table}[htbp]
\centering
\caption{TRIX and ULTRA under the shared-screen protocol with the original split at total budgets $B=400$, $800$ and $1{,}300$ labels on four initial-panel graphs selected after the initial evaluation: gain over the best gate baseline and adaptation increment over the same gate on the unmodified backbone (equal-budget TRIX results across all five sets are in \cref{tab:app-backbones}). $^\dagger$: 95\% interval covers zero.}
\label{tab:app-trix}
\footnotesize
\input{figures/tab_app_trix}
\end{table}

\begin{table}[htbp]
\centering
\caption{Original split under the shared-screen protocol minus the adapted backbone's own confidence at total budgets $B=400$, $800$ and $1{,}300$ labels on the four initial-panel graphs of \cref{tab:app-trix}. All further labels to certificate: the better of adapted softmax response and score margin, chosen with hindsight, calibrated on all $B-300$ further labels. Equal certification sample: adapted softmax response certified with the same $(B-300)/2$ calibration labels as the original split. $^\dagger$: 95\% interval covers zero.}
\label{tab:app-trix-own}
\footnotesize
\input{figures/tab_app_trix_own}
\end{table}

\begin{table}[htbp]
\centering
\caption{Flock and ULTRA on the 14 screened initial-panel graphs under the shared-screen protocol with \method{}'s label allocation at total budgets $B=800$ and $1{,}300$ labels, using the recorded 300 screening labels and the label draws of the initial evaluation (equal-budget Flock results across all five sets are in \cref{tab:app-backbones}): gain over the best gate baseline, adaptation increment over the same gate and allocation on the unmodified backbone, and difference from adapted softmax response (SR), in percentage points, with graphs weighted equally within a family and families equally in the mean. All 14 graphs are retained, including the three on which adapted Flock fails its own screen. \method{} fits on the 300 screening labels and any further labels needed to reach $\max(300,B/2)$. The best gate baseline and adapted softmax response share the recorded screen and use only further labels for fitting or calibration. $^\dagger$: the 95\% interval covers zero.}
\label{tab:app-flock}
\footnotesize
\input{figures/tab_app_flock}
\end{table}

\begin{table}[htbp]
\centering
\caption{Per-graph results for Flock and ULTRA on the 14 screened initial-panel graphs under the shared-screen protocol: filtered MRR of the unmodified and adapted backbones, certified answer rates (\%) at $B=1{,}300$ of the unmodified backbone's softmax response (SR, all $1{,}000$ further labels given to the certificate) and of \method{}'s allocation on the adapted backbone, and whether adapted Flock passes its screen on the recorded 300 screening labels. The certified rates retain every graph, including those whose screen fails.}
\label{tab:app-flock-pops}
\footnotesize
\input{figures/tab_app_flock_pops}
\end{table}

\begin{table}[htbp]
\centering
\caption{Structural perturbations of the relation graph, applied in adaptation and in every forward pass, averaged over the four initial-panel graphs of \cref{tab:app-trix} at total budgets $B=400$, $800$ and $1{,}300$ labels: mean certified answer rate (\%) of the method / of the best gate baseline on the unmodified backbone under the original split in the shared-screen protocol (top) and under \method{} in the equal-budget protocol with the screen re-evaluated in every repetition (bottom; $B=800$ and $1{,}300$). Stability of the equal-budget rate holds for the four-graph average while individual graphs vary (for example, Neotoma FB-100 at $B=1{,}300$ certifies 32.17\% under relation relabeling within degree class and 11.09\% under random endpoints per relation).}
\label{tab:app-perturb}
\footnotesize
\input{figures/tab_app_perturb}
\end{table}

\begin{table}[htbp]
\centering
\caption{Support graphs reduced to 25\%, 50\% and 75\% of their facts on the four initial-panel graphs of \cref{tab:app-trix}, with adaptation repeated, at total budgets $B=800$ and $1{,}300$ labels: certified answer rate (\%) under the original split in the shared-screen protocol (top) and under \method{} in the equal-budget protocol (bottom) and, in parentheses, the gain over the best gate baseline on the same reduced graph (across all 32 equal-budget cells, 26 intervals lie above zero, four below and two cover zero; across the 24 strictly reduced-support cells, 18 lie above, four below and two cover zero). Removed support facts count as acceptable answers, so the task changes with the fraction. $^\dagger$: 95\% interval covers zero.}
\label{tab:app-size}
\footnotesize
\input{figures/tab_app_size}
\end{table}

\paragraph{Starting checkpoints and source-trained gates.} Under the shared-screen protocol with the original split on the four initial-panel graphs of \cref{tab:app-trix}, the gain depends on the checkpoint that adaptation starts from (\cref{tab:app-starts}). From ULTRA's four-graph checkpoint it is large on CORDIS NL-100 and Kconfig NL-50 and about zero on EU ETS NL-50 and Neotoma FB-100; from the fifty-graph checkpoint it is positive on all four graphs at $B=1{,}300$. Training the 37-input gate on source graphs instead of target labels under the shared-screen protocol on the 14 screened initial-panel graphs, with all $B-300$ further labels given to the certificate (\cref{tab:app-sources}), helps at $B=400$, where it certifies up to 12.10\% against 4.76\% for the original split. At $B=800$ the best source set, CoDEx-M alone, certifies 19.60\% against 19.93\% for the original split, and at $B=1{,}300$ every source set certifies at least 3.98 points less than the original split's 24.48\%. Across the 13 source sets the rate follows the distance between the target's and the sources' gate inputs more closely than the number of source graphs, and the gate fit on target labels has the lowest calibration error.

\begin{table}[htbp]
\centering
\caption{Adaptation started from ULTRA's four-graph or fifty-graph checkpoint under the shared-screen protocol with the original split on the four initial-panel graphs of \cref{tab:app-trix} at total budgets $B=800$ and $1{,}300$ labels: gain over the best gate baseline on the same unmodified checkpoint and adaptation increment; the last column repeats the three-graph gain. $^\dagger$: 95\% interval covers zero.}
\label{tab:app-starts}
\footnotesize
\input{figures/tab_app_starts}
\end{table}

\begin{table}[htbp]
\centering
\caption{The 37-input gate trained on 13 sets of source graphs instead of target labels, applied to the adapted backbone under the shared-screen protocol with all $B-300$ further labels given to the certificate across the 14 screened initial-panel graphs (weighted equally): certified answer rate (\%) at $B=400$, $800$ and $1{,}300$, AURC and ECE at $B=800$, and energy distance $D(Z)$ between target and source gate inputs. ECE: expected calibration error of the gate's predicted probability of a correct top-1 answer on never-labeled queries, with 15 equal-width bins. Spearman correlations over the 13 sets: rate with $k$ $+0.25$ to $+0.27$, with $D(Z)$ $-0.71$ to $-0.74$.}
\label{tab:app-sources}
\footnotesize
\input{figures/tab_app_sources}
\end{table}

\begin{table}[htbp]
\centering
\caption{KMM-CP under its own prediction-set protocol on the post-screen query pools of the 14 screened initial-panel graphs: rank cutoff $q$ of the prediction set (median over draws for split conformal prediction with 100 or 500 uniform target labels) and empirical prediction-set coverage, reported as ranges over graphs. These are prediction-set coverages, not certified answer rates.}
\label{tab:app-kmmcp}
\footnotesize
\input{figures/tab_app_kmmcp}
\end{table}

\FloatBarrier
\subsection{Ranking quality}

\Cref{tab:app-rank-seeds} gives the graphs that lose more than 0.05 in filtered MRR or Hits@10 in the earlier three-seed runs or in the equal-budget TRIX runs (3 seeds on the 14 screened initial-panel graphs and seed 0 across the replicates; no graph on Replicate 3 with ULTRA, on the new-family panel with ULTRA or TRIX, on the 31 newly generated splits with ULTRA, or on Flock exceeds 0.05), \cref{tab:app-rank-decomp} decomposes the drop on CORDIS NL-100 by anchor degree and relation, and \cref{tab:app-rank-pops} reports the seed-0 change across all 342 backbone-and-graph evaluations. Across the multi-seed and replicate TRIX runs in \cref{tab:app-rank-seeds}, the largest filtered MRR drop was 0.057 on CORDIS NL-50 at seed 1, and the largest Hits@10 drop was 0.081 on Sodir NL-100 on Replicate 1 at seed 0.

\begin{table}[htbp]
\centering
\caption{Filtered MRR / Hits@10 of the unmodified backbone and of the adapted backbone under adaptation seeds 0, 1 and 2 for every graph whose drop exceeds 0.05 in any seed (top: initial three-seed check; bottom: equal-budget TRIX runs, where Kconfig NL-50 seeds 1 and 2 were retrained from the released checkpoint and replicates were run at seed 0). $^\ast$: drop above 0.05.}
\label{tab:app-rank-seeds}
\footnotesize
\input{figures/tab_app_rank_seeds}
\end{table}

\begin{table}[htbp]
\centering
\caption{Filtered MRR on CORDIS NL-100 by tercile of the anchor degree and of the number of support facts of the query relation, for the unmodified backbone, the adapted backbone and the training-graph control. The relation grouping has two groups because one relation holds 41\% of the test queries.}
\label{tab:app-rank-decomp}
\footnotesize
\input{figures/tab_app_rank_decomp}
\end{table}

\FloatBarrier
{\footnotesize
\input{figures/tab_app_rank_pops}
}

\FloatBarrier
\subsection{Cost}
\label{app:cost}

\paragraph{The original split under the shared-screen protocol.} \Cref{tab:app-cost} gives the per-graph cost of the initial preregistered run. After the evaluation we timed the same stages again on the 14 screened initial-panel graphs, three times each (\cref{tab:app-cost-summary,tab:app-cost-card}). The run used one H100 PCIe card of a shared server. It started once the card had carried no compute process for a minute, each graph's stages ran as one block once the card had been free for ten seconds, and the card's processes were sampled every two seconds; a block during which another process was seen on the card ran again, which happened once. The server's processor load was recorded but not controlled: during the stages the median number of runnable tasks was 1,159 for the original split's stages and adaptation and 1,114 for the gate baselines' stages, on 176 cores. A block began with adaptation by the recipe, followed by the original split's stages and the adapted softmax response's certificate and then by the gate baselines' stages, in the reverse order in alternate repeats. Each stage ran as its own process with one thread for numerical libraries. The adaptation was timed and its model discarded; the later stages used the adapted model stored by the evaluation and its cached features, so the totals are sums of separately timed stages. In every repeat the screen decisions and the rule evidence equal those of the evaluation, and every adaptation ran the recorded number of batches and training facts. On two graphs the baselines' screen stage found a slightly different screen fraction under the softmax response than the evaluation had (0.517 and 0.567 against 0.533 and 0.560), with the same decision. Relative to the initial run, deployment of the original split took 1.16 times as long and of the screened gate baselines 1.12 times (medians). Deployment at $B=800$ ($500$ further labels) took 20.9 seconds for the original split, 24.6 seconds for each gate baseline with the shared screen and 16.8 and 16.9 seconds standalone, and 10.2 seconds for the adapted softmax response with all $500$ further labels given to the certificate. The shared-screen deployment ratio was 0.84 (0.78 to 0.92); the original split took 1.25 times (1.16 to 1.36) as long as a standalone gate baseline and 2.01 times as long as the adapted softmax response. Adaptation by the recipe took a median of 40.0 seconds of training (17.4 to 140.9), and 45.8 seconds with process start and loading; in the initial run the training had taken 209.8 seconds, and in later runs with seeds 1 and 2 it took 53.3 seconds, under different and unrecorded machine loads. Its peak allocated GPU memory, at most 1,430\,MiB on the 14 screened initial-panel graphs, reached 22,330\,MiB on the standard benchmarks (YAGO3-10). With one adaptation and one deployment, a graph cost 4.22 times (2.71 to 8.54) as much as with a standalone gate baseline, and 1.18 times as much as with the adapted softmax response. Deployment of the original split took longer than a standalone gate baseline in every cell, so no reuse of an adaptation brings the two to parity; in a scenario with a fixed cost per deployment, one adaptation has to serve a median of 14 deployments (7 to 23) before the cost per deployment falls within 1.5 times a standalone baseline's.

\paragraph{The connected pipeline.} The equal-budget timing of \cref{sec:cost} ran on one H100 PCIe card of the same server after the evaluation, under a controlled processor load (\cref{tab:app-cost-amort,tab:app-connect}). It started once polls every two seconds had found, for a minute, a card without compute processes and at most 44 runnable tasks on the server's 176 cores, a quarter of them, and the whole run used that card. Each graph's stages ran as one block once the same polls had held for ten seconds; during the block the card's processes and the runnable tasks were sampled about every two seconds, and a block during which another process appeared on the card or the runnable tasks exceeded 88, half the cores, ran again, with at most five attempts in total. All 42 blocks passed, 40 on the first attempt, one on the second and one on the fifth; in each of the five attempts that ran again, another process had appeared on the card and the runnable tasks had exceeded half the cores. In the passed blocks, we summarized each stage by its median number of runnable tasks. The median of these values was 4 for both the adapted-backbone pipelines (\method{}, the original split and the adapted softmax response) and the gate baselines. The respective maxima were 7 and 8.5, and no individual sample in these stages exceeded 68. In each block one adaptation by the recipe saved its model; the adapted forward pass loaded that model, the structural and rule-evidence stages read the forward pass, and \method{}, the original split and the adapted softmax response each deployed five times at each budget ($B=800$ and $1{,}300$) from these outputs, on the label orders of the first five repetitions of the equal-budget comparison, with labels from the held-out answers (\cref{tab:app-cost-amort,tab:app-connect}). The gate baselines ran their own forward and structural stages standalone on the unmodified backbone and deployed in the same way. Across the 38 of 42 graph-by-adaptation runs with a positive gain, extra seconds per additional expected certified answer ranged from 0.07 to 325.59 seconds (median 0.46) at $B=800$ and from 0.13 to 111.03 seconds (median 0.64) at $B=1{,}300$. Both cost maxima occurred on Macrostrat NL-75. Across the two Macrostrat graphs, \method{} certified 0.09 to 1.17 more answers than the best gate baseline on average, and every cost exceeded 24 seconds per additional expected certified answer (\cref{tab:app-connect}). An earlier connected run under the same rules for the card, with the processor load recorded but not controlled (a median of 839 runnable tasks during its first repeat and 4 during the other two) and one deployment per pipeline, gave a median ratio of 4.85 (3.13 to 9.54) to the standalone best gate baseline on the 13 graphs on which its \method{} deployments completed.

\paragraph{Variation under fresh adaptation.} With the evaluation's cached inputs, the deployment program reproduced all 140 certified counts of the 14 graphs, two budgets and five pipelines, and in the earlier connected run each gate baseline matched the evaluation in all 84 comparisons (\cref{tab:app-connect-var}). Fresh adaptation with the same recipe and seed changed the adapted pipelines' certified counts on the same labels: the median absolute difference was 25.5 answers for \method{}, 31 for the original split and 14.5 for the adapted softmax response, and the largest were 455, 1,297 and 202, over 78 completed comparisons for each allocation and 84 for the softmax response. Summed over the cells, the repeats' mean counts are 97.1\%, 96.7\% and 97.8\% of the evaluation's. On Macrostrat NL-75 all three fresh adaptations of that run failed the recorded screen, which the evaluation's model had passed. Passed through the evaluation's cache and rule-evidence builders, the 42 models saved by that run gave the gate and the certificate the same inputs as the connected pipeline, record for record, so these differences come from retraining and not from the pipeline. Over the 200 repetitions of the equal-budget comparison, the stored model and the six fresh adaptations of the two connected runs differ in yield (\cref{tab:app-fresh}). \method{}'s family-average gain over the best gate baseline ranges from 178.8 to 206.7 certified answers per graph at $B=800$ and from 130.3 to 157.8 at $B=1{,}300$, so the highest exceeds the lowest by 16\% and 21\%, and the stored model's gain is the lowest at both budgets; the original split's ranges from 115.2 to 132.9 and from 110.6 to 135.5, and the adapted softmax response's from 90.4 to 113.0 and from 44.5 to 62.3. With every model, \method{}'s interval lies above zero on 9 to 13 of the 14 graphs and below zero on EU ETS NL-100, and with one model also on Sodir NL-100. In the separate recipe study of \cref{tab:app-sens}, the reference point and the seven one-factor variants, each variant adapted once and all evaluated with \method{}'s allocation under the shared-screen protocol, spanned 21\% at $B=800$ and 27\% at $B=1{,}300$ in the initial panel's gain in certified answer rate. These relative spreads are of the same order, although they measure different outcomes under different screening protocols, so the recipe study does not separate the effect of a change from variation from adapting afresh.

\begin{table}[htbp]
\centering
\caption{Per-graph cost on the 14 screened initial-panel graphs in the initial preregistered run (original split, shared-screen protocol): adaptation (seconds of the training loop, batches, peak allocated GPU memory), deployment seconds at $B=800$ ($500$ further labels) for the original split and the two gate baselines with the shared screen (median of three repeats), and the deployment wall-clock ratio to the best gate baseline at $B=800$ and $1{,}300$.}
\label{tab:app-cost}
\footnotesize
\input{figures/tab_app_cost}
\end{table}

\begin{table}[htbp]
\centering
\caption{Per-graph cost of the original split on the 14 screened initial-panel graphs: in the initial run, and timed again on a dedicated card after the evaluation, both as sums of separately run stages. Seconds at $B=800$: median over graphs, with the range in brackets, of each graph's median of three repeats, except for the initial run's training loop, recorded once per graph, and the later runs, which pool the 28 runs with seeds 1 and 2; ratios: median and range over graphs, both budgets ($B=800$ and $1{,}300$) and, where the baseline is not named, both gate baselines. Medians are taken row by row, so rows need not add up. The baselines' screen stage runs the adapted model on the 300 screening queries, as the shared screen requires; a standalone baseline needs neither this stage nor adaptation. Under the shared-screen protocol, the deployment ratio divides the original split's deployment time by that of the best gate baseline within each repeat and excludes adaptation. Rows with one adaptation add it to the original split's deployment and, for the adapted softmax response, to that response's deployment too, but charge none to the baselines, although their shared-screen stage uses the adapted model; the adaptation is the training loop's own clock in the initial run and the whole process on the dedicated card. Later runs repeat the recipe with seeds 1 and 2. Deployments per adaptation: how many deployments one adaptation must serve, at a fixed cost per deployment, for the original split's cost per deployment to come within 1.5 times a standalone baseline's.}
\label{tab:app-cost-summary}
\footnotesize
\input{figures/tab_app_cost_summary}
\end{table}

\begin{table}[htbp]
\centering
\caption{Per-graph cost of the original split on the 14 screened initial-panel graphs timed on a dedicated card after the evaluation (medians of three repeats). Adaptation: seconds of the training loop and of the whole process; batches and peak memory equal those of \cref{tab:app-cost}. Deployment at $B=800$: the original split, each gate baseline with the shared screen and standalone, and adapted softmax response (SR) with all $500$ further labels given to the certificate. Deployment ratio: under the shared-screen protocol, to the best gate baseline at $B=800$ and $1{,}300$. Deployments per adaptation: how many deployments one adaptation must serve, at a fixed cost per deployment, for the original split's cost per deployment to come within 1.5 times the standalone best gate baseline's.}
\label{tab:app-cost-card}
\footnotesize
\input{figures/tab_app_cost_card}
\end{table}

\begin{table}[htbp]
\centering
\caption{Summary end-to-end cost of one connected pipeline under a controlled processor load across 1 to 5 deployments on the 14 screened initial-panel graphs under the equal-budget protocol at total budgets $B=800$ and $1{,}300$ labels, timed after the evaluation.}
\label{tab:app-cost-amort}
\footnotesize
\input{figures/tab_app_cost_amort}

\vspace{4pt}
\begin{minipage}{\textwidth}
\footnotesize
Seconds: summed stage processes with one adaptation and one deployment, median of three repeats, then median [min, max] over graphs. \method{} and the adapted softmax response are each charged one full adaptation; the best gate baseline, chosen per graph with hindsight, runs standalone on the unmodified backbone without a screen. Cost per deployment: \method{}'s adaptation, downstream stages and $k$ deployments, divided by $k$, over the baseline's stages and $k$ deployments, divided by $k$; for each graph and $k$ ($k=1,\dots,5$) the ratio divides the two pipelines' medians over the three repeats, and the table gives the median [min, max] over the 14 graphs. Extra seconds per additional expected certified answer: each adaptation's preparation is charged once and its five timed deployments are averaged, and the extra time over the baseline is divided by the difference between the two equal-budget policies' mean certified answers over 200 repetitions with the same fresh adaptation; median [min, max] over the 38 of 42 graph-by-adaptation runs with a positive gain.
\end{minipage}
\end{table}

\begin{sidewaystable}
\centering
\caption{Per-graph connected computational cost under a controlled processor load on the 14 screened initial-panel graphs under the equal-budget protocol. Seconds: summed stage processes with one adaptation and one deployment at $B=800$, median of three repeats with adaptation seed 0; at $B=1{,}300$ every pipeline's time differs by at most 0.15 seconds. Adaptation: the adaptation process alone. \method{} and the adapted softmax response (SR) are each charged one full adaptation; the baseline is the graph's standalone best gate baseline. Cost ratio: \method{}'s cost per deployment over the baseline's when one adaptation serves one or five deployments, and the deployments alone. Extra seconds per additional expected certified answer: with each adaptation's preparation charged once and its five timed deployments averaged, \method{}'s extra time over that baseline divided by the difference between the two equal-budget policies' mean certified answers over 200 repetitions of the same fresh adaptation, range over the run's three adaptations; fewer: \method{} certifies fewer answers on average with all three; $^{\dagger}$: with one of them.}
\label{tab:app-connect}
\footnotesize
\input{figures/tab_app_connect}
\end{sidewaystable}

\begin{table}[htbp]
\centering
\caption{Certified counts from three repeats of the earlier connected run on the 14 screened initial-panel graphs at 800 and 1{,}300 labels. \method{} and the original split used the recorded screen and the first shared-screen label draw. Adapted softmax response and the two unscreened gate baselines used the first equal-budget permutation. Comparisons: deployments that completed. Equal: counts equal to the evaluation's, with those where both are zero in parentheses. $|\Delta|$: absolute difference in certified answers. Sum: the per-cell means over the repeats, summed, as a percentage of the evaluation's counts. The gate baselines run on the unmodified backbone and need no adaptation.}
\label{tab:app-connect-var}
\footnotesize
\input{figures/tab_app_connect_var}
\end{table}

\begin{table}[htbp]
\centering
\caption{Certified answers of seven adaptations by the same recipe and seed over the 200 repetitions of the equal-budget comparison on the 14 screened initial-panel graphs at $B=800$ and $1{,}300$: the stored model of the evaluation, three fresh adaptations of the earlier connected run (1 to 3) and three of the controlled-load run (4 to 6). Each policy's mean certified answers minus those of the standalone best gate baseline on the unmodified backbone, which no adaptation changes, averaged over the graphs of each family and then over the eight families. Interval above zero: number of the 14 graphs on which the paired, pointwise two-sided 95\% $t$ interval of \method{}'s difference over the 200 repetitions, conditional on each adapted model, lies above zero.}
\label{tab:app-fresh}
\footnotesize
\input{figures/tab_app_fresh}
\end{table}

\section{Violation tests}
\label{app:validity}

For every method, graph, budget and certificate we count the draws, out of 200 (100 for the 20,000-query pools, the 17 earlier full-split pools and the six earlier capped transductive benchmark controls), in which the realized false-answer proportion of the certified never-labeled answers exceeds $\alpha=0.2$; an empty certified set counts as no violation. An exact one-sided binomial test of the hypothesis that the violation probability is at most $\delta=0.1$ is applied to each cell, and Holm's procedure controls the family-wise error rate at 0.10 within each experiment block. \Cref{tab:app-validity} lists the 47 experiment blocks at $\alpha=0.2$ and $\delta=0.1$; \cref{app:tolerance} reports the tests under other values. None of the 48,260 within-block tests rejected the null hypothesis (the eight equal-budget descriptive follow-up blocks contribute 15,957 cells across 12,395 distinct configurations because shared configurations are tested within each block), so no excess violations are detected; the finite-sample guarantee itself rests on the sampling conditions of \cref{prop:validity}. Among finite-population certificates, the largest count across these blocks is 13 of 200 draws (in the equal-budget certificate-swap block on 107 graphs, the deployed certificate and the hypergeometric certificate reached at most 7 and 3 of 200 draws, respectively). In the equal-budget block on the newly generated splits and 20,000-query pools, the maximum was 6 of 100 draws on the 20,000-query pools and 8 of 200 on the medium and prefix pools. In the two certificate-swap blocks, Learn then Test with a binomial test yielded the largest raw counts, 29 and 32 of 200 draws (with 27 cells exceeding 20 of 200 in the equal-budget swap block). At $B=1{,}300$, the source gate reached 32 of 200 in two cells: EU ETS NL-100 on the initial panel and Kconfig NL-50 on Replicate 2. SGR reached up to 14 of 200. For these distribution-risk procedures, exceedances on the realized never-labeled set are diagnostic only. A cell that is not rejected may still contain violations; the counts per cell are part of the released results.

\begin{figure}[htbp]
\centering
\includegraphics[width=\textwidth]{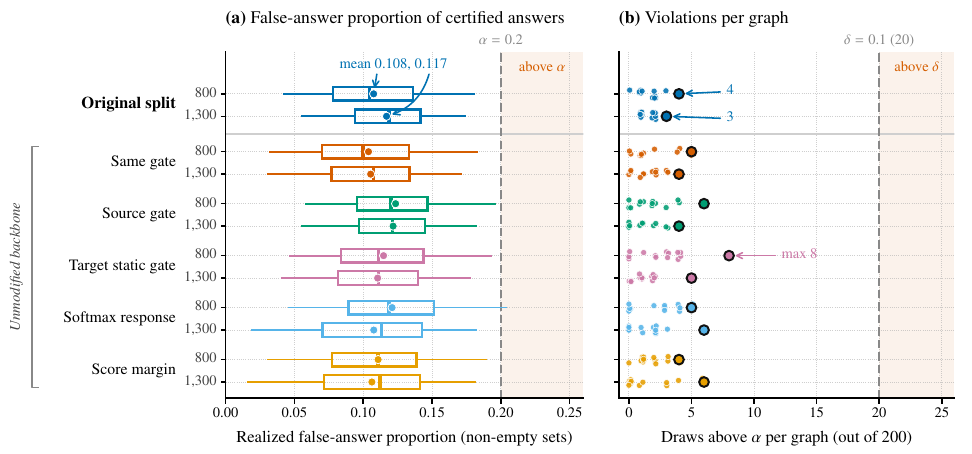}
\caption{Empirical violation rates on the 14 screened graphs of the initial panel over 200 draws per graph under the original split and the shared-screen protocol at total budgets $B=800$ and $1{,}300$ labels. The upper and lower rows of each pair show total budgets of 800 and 1{,}300 labels. (a) Realized false-answer proportion on non-empty certified sets: quartile boxes, median bar, 5th--95th percentile lines and mean dot. (b) Number of draws out of 200 in which the false-answer proportion exceeded $\alpha=0.2$, for each graph. The dashed line marks $\alpha=0.2$ in panel (a) and 20 draws in panel (b).}
\label{fig:app-validity-split}
\end{figure}

On the 14 screened initial-panel graphs under the shared-screen protocol at $B=800$ and $1{,}300$ (\cref{fig:app-validity-split}), the non-empty certified sets of the original split, pooled over graphs and draws, had mean false-answer proportions of 0.108 and 0.117 against $\alpha=0.2$. Per-graph violations across the 200 draws reached at most 4 for the original split and 8 for any alternative shown, below the reference of $200\delta=20$.

\begin{table}[htbp]
\centering
\caption{Violation tests across the 47 experiment blocks at $\alpha=0.2$ and $\delta=0.1$ (48,260 cells counted across the blocks, with 15,957 cells over 12,395 distinct configurations in the eight equal-budget descriptive follow-up blocks): number of cells, rejected cells after Holm's procedure at a family-wise error rate of 0.10, and the largest number of violating draws in a cell (out of 200, or 100 for the 20,000-query pools, the 17 earlier full-split pools and the six earlier capped transductive benchmark controls). In the newly generated splits block, the largest count is 8 of 200 on medium/prefix pools and 6 of 100 on 20,000-query pools. In the two certificate-swap blocks, the maxima 29 and 32, the latter in two cells, are diagnostic realized-set counts under Learn then Test, whereas finite-population certificates reach at most 7 in the equal-budget swap block.}
\label{tab:app-validity}
\footnotesize
\input{figures/tab_app_validity}
\end{table}

\section{Target bound and violation tolerance}
\label{app:tolerance}

All other experiments use the target bound $\alpha=0.2$ and the violation tolerance $\delta=0.1$. With ULTRA, we repeated the equal-budget runs of \method{}, the two gate baselines and the unscreened gate on the adapted and on the unmodified backbone on all 135 generated graphs of the five sets, at $B=800$ and $1{,}300$, for $\alpha\in\{0.10,0.15,0.20,0.25,0.30\}$ at $\delta=0.1$ and for $\delta\in\{0.05,0.20\}$ at $\alpha=0.2$. Every setting reuses the stored adapted checkpoints and gate inputs, the 200 label draws and the paired certificate random streams of the main runs, the 300-label screen with the threshold $\kappa=0.1$, and each policy's label allocation. The bound $\alpha$ replaces 0.2 in the screen, in the certificate and in the definition of a violation, and $\delta$ replaces 0.1 in the certificate and in the null hypothesis of the violation tests. At $\alpha=0.2$ and $\delta=0.1$ the runs reproduce the main results in every graph, budget and repetition.

\Cref{tab:app-tolerance} reports, for each setting and set, the family-averaged screen pass rate, \method{}'s family-averaged certified answer rate, its gain over the best gate baseline and the gain from adaptation with the same unscreened gate and label split. The best gate baseline is chosen per graph and budget within each setting.

\begin{table}[!htbp]
\centering
\caption{Sensitivity to the target false-answer proportion bound $\alpha$ and the violation tolerance $\delta$ under the equal-budget protocol on ULTRA at total budgets $B=800$ and $1{,}300$ labels across all 135 generated graphs of the five evaluation sets. Each row reports one evaluation set under one $(\alpha,\delta)$ setting: family-averaged screen pass rate (\%), \method{}'s family-averaged certified answer rate (\%), its gain over the best gate baseline (percentage points), and the gain from adaptation comparing the unscreened gate on the adapted and unmodified backbones with the same label split (percentage points). Bracketed intervals are paired two-sided 95\% $t$ intervals over the 200 repetitions, and the best gate baseline is chosen per graph and budget within each $(\alpha,\delta)$ setting from the source gate and the target static gate.}
\label{tab:app-tolerance}
\footnotesize
\input{figures/tab_app_tolerance}
\end{table}

\Cref{tab:app-tolerance-validity} reports \method{}'s family-averaged mean number of labels acquired, the mean false-answer proportion of its non-empty certified sets, pooled over graphs and repetitions, the largest number of violations on one graph over the 200 repetitions, for \method{} and over all five policies, and the violation tests, which form one Holm family of 1{,}350 tests per setting at a family-wise error rate of 0.10.

\begin{table}[!htbp]
\centering
\caption{Label consumption and empirical validity across the seven $(\alpha,\delta)$ settings under the equal-budget protocol on ULTRA at total budgets $B=800$ and $1{,}300$ labels. Each row reports one evaluation set under one $(\alpha,\delta)$ setting: \method{}'s family-averaged mean number of labels acquired, the mean realized false-answer proportion of \method{}'s non-empty certified sets pooled over graphs and repetitions, the largest number of violations out of 200 repetitions on a single graph for \method{} and across all five evaluated policies (\method{}, the two gate baselines, and the unscreened gate on the adapted and unmodified backbones), and the number of rejected exact one-sided binomial violation tests out of the cells tested in that set and budget (all 1{,}350 policy-graph-budget cells of one setting form one Holm family at a family-wise error rate of 0.10). Reference expected violation bound $200\delta$: $10$ at $\delta=0.05$, $20$ at $\delta=0.10$, and $40$ at $\delta=0.20$.}
\label{tab:app-tolerance-validity}
\footnotesize
\input{figures/tab_app_tolerance_validity}
\end{table}

\setlength{\parskip}{4pt}
\section{Extended limitations}
\label{app:limitations}

\subsection{Applicability is decided by the screen}
Four families on the initial panel and three on the new-family panel had no graph that passed the recorded screen. On ten newly generated benchmark and panel splits, \method{} under the equal-budget protocol returned no certified answers in 86\% to 100\% of repetitions (\cref{app:revised}). The screen's decision varies with its 300-label sample, and because it reads the adapted model's own confidence, it can stop on graphs on which the gate would certify a substantial answer rate; across the five generated sets, the same gate without the screen certifies 0.40 to 2.30 percentage points more than \method{}, at the price of acquiring every label (\cref{sec:attribution,tab:attr}). Eligibility used held-out answers offline, and the screen uses the adapted model, so the screen favors graphs on which adaptation helps. The shared-screen comparisons concern screened graphs, whereas the equal-budget comparisons run on all generated graphs.

\subsection{Gains depend on the graph and the backbone}
On the regenerated replicates and on the new-family panel, the gains of the original split under the shared-screen protocol keep a positive sign on most screened families, but the five-point margin recurs only on EU ETS in the first two replicates, on Sodir and DGCP in the third, and on KiCad and FCDO in the new-family panel (\cref{tab:app-scope-regen,fig:app-regen}); the initial-panel gains of 24 to 32 points on Kconfig and Neotoma did not recur on regenerated splits, and on the new families large gains again come from a small subset of families. Among the newly generated benchmark splits, on the medium split NELL-995 NL-50, \method{} under the equal-budget protocol trails the best gate baseline, and adaptation lowers the screened gate's certified answer rate ($-4.91$ and $-6.49$ points against the best gate baseline in \cref{tab:app-s38-pools}, and $-7.09$ and $-8.82$ against the screened gate on the unmodified backbone in \cref{app:revised}, alongside $-7.09$ and $-8.76$ for the unscreened gate in \cref{tab:app-s38-pools}) despite raising filtered MRR and Hits@10. Across backbones, the family-averaged gains over the original split have similar point estimates on ULTRA, TRIX and Flock, whereas the gain over the best gate baseline depends on the backbone: TRIX is positive in every set and budget ($+0.60$ to $+3.64$ points) but smaller than ULTRA by 0.32 to 3.21 points, and Flock is positive on four sets ($+1.06$ to $+5.90$) and negative on Replicate 2 at both budgets ($-0.46$ and $-0.42$; \cref{sec:scope,tab:backbones,tab:app-backbones}). Under three adaptation seeds on the initial panel with the original split and the shared-screen protocol, four of the six families that met the effect and cost criteria keep a five-point gain at both budgets while Sodir and DGCP fall to 2.31 and 1.70 points with seed 1 at $B=800$ (\cref{tab:app-seeds}), and in equal-budget runs on the 14 screened initial-panel graphs across ULTRA, TRIX and Flock, seeds 1 and 2 reproduce seed 0's direction while varying in magnitude (for example, ULTRA's gain over the best gate baseline is 2.25 and 2.74 points higher at seed 2 than at seed 0; \cref{tab:backbones,tab:app-backbones}). Equal-budget runs on the replicates and the new-family panel used one adaptation seed per graph, and each recipe variant was adapted once with seed 0. The gain also depends on the starting checkpoint: from ULTRA's four-graph checkpoint under the original split and shared-screen protocol, it is 20.05 to 29.05 points on CORDIS NL-100 and Kconfig NL-50 and $-1.40$ to $2.03$ points on EU ETS NL-50 and Neotoma FB-100 (\cref{tab:app-starts}). Our intervals capture label, certificate and (under the equal-budget protocol) screen sampling for fixed graphs and stored adapted models, rather than variation across generated splits or fresh adaptations; across seven adaptations with the same recipe and seed on the screened initial-panel graphs, the highest family-average gain exceeded the lowest by 16\% and 21\% at the two budgets, with the stored model lowest (\cref{sec:cost,tab:app-fresh}).

\subsection{The gate is not always worth its labels}
Under the original split on screened graphs in the shared-screen protocol, the adapted model's own confidence with all further labels given to the certificate certifies at least as much as the original split in most cells at $B\le800$ ($0/14/10$ at $B=400$, counting set-by-family cells out of 24 whose two-sided 95\% paired interval lies wholly above zero, wholly below zero, or covers zero, as in \cref{tab:app-alt}). For \method{} under the equal-budget protocol across all four initial-panel sets, the adapted model's own confidence is a strong alternative when all $B$ labels are available for certification (\cref{sec:alternatives,tab:alt,tab:app-alt,tab:app-s34-alt}): at $B=400$, where screening consumes 300 labels and leaves 100 calibration labels when passed, \method{} trails the better of adapted softmax response and margin (chosen with hindsight) in 31 of 48 cells (higher in 3) and also falls below the best gate baseline on the unmodified backbone on Replicate 2 ($-0.44$ points; \cref{tab:app-s34-named}). At $B=800$, it is higher in 12 and lower in 22 cells against the better of adapted softmax response and margin (against adapted softmax response alone, the gain ranged from $0.16$ to $1.54$ percentage points on the initial panel and its three replicates and was $6.75$ points on the new-family panel). At $B=1{,}300$, the direction counts are roughly even ($19/18/11$, meaning 19 cells with the interval above zero, 18 below zero and 11 covering zero), which is a count of directions rather than an equivalence test. On the 40 previously screened graphs of the initial panel and the first two replicates with the adapted model's temperature-scaled scores, comparing against the best of all three adapted confidence scores (chosen with hindsight) leaves 20, 12 and 10 of 24 cells lower at $B=400$, $800$ and $1{,}300$ (with Replicate 2's mean remaining negative at $-0.93$ at $B=1{,}300$), mostly in families where the screen passes. Quantile normalization also costs DGCP 5.6 to 8.2 points under the original split in the initial evaluation (\cref{tab:app-ablation}).

\subsection{The confirmations are directional and typical family gains are modest}
Both prospective confirmations of \method{} tested the direction of a 12-family average that includes families where few or no queries are certified; the first ran on regenerated graphs of the original twelve families and only the second introduced twelve new families. On the third replicate of the initial panel, the mean gains over the best gate baseline are 1.49 and 1.66 points (medians 0.09 and 0.15), with intervals favoring the baseline on three families at one or both budgets (\cref{tab:app-r3-fam}). On the new-family panel, the mean gains of 6.05 and 6.30 points are driven by FCDO ($+41.74$ and $+42.87$) and KiCad ($+12.98$ and $+12.22$), which together account for 75.4\% and 72.9\% of those gains, respectively. The median family gains are 0.75 and 1.39 points, and Graceful17 ($-0.42$) and LDraw ($-0.15$) lie below the baseline at $B=1{,}300$ (\cref{tab:per-family,tab:app-nf6-fam}). In addition, the frozen KiCad parser dropped 360 passive-pin facts where connector descriptions contained a pin-number substring; the confirmation stands on the frozen splits, the effect of regenerating KiCad with those facts restored was not measured, and in a hindsight check excluding KiCad both gains retained positive lower bounds at both budgets (\cref{sec:confirm,tab:app-nf6-fam}). In the certificate-swap follow-up, the realized never-labeled violation counts reported for Learn then Test (up to $32/200$ in two cells) and SGR (up to $14/200$) are diagnostic only, because those two certificates bound risk under the score distribution rather than false-answer proportion on the finite never-labeled set (\cref{tab:app-certs-viol,tab:app-s34-certs}).

\subsection{Protocol coverage and reverse-equivalent support edges}
The four screened published fully inductive benchmark graphs from unseen families have 698 to 1,010 queries and support only $B=400$ ($100$ further labels after the 300-label screen); our medium-budget unseen-family fully inductive benchmark evidence comes from 13 newly generated InGram splits across six of the ten unseen-family transductive benchmark source graphs (four source graphs yielded no qualifying split in ten seeds), each adapted once at seed 0, and those source graphs were opened during development, so they probe scope rather than confirm (\cref{sec:scope,tab:scope,tab:app-cov}). Although the generated splits exclude every held-out triple from the support graph, reverse or inverse support edges between the same entity pair can remain (11 of 49 new pools under a registered 50\%-overlap rule, up to 25.63\% on PharmKG8K FB-50, and 107 of 184 generated pools across all six sets under a broader hindsight rule counting any reverse support edge, up to 55.54\%; \cref{tab:app-rev-exposure}). Rescoring saved equal-budget decisions on unexposed never-labeled queries (dividing certified unexposed answers by the number of unexposed never-labeled queries in each repetition rather than by $N-B$) keeps all 20 group intervals under the registered rule and all 40 under the hindsight broad rule above zero (\cref{tab:app-rev-sens}). Under the broader hindsight rule, rescoring lowered the benchmark-medium gain over the best gate baseline from $+2.91$ and $+2.84$ to $+1.62$ and $+1.53$ points. This rescoring holds adaptation, screens and fitted policies fixed, does not isolate a causal effect or repeat the Holm check, and carries no certificate guarantee on the subset. On PharmKG8K FB-50 at $B=800$, \method{}'s answers retained after that hindsight exclusion had a pooled error rate of 58.1\% (\cref{sec:scope,tab:app-rev-sens}). Similarly, the two 12-family panels are public releases selected under fixed structural and licensing rules rather than a uniform sample of all deployment graphs. Under the shared-screen protocol the baselines spend 300 of their labels on the shared screen, whereas the equal-budget comparisons were designed after the initial preregistered evaluation; in the validation-selected fine-tuning group, the published validation ranking filters all validation and test positives, and validation queries can overlap test queries, so ``never-labeled'' there holds only relative to the $B$ drawn target queries (\cref{app:finetune}).

\subsection{Ranking quality}
Across 342 seed-0 backbone-and-graph evaluations, six lose more than 0.05 in filtered MRR or Hits@10 after adaptation (two with ULTRA and four with TRIX), and the drop exceeds 0.05 on two further initial-panel graphs with TRIX under adaptation seeds 1 or 2 (\cref{sec:scope,tab:rank,tab:app-rank-seeds,tab:app-rank-pops}). We summarize ranking quality by averages per backbone and protocol tier, a summary chosen after the initial per-graph results were seen.

\subsection{Labels cover a large share of medium query pools and gains in certified answer rate do not grow consistently with pool size}
With at most 3,000 queries per medium graph, 800 and 1,300 labels cover 27\% to 43\% and 43\% to 70\% of a screened initial-panel graph's query pool, and on 9 of the 14 screened initial-panel graphs the original split certifies fewer answers at the larger budget because fewer never-labeled queries remain (\cref{tab:app-counts}). On the eighteen newly generated unseen-family fully inductive pools of 20,000 queries (from three of ten benchmark source graphs and four of twelve initial-panel source graphs, each adapted once at seed 0; the remaining source graphs yielded no 20,000-query split within ten seeds), labels are 4.0\% and 6.5\% of the pool and group-mean certified answer counts rise in both source groups at both budgets. Relative to the matched 3,000-query prefixes, mean certified counts rose in 31 of 36 graph-by-budget pairs, stayed at zero in four and fell from 1.84 to 0 in one. Neither the certified answer rate nor its gain over the best gate baseline increased consistently with pool size (\cref{tab:app-s38-pools}).

\subsection{Cost and reproducibility}
Costs were measured on one machine and one H100 PCIe card, with the load polled every two seconds, three timing repeats and up to five deployments per adaptation. At $B=800$ the median cost ratio to the standalone best gate baseline fell from 4.81 with one deployment to 3.69 when the adaptation and its outputs were reused across five (\cref{tab:cost,tab:app-cost-amort}). The deployments themselves took about as long as the baseline's, so the extra cost lies in the adaptation and the stages that read the adapted model. The estimates of seconds per additional expected certified answer equal the extra time divided by the mean gain in certified answers. They are point estimates without intervals and rise as that denominator approaches zero (\cref{sec:cost,tab:app-connect}). Adaptation on GPUs is not bitwise reproducible: in an earlier connected run (\cref{app:cost,tab:app-connect-var}), on the same labels, fresh adaptations by the same recipe and seed changed \method{}'s certified count by a median of 25.5 answers and at most 455 over the completed comparisons, and changed the screen decision on one graph. The ranges over seven adaptations describe this variation under one seed and are not intervals over seeds. The guarantee conditions on the adapted parameters and holds for every adaptation run (\cref{prop:validity,app:proof}).

\subsection{The stages are decoupled in what they read, not in their effects}
The staged decoupling isolates what each stage reads so that the certificate stays valid, but later stages still act on what earlier stages produce, and all of them share one label budget. Adaptation changes which graphs pass the screen, so \method{}'s increment when each backbone uses its own screen includes changed screen decisions as well as changed predictions (\cref{sec:attribution,tab:attr}). On the screened initial-panel graphs under the shared-screen protocol, the share of the gain attributed to adaptation describes one ablation order, removing adaptation first and keeping the gate (\cref{tab:app-attr}).

\section{Statements}
\label{app:statements}

\paragraph{Reproducibility.} \Cref{sec:protocol} and \cref{app:implementation} give every constant of the method and of the baselines, \cref{app:proof} the certificate and the proof of its guarantee, and \cref{app:data} the data releases, the conversion rules, the generator settings and the size rule. The evaluation of the initial preregistered panel used splits, constants, seeds and a decision rule fixed on 12 October 2026 in a protocol document and a code version before any model output on these families was computed. The label allocation of \method{}, the code of its first confirmation and the generation record of the third replicate were fixed on 21 October 2026, before any model output on the third replicate was computed, and that confirmation was run once. The candidate order, conversion recipes, probed splits and code of the second confirmation, on the twelve families of the new-family panel, were fixed on 30 November 2026 before any model output on those families was computed. The splits were regenerated with the fixed code, and their digests matched those recorded during selection. The confirmation used that code for its single run. The supplementary equal-budget experiments across TRIX and Flock, the descriptive studies of baselines, alternatives, certificates, budgets and perturbations, the newly generated medium and 20,000-query splits, the reverse-edge exposure and subset-rescoring sensitivity analyses (both the registered rule and the hindsight broad rule), and the hindsight KiCad-free robustness check were likewise run from clean tracked commits recorded in their result files; one non-policy ranking evaluation of the rule predictors on Neotoma FB-100 (Replicate 2) was parallelized after verifying bitwise agreement with the serial implementation and logged in a deviation record, with byte-identical rule predictions. In the initial panel's cost measurement, one repair under the protocol's repair rule relaxed a bitwise consistency check of the baselines' screen stage to allow float32 differences in the softmax response, and the cost measurement was rerun in full without changing the method, constants or decision rule. Adaptation on GPUs is not bitwise reproducible, so every adapted checkpoint used in an evaluation was fixed before certification. We computed temperature-scaled scores only for the 40 of 107 graphs with retained adapted checkpoints, without retraining the models. Code, the derived splits whose licenses allow redistribution, the SHA-256 digests of the downloaded panel data files, and the result files behind every table and figure will be released with the paper in a public repository.

\paragraph{Ethics.} All graphs come from public releases under open licenses or in the public domain. The Erasmus+ records may name individual entrepreneurs among participating organizations, Congress and CJEU records name public officials and judges in official roles, and Graceful17 records name seventeenth-century historical individuals; our derived splits contain integer entity and relation identifiers only, and no personal names are released. The work involves no human subjects. Certified answering is meant to keep wrong answers from reaching users; when a graph fails the screen, the method abstains instead of answering without a guarantee.

\paragraph{Use of large language models.} During the preparation of this work, the authors used ChatGPT (OpenAI) in order to improve the language and readability of the manuscript. After using this tool, the authors reviewed and edited the content as needed and take full responsibility for the content of the published article.

\end{document}